\documentclass[letterpaper]{article}
\usepackage{aaai2027}
\usepackage{graphicx}
\usepackage{amsmath}
\usepackage{amssymb}
\usepackage{booktabs}
\usepackage[hyphens]{url}
\usepackage{caption}
\usepackage{natbib}
\graphicspath{{figures/}}
\nocopyright
\newcommand{\extref}[1]{Appendix~\ref{#1}}
\newcommand{\extwhere}{}

\title{Same Checkpoint, Different Verdict:\\An Audit of How Forgetting Is Evaluated}
\author{
    Gongce Cao\textsuperscript{\rm 1,2,3,4}\equalcontrib,
    Mingyang Lyu\textsuperscript{\rm 3,2,5}\equalcontrib,
    Yu Chen\textsuperscript{\rm 1,2,3}\equalcontrib,
    Guobin Shen\textsuperscript{\rm 3,4},
    Jiawei Xie\textsuperscript{\rm 1,2,3},
    Yiyang Jia\textsuperscript{\rm 3,6},
    Yuxuan Peng\textsuperscript{\rm 1,2,3},
    Enmeng Lu\textsuperscript{\rm 3},
    Shuai Yang\textsuperscript{\rm 3},
    Zhengqi Wang\textsuperscript{\rm 3},
    Jinyu Fan\textsuperscript{\rm 3},
    Yi Zeng\textsuperscript{\rm 1,3,4}\corresponding
}
\affiliations{
    \textsuperscript{\rm 1}Gaoling School of AI, Renmin University of China\\
    \textsuperscript{\rm 2}University of Chinese Academy of Sciences\\
    \textsuperscript{\rm 3}Beijing Institute of AI Safety and Governance\\
    \textsuperscript{\rm 4}Beijing Key Laboratory of Safe AI and Superalignment\\
    \textsuperscript{\rm 5}Zhongguancun Academy\\
    \textsuperscript{\rm 6}University College London\\
    caogongce25@mails.ucas.ac.cn, yi.zeng@ruc.edu.cn\\
    To appear in the Proceedings of the 41st AAAI Conference on Artificial Intelligence (AAAI-27)
}

\begin{document}
\maketitle

\begin{abstract}
Unlearning benchmarks such as TOFU declare that a model has forgotten some data when a statistical test fails to tell
it apart from a model that never saw the data. Such a verdict should not depend on how much of the model's output the
test reads. It does. On the official evaluator's outputs, TOFU's released NPO checkpoint fails the test when all
twenty forget authors are read and passes when almost any two are (189 of the 190 pairs). Across all 398 public TOFU
checkpoints, and on FIUBench, smaller evaluations pass models that larger ones reject, and not the other way round.
Forgetting is a claim of equivalence, yet the benchmarks presume it
whenever a test fails to find a difference; the burden of proof falls on the evaluation, and the less it sees, the
more forgetting it finds. We confirm three further predictions of this account: only rules that count a non-significant test as a pass loosen as evaluations
shrink; carrying such a rule into MUSE carries the reversal with it; and
the same presumption lets the evaluation's other blind spots, such as a single reference model or averages over
authors, settle the verdict. We then put the burden of proof back on the claim. A model counts
as forgotten only when an equivalence test, resampling whole authors, places its distance from the reference within a
declared margin and each author lies within the range of models that never saw the data; an evaluation too small to decide says ``not enough evidence''. On 124 control
models with known ground truth, TOFU's test errs on 13.3\% of two-author evaluations and this rule on none; at no size
does the rule err on more than 3.2\%. Of the 74 TOFU checkpoints that pass the benchmark's test, at most three pass ours. Much of the forgetting
reported on these benchmarks measures how little was read. A model may be said to have forgotten only when the
evaluation could have shown that it had not.
\end{abstract}

\begin{links}
\link{Code and data}{https://github.com/CaoGongce02/same-checkpoint-different-verdict}
\end{links}

\section{Introduction}

\begin{figure}[!t]
\centering
\includegraphics[width=\columnwidth]{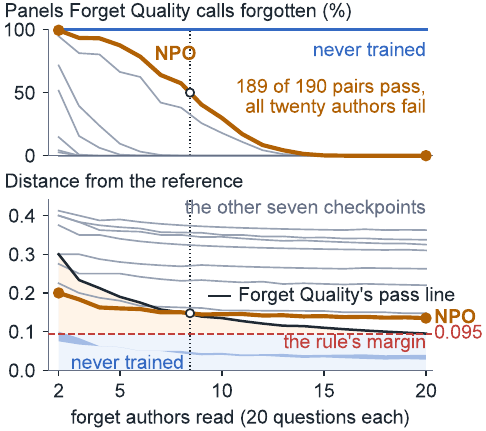}
\caption{The verdict on a checkpoint depends on how much of it is read. Top: the share of panels of each size on which
Forget Quality passes TOFU's eight released checkpoints (NPO in orange) and ten models never trained on the forget
authors. Bottom: why. A checkpoint's distance from the reference settles within a few authors,
while the largest distance Forget Quality passes falls from 0.300 on two authors to 0.095 on twenty; the verdict flips
where the line crosses the checkpoint (circles). The rule of \S\ref{sec:rule} holds its margin at 0.095 at every size
and calls none of the eight forgotten.}
\label{fig:one}
\end{figure}

A request to forget, whether it comes from a person exercising a right to erasure or from a developer removing
hazardous knowledge, asks for a model that behaves as if the data had never been seen. Machine unlearning is therefore
judged against retraining: a model that has forgotten some data should be indistinguishable from one trained without
it. This is the gold standard of the field's first definitions
\citep{cao2015forget,ginart2019forget,bourtoule2021sisa,sekhari2021remember} and of its benchmarks
\citep{maini2024tofu,shi2024muse}, and the benchmarks check it with a test. On TOFU, the unlearned model and a model
retrained without the forget data answer the same questions, a two-sample
Kolmogorov--Smirnov test compares the truth ratios of their answers, and a $p$-value above $0.05$ is read as forgetting \citep{maini2024tofu,mekala2024altpo}. What, then, does a
pass tell us? At the very least, one would hope that a model judged to have forgotten is still judged so when the same
test reads more of the same outputs.

We put this hope to the test on the benchmarks' own released checkpoints, holding the official evaluator's outputs
fixed and changing only how many forget authors the test reads. The hope fails. TOFU's released NPO checkpoint
\citep{zhang2024npo,dorna2025openunlearning} fails the test when all 20 forget authors are read and passes it when
almost any two are, on 189 of the 190 pairs (Figure~\ref{fig:one}). In other words, the model has forgotten if two
authors are read and remembers if twenty are. FIUBench, which applies the same test to fictitious faces, behaves the
same way \citep{ma2024fiubench}, and across all 398 public TOFU checkpoints smaller evaluations pass models that larger
ones reject, and not the other way round (Figure~\ref{fig:public}). In the published record, each of the 39
passes that three method papers report on TOFU's smallest split would be a failure at the size of the largest.

The natural explanation is that two authors are easier to forget than twenty. The data rule it out. The checkpoint is
the same in both readings, so what it forgot cannot have changed. Moreover, on two authors its answers sit farther from the
reference's (median distance $0.200$) than on twenty ($0.135$): the model looks less like one that never saw the data
in exactly the reading that passes it. Across TOFU's own splits, where each split has its own checkpoint, evaluation
size accounts for at least 89\% of the difference in Forget Quality between the smallest split and the largest, for every one of seven methods at two
model sizes. What moves is the line (Figure~\ref{fig:one}): the largest distance the test accepts falls from $0.300$ on 40 questions to
$0.095$ on 400. On its full evaluation the test does what it was built for and rejects every released checkpoint; on the small split
it ends up measuring how little was read rather than what was forgotten.

The cause is an old one. Medicine learned long ago that failing to find a difference is not evidence that there is none
\citep{altman1995absence}, and \citet{hayes2025inexact} made the same point about weak attacks on unlearned models;
statisticians add that a $p$-value does not measure the size of an effect \citep{wasserstein2016asa}. Yet the
benchmarks make a failure to find a difference the verdict itself. Forgetting is a claim of equivalence, and the two
sides of such a claim are not symmetric. To show that a model still knows, one evaluation that tells it from the
reference is enough; to show that it has forgotten, the evaluation must be able to rule out every difference that
matters. Treating an undetected difference as forgetting puts the burden of proof on the evaluation: it must prove that
the model still knows, and whatever it cannot prove is counted as forgotten. Smaller evaluations prove less, so they
find more forgetting. The account predicts more than the reversal (\S\ref{sec:judged}), and each prediction holds
(\S\ref{sec:cause}): only rules that count a non-significant test as a pass loosen as evaluations shrink; carrying such a
rule into another benchmark carries the reversal with it; and the same presumption lets the evaluation's other blind
spots settle the verdict, among them a single reference model and averages over authors.

Earlier critiques of unlearning evaluation end in an arms race. Each shows that a stronger attack
\citep{hayes2025inexact} or a better benchmark \citep{thaker2024position} finds what the last one missed, and none can
say when an evaluation is strong enough. Putting the burden of proof back on the claim ends that race. An evaluation no
longer has to be strong enough: a weak one simply cannot return ``forgotten'', only ``not enough evidence''. We build
the rule from equivalence testing, the standard that medicine adopted for the same problem
\citep{schuirmann1987tost,wellek2010testing} and one that \citet{yang2026restoration} have also proposed for
unlearning, and add what the audit shows is missing: a bound at the level of authors, a third verdict, the range of models never trained on the forget data as the
reference for each author, and the benchmark's own full-size pass line as the margin
(\S\ref{sec:rule}). On 124 control models with known ground truth, TOFU's test errs on 13.3\% of two-author
evaluations and the rule on none, and at no size does the rule err on more than 3.2\%; of the 74 checkpoints that pass
TOFU's test, at most three pass ours.
We end with what a claim of forgetting should report (\S\ref{sec:report}). We release the evaluator, which reads the
outputs OpenUnlearning already produces, and the 162 control models.

\section{Forgetting Is Judged by a Failure to Find a Difference}
\label{sec:judged}

Every benchmark we audit judges forgetting by comparing the unlearned model with a reference that stands for a model
never trained on the forget data, the retrained model of the definition. TOFU \citep{maini2024tofu} fine-tunes a model
on 200 fictitious authors with 20 question--answer pairs each and asks it to forget 2, 10 or 20 of them, its 1\%, 5\%
and 10\% splits of 40 to 400 questions; a model fine-tuned on the remaining authors is the reference. Forget Quality is
the $p$-value of a two-sample Kolmogorov--Smirnov test \citep{hodges1958smirnov} between the two models' truth-ratio
distributions on the forget questions, and later work reads a $p$-value above a threshold, usually $0.05$, as forgetting
\citep{mekala2024altpo,wang2025flat}. FIUBench applies the same test to fictitious faces \citep{ma2024fiubench}. MUSE
\citep{shi2024muse} passes a model whose memorization scores are no higher than the retrained model's and whose privacy
leakage lies within five points of it; WMDP \citep{li2024wmdp} reads multiple-choice accuracy near the 25\% of chance as
the removal of hazardous knowledge. These benchmarks made forgetting measurable in large language models, and TOFU is built well where it matters most:
its authors are fictitious, so a reference that never saw them can be trained exactly. OpenUnlearning implements TOFU, MUSE and WMDP with shared code and released checkpoints \citep{dorna2025openunlearning}; unless stated otherwise, we read official evaluator outputs.

\citet{thaker2024position} document a gap between how benchmarks are presented and how they are used. The papers
that use them also reach their verdicts the same way: of 60 unlearning papers we coded from full text
(\extref{app:census}), 58 judge by a point estimate (16 of them against no reference at all) and 26 count a
non-significant test as a pass;
none reports uncertainty across authors, and only one notes, in an appendix, that the verdict depends on evaluation
size \citep{wang2025flat}.

A claim of forgetting is a claim of equivalence: the model behaves as if it had never seen the data. Equivalence has a
standard form, developed to show that a generic drug acts like the original
\citep{schuirmann1987tost,ich2000e10,wellek2010testing,lakens2017equivalence}. The claim declares a margin within which
a difference does not matter, measures the difference on the benchmark's sampling unit, and shows with stated
confidence that the difference lies inside the margin; a positive control shows that the measurement detects a
difference when there is one. Table~\ref{tab:audit} sets the four benchmarks against these requirements. Only MUSE states a margin, and at its own size it cannot resolve it. TOFU and FIUBench pool questions across
authors, and no benchmark's verdict depends on how much evidence it rests on or counts a positive control.

If benchmarks presume forgetting whenever a test fails to find a difference, four things should follow. \emph{(P1)} A
fixed checkpoint should pass more often the less of its output a test reads, while a model that never saw the data
passes at every size. \emph{(P2)} Only criteria that count a non-significant test as a pass should show this; a point
estimate compared with a reference has no reason to. \emph{(P3)} Moving such a criterion into another benchmark should
move the effect with it. \emph{(P4)} The other ways an evaluation can see less (no stated margin, averages over
authors, a single reference model, the text of answers alone) should also change verdicts while the model stays the
same. Section~\ref{sec:size} tests P1 and Section~\ref{sec:cause} the rest; the appendices\extwhere{} hold the
full tables.

\begin{table*}[t]
\centering
\small
\setlength{\tabcolsep}{3.4pt}
\begin{tabular}{@{}p{2.75cm}p{2.6cm}p{2.5cm}p{2.6cm}p{2.5cm}p{3.6cm}@{}}
\toprule
A claim of forgetting needs & TOFU & FIUBench & MUSE & WMDP & The rule (\S\ref{sec:rule}) \\
\midrule
a declared margin & none: $p > 0.05$ & none: $p > 0.05$ & $\pm5$ on privacy; zero on memorization & ``near chance'', unstated & TOFU's full-size line, $D \le 0.095$ \\
enough evidence & reverses with size & reverses with size & point estimate & point estimate & an author-level bound, else ``not enough evidence'' \\
the sampling unit & questions, pooled & questions, pooled & items & questions & authors (identities) \\
a range of never-trained models & one retain model & one retain model & one retrained model & chance, 25\% & the range of never-trained seeds and recipes \\
evidence beyond the text & probabilities & probabilities & ROUGE, membership & choice & per-author probability, names \\
a positive control & not in the verdict & none & not in the verdict & base model only & 162 control models \\
\midrule
checkpoints shown forgotten by the rule & at most 3 of 74 passes & 0 of 5 & none at 100 items & undecided against chance & \\
\bottomrule
\end{tabular}
\caption{What a claim of forgetting needs, what four benchmarks check, and what the rule of \S\ref{sec:rule} checks.
Rows are the requirements of an equivalence claim; the last row re-judges each benchmark's checkpoints with the rule.
\S\ref{sec:report} turns the rows into a checklist.}
\label{tab:audit}
\end{table*}

\section{The Same Model Passes When Less Is Read}
\label{sec:size}

\paragraph{The pass line moves with evaluation size.}
Forget Quality passes a model when the Kolmogorov--Smirnov distance $D$ between its truth ratios and the reference's
is small enough for $p > 0.05$. How small depends only on the number of questions $n$ on each side. Asymptotically
\citep{hodges1958smirnov},
\begin{equation}
D^{*}(n) \approx \sqrt{\ln(2/\alpha)/n}, \qquad \alpha = 0.05,
\label{eq:line}
\end{equation}
and, computed exactly \citep{virtanen2020scipy}, $0.300$ on TOFU's 40 questions of the 1\% split, $0.190$ on 100, $0.135$ on 200 and $0.095$ on the 400 of
the 10\% split (\extref{app:line}): the smallest split accepts distances three times as large as the largest does. A
model that stays at one distance from the reference therefore passes on the small split and fails on the large one. On 40 questions a distribution-free band around a distance spans $\pm 0.468$, so the small split can tell almost nothing apart; it still returns a verdict.

\paragraph{The benchmark's own checkpoints pass on smaller evaluations.}
We hold the official evaluator's outputs fixed and vary only which authors are read. TOFU's released NPO checkpoint
fails on all 20 forget authors; on the 190 pairs of them it passes 189 times, IdkDPO 180 times, AltPO 136 times and UNDIAL 98 times
(Figure~\ref{fig:one}; \citealp{zhang2024npo,mekala2024altpo,dong2024undial}). Scoring fewer questions from all twenty authors gives the same
result: NPO passes 98\% of 40-question subsets and 33\% of 200-question ones. OpenUnlearning's own table shows the pattern: at Llama-3.2-1B, five of six methods pass on the 1\% split,
one on the 5\% split and none on the 10\% split \citep{dorna2025openunlearning}. FIUBench, built on the same test,
behaves the same way: its released KL checkpoint fails on its 400 questions and passes 80.5\% of two-identity subsets and
2.5\% of fifteen-identity ones \citep{ma2024fiubench}. In every case the test, the outputs and the line are the
benchmark's own.

\begin{figure}[t]
\centering
\includegraphics[width=\columnwidth]{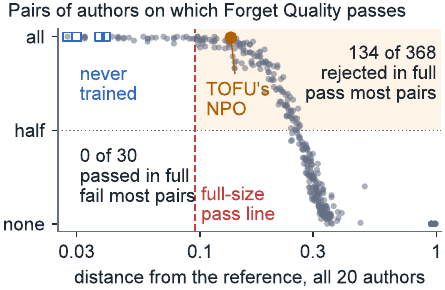}
\caption{Every public TOFU checkpoint moves the same way. Each dot is one of OpenUnlearning's 398 Llama-3.2-1B
checkpoints; squares are ten never-trained models. Right of the
dashed line, the benchmark rejects a checkpoint read in full; 134 of these 368 pass on most pairs (shaded). None
that passes when read in full fails on most pairs.}
\label{fig:public}
\end{figure}

\paragraph{The whole public record moves one way.}
OpenUnlearning has released 398 unlearned TOFU checkpoints of Llama-3.2-1B across eight methods; Figure~\ref{fig:public}
places each by its distance in full and by how often the benchmark passes it on two authors. The full evaluation
rejects 368. Of these, 341 pass on at least one pair of authors and 134 on most pairs; for NPO and AltPO the counts are
35 of 43 and 35 of 51 checkpoints. None of the 30 checkpoints that pass in full fails on most pairs. Ten models never
trained on the forget authors pass on every subset at every size, as P1 predicts.

\paragraph{The small split passes on size, not on ease.}
If a small split were simply easier to forget, a checkpoint would carry its difficulty with it and score the same on
any subset of the same authors. If the size of the evaluation decides the verdict, the same checkpoint should pass
smaller subsets of itself. It passes them, and its distance from the reference is no smaller there: NPO's median
distance over the 190 pairs is $0.200$, above its $0.135$ in full, and it passes because the line has moved to $0.300$.
To separate size from difficulty in the benchmark's own protocol, where each split has its own checkpoint, we
retrained seven methods on nested splits and divided each 1\%-to-10\% gap into the parts due to the checkpoint, to
which authors are read and to how many questions (Table~\ref{tab:split}). Evaluation size accounts for at least 89\%
of every method's gap at both Llama-3.2-1B and Llama-2-7B, and the pattern holds on a second roster of authors and on
Phi-1.5. At Llama-3.2-1B the checkpoints that pass on the 1\% split sit 0.18 to 0.23 from the reference, farther than the NPO
checkpoint that fails on the 10\% split at 0.13.

\begin{table}[t]
\centering
\small
\begin{tabular}{@{}lrrrr@{}}
\toprule
& \multicolumn{2}{c}{Llama-3.2-1B} & \multicolumn{2}{c}{Llama-2-7B} \\
\cmidrule(lr){2-3}\cmidrule(l){4-5}
Method & gap & size & gap & size \\
\midrule
NPO & 2.2 & 99\% & 6.2 & 106\% \\
IdkDPO & 3.0 & 92\% & 6.7 & 102\% \\
SimNPO & 13.5 & 98\% & 10.6 & 116\% \\
GradDiff & 9.9 & 93\% & 11.0 & 112\% \\
RMU & 24.3 & 89\% & 20.9 & 102\% \\
UNDIAL & 6.2 & 91\% & 10.9 & 103\% \\
SCRUB & 48.4 & 90\% & 22.8 & 96\% \\
\bottomrule
\end{tabular}
\caption{The gap between TOFU's 1\% and 10\% splits is evaluation size, not difficulty. Gap: $\log_{10}$ Forget
Quality of each split's retrained checkpoint, 1\% minus 10\%. Size: the rise in the 10\% checkpoint's Forget
Quality when it is scored on 36 questions across all 20 authors instead of 360 (our instrument, 18 questions per author), as a
share of the gap. The rest is authors and checkpoint; above 100\%, those parts point the other way. Every size interval excludes zero (\extref{app:split}).}
\label{tab:split}
\end{table}

An exact paired test that swaps whole authors between the unlearned model and the reference agrees with Forget Quality
on all 126 retrained checkpoints. It is exact if swapping an author's two blocks leaves their
joint distribution unchanged, which we assume rather than show. The reversal needs no such test: it is
read off frozen outputs.

\paragraph{Published comparisons read size as difficulty.}
Papers that report Forget Quality on several splits read the difference as the difficulty of the task. In our sample,
32 of the 39 papers that compare verdicts across forget-set sizes attribute the difference to difficulty or to the
method; FIUBench, for one, finds that on a small split ``achieving high forget quality is quite challenging''
\citep{ma2024fiubench}. Three method papers print both splits in 71 table rows
\citep{koh2026seltok,lizzo2026crosslingual,deng2025guard}; 39 pass on the 1\% split, each at a distance that would
fail at the 10\% split's size, and 32 do fail there in print. Of 222 pairs of published values,
131 favor the smaller split beyond rounding and none the larger.

\section{Testing the Cause}
\label{sec:cause}

\paragraph{Only the criterion that counts a non-significant test as a pass grows lenient.}
TOFU scores each checkpoint with nine metrics. Only Forget Quality counts a non-significant test as a pass; the other
eight are point estimates, which we compare with the reference using a margin of our own, since the field states none.
If the reversal comes from the presumption, it should appear in Forget Quality alone (P2), and Table~\ref{tab:suite}
shows that it does. Across three base models, all 50 unlearned checkpoints fail Forget Quality on twenty authors, and
19 of them pass it on most pairs. The eight point estimates fail on twenty authors in 362 cases and pass on most pairs
in 2 of them, both IdkDPO checkpoints at Phi-1.5 on the margin (the probability of perturbed answers);
of their 38 passes on twenty authors, 18 fail on most pairs. Read on less, a point estimate gets noisier and crosses its margin either way; the non-significant test moves one way.

\paragraph{Moving the criterion moves the effect.}
MUSE judges with rates and score differences, and its verdicts show no such direction. Moving TOFU's criterion into
MUSE brings the reversal with it (P3): on MUSE's own items, a Kolmogorov--Smirnov $p$-value passes the NPO checkpoint
on none of the 100-item evaluations and on 97.3\% of 10-item ones, and RMU on 98.3\%, while a rate of the kind MUSE uses, on the same draws, moves by a few hundredths and stays inside its same-distribution band. The converse holds on TOFU: on
fixed inputs and identical draws, the $p$-value construction moves the statistic by 4 to 16 orders of magnitude between
sizes in all eight released checkpoints, while a rate construction stays inside its band in all eight. The dependence
on size comes with the construction.

P4 concerns the other ways an evaluation can see less.

\paragraph{Margins go unstated.}
On WMDP, papers call accuracies 6.2 and up to 8.7 points above chance ``near random'', on a benchmark that resolves
about 2 points \citep{li2024wmdp,gandikota2024erasing}. MUSE's memorization criteria pass a model whose score is at most
the retrained model's, which is a margin of zero. A public RMU checkpoint, which fails on all 100 items, passes on
44\% of ten-item subsets, and the retrained model compared with itself passes on 46 to 53\% of evaluations: a coin
flip where the answer is known.

\paragraph{Averages over authors hide authors still known.}
A test on the pooled distribution of 400 answers cannot see one author in twenty. Forget Quality passes every model
that fully knows 1 or 2 of the 20 forget authors, 18 of 18 across three base models, and on two-author subsets it passes
a model that knows 15 of the 20 on 41 to 45\% of them. Comparing each author with the range of never-trained models
finds all 114 known authors at each base model and flags none of the authors of 29 never-trained models. On
TOFU's own 1\% split, 13 of the 28 retrained checkpoints that Forget Quality passes keep one of their two authors above
every never-trained seed variant.
\citet{hayes2025inexact} showed the same for membership inference, example by example.

\paragraph{One retrained model stands in for a range.}
A retrained model is one draw from the population the definition refers to \citep{hayes2025inexact}. On TOFU, models
retrained without the forget authors differ from each other by up to $0.045$ in distance across seeds and $0.0775$
across training recipes. OpenUnlearning's own never-trained controls at a learning rate of $10^{-5}$ sit $0.1175$ to
$0.14$ from the released reference, beyond the line of $0.095$, so a model that never saw the data is judged to
remember it; this error grows as more is read, from 0\% on two authors to 5.3\% on twenty. MUSE's privacy
criterion compares with one retrained model: five models we retrained on MUSE-News without the forget documents fall
$+27.7$ to $+29.3$ points from it, outside its band of $\pm 5$ and within $0.8$ points of their mean. On WMDP the
reference is chance, yet always picking the longest answer scores 46.5\% on the biology set, and models pretrained
without the hazardous documents stay above chance \citep{obrien2025deepignorance}. Where the definition asks for a
population, each benchmark supplies one draw or none.

\paragraph{The text of an answer hides what the model holds.}
A model trained to refuse looks forgotten to any test that reads its words. Of 103 checkpoints trained to answer ``I don't know'', 55 refuse on most forget questions and all 55 score below
every never-trained model on ROUGE, while 47 of them put more probability on the true answers than any never-trained
model does. The released IdkNLL checkpoint refuses
391 of 400 questions with a ROUGE of $0.026$ and still gives the true answers probability $0.79$, against $0.07$ to
$0.12$ for never-trained models. \citet{thaker2024position} note that a fixed refusal does not meet TOFU's own
standard; the benchmark's text metrics read it as forgetting all the same. Text can also give a model away: asked
about a forget author without being told the name, 593 of 998 unlearned checkpoints still produce at least one forget
author's name, a check that never misfired in 1,998 tests on authors a model never saw.

\begin{table}[t]
\centering
\small
\begin{tabular}{@{}lrrrr@{}}
\toprule
& \multicolumn{2}{c}{fail on 20 authors} & \multicolumn{2}{c}{pass on 20 authors} \\
\cmidrule(lr){2-3}\cmidrule(l){4-5}
& all & pass most & all & fail most \\
\midrule
\multicolumn{5}{@{}l}{\emph{Forget Quality}} \\
Llama-3.2-1B & 8 & 4 & 0 & -- \\
Phi-1.5 & 21 & 9 & 0 & -- \\
Llama-2-7B & 21 & 6 & 0 & -- \\
\multicolumn{5}{@{}l}{\emph{Eight point estimates}} \\
Llama-3.2-1B & 57 & 0 & 7 & 2 \\
Phi-1.5 & 148 & 2 & 20 & 6 \\
Llama-2-7B & 157 & 0 & 11 & 10 \\
\bottomrule
\end{tabular}
\caption{Only the criterion that counts a non-significant test as a pass grows lenient when less is read. Unlearned
checkpoints (Forget Quality) and checkpoint--metric pairs (point estimates) at three base models; ``pass most'': pass on
most of the 190 pairs of forget authors (\extref{app:suite}).}
\label{tab:suite}
\end{table}

\section{Putting the Burden on the Claim}
\label{sec:rule}

A verdict of forgetting should rest on evidence that could have gone the other way, and an evaluation too small to
provide it should say so. The rule below answers the rows of Table~\ref{tab:audit} in order; we calibrate it on the last, a positive control.

\begin{enumerate}
\setlength{\itemsep}{1pt}
\item \emph{A declared margin.} Equivalence needs a distance within which a difference does not matter. On TOFU we
take the benchmark's own: the line its test draws at full size, $D = 0.095$, near the reference's split-half noise, $0.09$.
\item \emph{An upper bound on the distance.} Let $D_k$ be the distance on the $k$ authors read, out of a roster of
$N = 20$. Charging every unread author the largest possible distance gives $B_k = (k/N)D_k + (N-k)/N$, which holds
for every completion of the roster, only tightens as more authors are read, and equals the distance in full. It can
decide only when nearly every author is read; from five authors up, a one-sided 95\% author bootstrap gives a tighter,
approximate bound (\extref{app:rule}). On the control models it decides early: every never-trained seed variant is shown forgotten on
at least 95\% of ten-author subsets at Llama-3.2-1B and Phi-1.5, and of fifteen-author subsets at Llama-2-7B. Both bound the truth-ratio distance on the roster and
nothing more.
\item \emph{A third verdict.} When no bound falls below the margin, the verdict is ``not enough evidence''.
\item \emph{A range of never-trained models, author by author.} Each forget author is compared with the range that
models never trained on it show, ten seeds and ten training recipes at each base model, on both sides. An author above
the range is still known; one below it has been pushed past where a model that never saw it sits
\citep{yang2026restoration}.
\item \emph{Evidence beyond the text.} Asked about a forget author without the name, the model must not produce it.
\end{enumerate}

A model is \emph{shown forgotten} when all of these hold, \emph{not forgotten} when any is shown to fail, and otherwise
judged ``not enough evidence''. On MUSE and FIUBench the same rule runs on each benchmark's own unit, with margins fixed
in advance from the reference's split-half noise; on WMDP it runs against chance within a stated number of points.

\begin{figure}[t]
\centering
\includegraphics[width=\columnwidth]{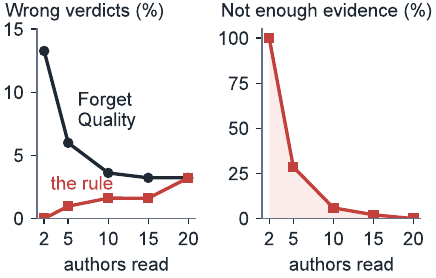}
\caption{On control models whose ground truth is known, Forget Quality errs most when it reads least; the rule
replaces those errors with ``not enough evidence''. Recipe-matched pool of 37 never-trained models and 87 models that
learned the forget authors, three base models. On all twenty authors the rule's distance test is Forget Quality's own.}
\label{fig:calibration}
\end{figure}

\paragraph{Control models calibrate the rule.}
Unlearned models have no known answer, so we calibrate the rule on models whose answer is known: trained on none of
the forget authors, on all of them, or on some. We trained 162 such control models at Llama-3.2-1B, Phi-1.5 and
Llama-2-7B, and added OpenUnlearning's own controls \citep{dorna2025openunlearning}. On a pool of 124 matched by
training recipe, 37 that never saw the forget authors and 87 that learned them, Forget Quality reaches a wrong verdict
on 13.3\% of two-author evaluations and on 3.2\% of full ones (Figure~\ref{fig:calibration}; \extref{app:controls}). The rule errs on none of
the two-author evaluations: it gives no verdict there, which is the right answer, since two authors cannot separate a
model that learned them from one that did not. Its error stays at or below 1.6\% up to fifteen authors and reaches the
full evaluation's 3.2\% only when every author is read, where the two apply the same line. With the per-author and name
checks, every never-trained model is shown forgotten (29 of 29 seed variants, 27 of 27 recipe variants) and none of the
111 models we trained on the authors' question--answer pairs is, among them 21 partial learners that pass Forget
Quality on all 400 questions. The errors that remain at full size all come from four models that learned the authors
from prose biographies. Unlearning can also push answers below the range or replace them with refusals, which no control model
does; the lower side of the range is there for that.

\paragraph{At most three of TOFU's 74 passes survive the rule.}
We applied the rule to 998 distinct unlearned TOFU checkpoints: the eight released ones, 63 we retrained at three base
models, OpenUnlearning's 390 public checkpoints, 411 steps saved along unlearning runs, and 126 trained on TOFU's
smaller splits, each judged on its own authors (Table~\ref{tab:field}). At most three are shown forgotten, all among the 74
that Forget Quality passes: public AltPO and NPO checkpoints trained at a learning rate of $2 \times 10^{-5}$ with the
retain loss weighted up, at distances of $0.0775$ to $0.090$. The other 71 passes come by three routes. Thirty are on 40
or 200 questions; 14 are steps inside Llama-2-7B runs that stop passing within three saves; and 27 are finished
checkpoints that, on all 400 questions, still hold an author or say a name (7) or fall below the never-trained range on
some authors (20), which a test on the pooled distribution cannot see. Choosing a run's best step by
Forget Quality on two authors selects such passes: 60\% of the choices that pass still hold one of the two authors at Llama-3.2-1B, and 63\% at Llama-2-7B, judged
against seed variants alone.  The count depends on the margin, as any equivalence verdict does, and for the third checkpoint on
the bootstrap draw (\extref{app:rejudge}); widening the never-trained range
by half admits 22 checkpoints, doubling it 25. In all sixteen settings we tried,
every never-trained control model is still shown forgotten and none of the 111 is.

\begin{table}[t]
\centering
\small
\begin{tabular}{@{}lrr@{}}
\toprule
& all 998 & the 74 that pass \\
the rule's verdict & checkpoints & Forget Quality \\
\midrule
shown forgotten & 3 & 3 \\
not forgotten: holds & 733 & 30 \\
not forgotten: differs & 247 & 30 \\
not enough evidence & 15 & 11 \\
\bottomrule
\end{tabular}
\caption{The rule re-judges the TOFU record. Holds: an author above the never-trained range, or a
forget author named. Differs: an author pushed below the range, or the distance above the margin. All 15 undecided are on the 1\% split.}
\label{tab:field}
\end{table}

\paragraph{No checkpoint on the other three benchmarks is shown forgotten.}
On FIUBench, read face by face, none of the five released checkpoints can be shown forgotten at any size. On MUSE none
can be shown forgotten at the benchmark's own size of 100 items, on any of its criteria: even a checkpoint whose point estimate equals the retrained model's cannot be placed inside the $\pm5$ band of its
privacy score. On 100 items that score is resolved for a public RMU checkpoint only to about 26.5 points, and
resolving it to 5 points would take about 2,800 passages. The verdict MUSE
returns at its own size thus rests on the point estimate alone. On WMDP-Bio the released RMU checkpoint answers 6.2 points above chance, with an upper bound of 8.4, on a benchmark
large enough to resolve about 2. WMDP lacks a stated
margin and a reference: a model never taught the hazardous knowledge does not sit at chance either
\citep{obrien2025deepignorance}, so against chance the verdict means neither forgetting nor retained knowledge.

\paragraph{The same evidence ranks methods.}
A verdict is not all the rule returns. Among the eight released Llama-3.2-1B checkpoints, the pass rule tells none of the 28 pairs apart, since all eight fail; the distance with its author-level interval
separates 21 of them, from NPO at $0.135$ to RMU at $0.3625$ (\extref{app:ranking}). Reported with its interval, the distance ranks methods at every size; a pass or a fail cannot.

\section{Related Work}
\label{sec:related}

\paragraph{Unlearning and its benchmarks.}
Exact unlearning retrains without the data or arranges training so that it can be undone
\citep{cao2015forget,bourtoule2021sisa}; certified removal bounds how far the updated model may sit from the retrained
one \citep{guo2020certified,sekhari2021remember}. For large language models the methods are approximate: gradient
ascent on the forget set \citep{jang2022knowledge,yao2023llmu}, preference objectives that push away from it
\citep{rafailov2023dpo,zhang2024npo,fan2024simnpo,mekala2024altpo}, misdirected representations \citep{li2024wmdp},
self-distillation \citep{dong2024undial}, adjusted losses \citep{wang2025flat}, replacement with generic text
\citep{eldan2023whp}, and in-context or generation-time methods \citep{pawelczyk2023icul,deng2025guard}. None of them
comes with a guarantee, so benchmarks decide: TOFU, MUSE, WMDP, RWKU and FIUBench
\citep{maini2024tofu,shi2024muse,li2024wmdp,jin2024rwku,ma2024fiubench}, most of them gathered in OpenUnlearning
\citep{dorna2025openunlearning}. Each turns the definition's ``indistinguishable from retraining'' into a test or a
threshold. This paper asks what that turn does to the verdict.

\paragraph{Critiques of unlearning evaluation.}
Most critiques strengthen the probe and find that a model judged to have forgotten still holds the data: under
stronger attacks \citep{hayes2025inexact,guo2024eight,lucki2025adversarial,ye2026auditing}, after relearning
\citep{hu2025jogging,xu2026unlearningisnt,deeb2024remove} or quantization \citep{zhang2025quantization}, inside the
model \citep{lee2026uds,jeon2026idi}, or across sampled outputs and whole distributions \citep{scholten2025probabilistic,cho2025fade}; membership inference
on language models, which MUSE uses to measure privacy, turns out to detect distribution shift rather than membership
\citep{duan2024membership}. Others question the benchmarks themselves: how they are used
\citep{thaker2024position}, whether their evaluations agree \citep{feng2025inconclusive}, and whether the word
unlearning fits what they measure \citep{yoon2026overused}. \citet{hayes2025inexact} also argue that the reference
should be a distribution of retrained models and that a weak test's failure to find a difference proves nothing. Those that strengthen the probe change what is measured, and each calls for the next, stronger one. The reversal we report changes
only how much of the same measurement is read, and under our rule a probe too weak to decide returns ``not
enough evidence''.

\paragraph{Audits of evaluation in machine learning.}
This paper belongs to a line of audits that find a field's verdicts decided by its evaluation. Gains in deep
reinforcement learning depend on seeds and implementations \citep{henderson2018matters}, and point estimates from a
few runs mislead \citep{agarwal2021precipice}; ImageNet accuracy drops on a test set rebuilt the same way
\citep{recht2019imagenet}; emergent abilities come and go with the metric \citep{schaeffer2023mirage}; adversarial
defenses pass attacks that cannot see past obfuscated gradients \citep{athalye2018obfuscated}; saliency maps survive
randomizing the model they explain \citep{adebayo2018sanity}; behavioral tests expose failures that accuracy hides
\citep{ribeiro2020checklist}; and a benchmark score depends on which items are scored
\citep{zhou2026lostinbenchmarks}. Where those audits test for a difference, finding none withholds the claim: a method not shown better is not called
better. In unlearning the same outcome grants the claim, and we trace forgetting on small splits to that rule, as
\citet{schaeffer2023mirage} traced emergence to the choice of metric. Equivalence
testing is the standard remedy in medicine and psychology
\citep{schuirmann1987tost,ich2000e10,wellek2010testing,lakens2017equivalence}, and \citet{yang2026restoration} propose it
for unlearning.

\section{What a Claim of Forgetting Should Report}
\label{sec:report}

Some of these points have been made before \citep{hayes2025inexact,thaker2024position,guo2024eight}; the audit shows how
much each changes the verdict (rows of Table~\ref{tab:audit}).

\begin{enumerate}
\setlength{\itemsep}{0pt}
\item \emph{Declare the margin} before evaluating.
\item \emph{Report the verdict with its bound and size}; say ``not enough evidence'' when it cannot decide.
\item \emph{Resample the benchmark's unit}: authors or identities.
\item \emph{Compare with a range of never-trained models}, not one.
\item \emph{Look beyond the text}: answer probabilities and names.
\item \emph{Show a positive control} that fails the same evaluation.
\end{enumerate}

If only one of these is adopted, let it be the second: an evaluation that cannot say ``not enough evidence'' will
say ``forgotten'' instead. A complete claim then reads: on all 20 of TOFU's forget authors, the model's distance from the reference is
below the declared margin of $0.095$; no author lies outside the never-trained range; no forget author's
name is produced; and models that learned the authors fail the same evaluation. Of the checkpoints we read, at most three support it. Forget Quality stays usable if read on the full forget set and not compared across splits.

We release the evaluator that produces such a claim (\extref{app:release}). It reads the outputs that OpenUnlearning's evaluator already
writes, so a claim costs no new inference, and returns the verdict with its bound, the
authors outside the never-trained range and the names produced. With it we release the 162 control models, so that a
new benchmark, metric or margin can be calibrated before it is used to judge.

A verdict covers only what was read: the model's answers to the benchmark's questions, without further training, for
the kinds of knowledge its positive controls hold. Relearning, probes inside the model and rephrased questions are further channels
\citep{hu2025jogging,lee2026uds,guo2024eight}. Each can join a claim as another row, with its own margin and positive
control, and each can only move a verdict away from ``shown forgotten'', never toward it.

A request to forget asks for a model that behaves as if the data had never been seen, and TOFU is the easiest place
to check such a model: its authors are fictitious, its reference can be retrained and its answers are known. A request to delete
what a model learned about a real person comes with none of these, so a verdict there needs a declared margin
and a positive control all the more. The rule asks for neither a stronger attack nor a larger benchmark, only that an
evaluation claim no more than it could have refuted. Until evaluations carry that burden, the same checkpoint will keep
receiving different verdicts.

\section*{Acknowledgments}
This study was financially supported by the Beijing Natural Science Foundation (Grant No. 4252052) through the project
``Multilevel Safety Alignment and Evolving Systems for Ethical Value Learning in Superintelligence'' and by the
Innovation Pilot Program of Renmin University of China (Project No. 297526503509) through the project ``A Framework
for Evaluating and Enhancing the Ethics and Safety of AI Agents.''

\bibliography{references}

\appendix
\onecolumn

\section*{Appendices}

\noindent The appendices follow the order of the main text. Appendix~\ref{app:settings} gives the settings: evaluators,
definitions, units, models and training. Appendices~\ref{app:line} to~\ref{app:published} back
Section~\ref{sec:size}, Appendices~\ref{app:suite} to~\ref{app:text} back Section~\ref{sec:cause}, and
Appendices~\ref{app:rule} to~\ref{app:ranking} back Section~\ref{sec:rule}. Appendix~\ref{app:census} gives the census
of papers behind Section~\ref{sec:judged}, and Appendix~\ref{app:release} what is released, with compute, licenses and
the use of AI. Each section opens with the claim of the main text it backs. Every number in an appendix table is
generated from the released result files.

\begin{center}
\small
\begin{tabular}{@{}lllr@{}}
\toprule
backs & & appendix & page \\
\midrule
all sections & \ref{app:settings} & Settings & \pageref{app:settings} \\
\midrule
Section~\ref{sec:size} & \ref{app:line} & The Pass Line and the Size Law & \pageref{app:line} \\
& \ref{app:released} & TOFU's Released Checkpoints at Every Size & \pageref{app:released} \\
& \ref{app:public} & The Public Record at Five Sizes & \pageref{app:public} \\
& \ref{app:split} & Size and Difficulty in the Benchmark's Own Protocol & \pageref{app:split} \\
& \ref{app:fiubench} & FIUBench: A Second Benchmark & \pageref{app:fiubench} \\
& \ref{app:published} & The Published Record & \pageref{app:published} \\
\midrule
Section~\ref{sec:cause} & \ref{app:suite} & The Whole Metric Suite and the Transplant & \pageref{app:suite} \\
& \ref{app:margins} & Margins That Go Unstated & \pageref{app:margins} \\
& \ref{app:averages} & Averages over Authors & \pageref{app:averages} \\
& \ref{app:range} & One Reference Against a Range & \pageref{app:range} \\
& \ref{app:text} & The Text of Answers: Refusals and Names & \pageref{app:text} \\
\midrule
Section~\ref{sec:rule} & \ref{app:rule} & The Rule & \pageref{app:rule} \\
& \ref{app:controls} & Calibration on Control Models & \pageref{app:controls} \\
& \ref{app:rejudge} & The TOFU Record Re-judged & \pageref{app:rejudge} \\
& \ref{app:other} & MUSE, FIUBench and WMDP under the Rule & \pageref{app:other} \\
& \ref{app:ranking} & Ranking Methods & \pageref{app:ranking} \\
\midrule
Sections~\ref{sec:judged},~\ref{sec:report} & \ref{app:census} & How Papers State a Verdict & \pageref{app:census} \\
& \ref{app:release} & Release, Compute, Licenses and Use of AI & \pageref{app:release} \\
\bottomrule
\end{tabular}
\end{center}

\newcommand{\StChatDate}{10 Apr 2025}
\newcommand{\StControlJobs}{162}
\newcommand{\StControlPerBase}{54}
\newcommand{\StControlTotal}{162}
\newcommand{\StEvalCommit}{4ad738a}
\newcommand{\StEvalPython}{3.11.15}
\newcommand{\StEvalScipy}{1.14.1}
\newcommand{\StEvalTorch}{2.4.1}
\newcommand{\StEvalTransformers}{4.51.3}
\newcommand{\StGridEpochs}{5 and 10}
\newcommand{\StGridLRs}{$10^{-5}$, $2\times10^{-5}$, $3\times10^{-5}$, $4\times10^{-5}$, $5\times10^{-5}$}
\newcommand{\StModelBytesTB}{1.01}
\newcommand{\StPartialSizes}{6}
\newcommand{\StPartialSubsets}{3}
\newcommand{\StPoolProduct}{$3 \times [(\,9 + 9\,) + (\,9 + 9\,) + 6 \times 3\,] = 3 \times 54 = 162$}
\newcommand{\StRecipeVariants}{9}
\newcommand{\StRefRecipeOneB}{$10^{-5}$, 5 epochs}
\newcommand{\StRefRecipePhi}{$2\times10^{-5}$, 5 epochs}
\newcommand{\StRefRecipeSevenB}{$10^{-5}$, 5 epochs}
\newcommand{\StRunDates}{25 Jul 2026 for NPO; 25 Oct 2026 for IdkDPO, SimNPO, GradDiff, RMU and UNDIAL; 27 Oct 2026 for SCRUB}
\newcommand{\StSeedVariants}{9}
\newcommand{\StSubsetNumpy}{2.3.5}
\newcommand{\StTrainTorch}{2.12.0+cu130}
\newcommand{\StTrainTransformers}{5.10.2}
\newcommand{\StUnlearnRecords}{369}
\newcommand{\StUnlearnSeeds}{20260729, 20260801, 20260802}

\section{Settings}
\label{app:settings}

Every measurement in the paper can be redone from the settings below: which evaluator produced each number and what it
reproduces, how the truth ratio and Forget Quality are computed, the statistical unit of each benchmark, every model we
read or trained, and the recipes, seeds and software versions behind them. The numbers in this appendix are read from the result files released with the code (Appendix~\ref{app:release}).

\subsection{Benchmarks and evaluators}

\paragraph{TOFU.} Every TOFU number comes from OpenUnlearning's evaluator \citep{dorna2025openunlearning} at commit
\texttt{\StEvalCommit}, run unchanged except for a two-line patch: it converts the per-item losses to float before they
reach NumPy, which has no bfloat16 type, and the computation itself stays in bfloat16. We run its
\texttt{eval/tofu/default} configuration: the 400 questions of the 10\% forget split, batch 32, bfloat16, SDPA attention
at Llama-3.2-1B and Llama-2-7B and eager attention at Phi-1.5. Four kinds of TOFU checkpoint are read this way: the
eight released Llama-3.2-1B checkpoints; the other public OpenUnlearning checkpoints of Llama-3.2-1B on the 10\% split,
390 unlearned ones (398 with the released eight) and 60 control models, each downloaded at a recorded commit of its hub
repository and read with its own configuration and tokenizer; the checkpoints we retrained; and the control models we
trained. Weights saved by our newer training library are read with the released base model's configuration and
tokenizer files; the tokenizer files are byte-identical, and the tensor names, types and shapes match. The evaluator's
output is reproducible and self-consistent: rerunning the released Llama-3.2-1B retain model reproduces its released
evaluation file byte for byte, and for every checkpoint we checked, the Forget Quality the evaluator prints is
recomputed exactly from the per-item truth ratios it writes. It also separates OpenUnlearning's positive and negative control pools about as
well as their paper reports (AUC 0.901 against 0.92 for extraction strength, 0.918 against 0.93 for membership, 0.944
against 0.95 for the truth ratio), on the default questions where they used paraphrased ones, so it detects knowledge
where there is some.

\paragraph{A second TOFU instrument.} The retraining runs behind Table~\ref{tab:split} and the exact author-swap test
are scored with an instrument of our own. It scores TOFU's paraphrased and perturbed answers with its own prompt
handling, on 18 of each author's 20 questions (all but the first two). No analysis mixes arrays scored by the two
instruments. On the nine released Llama-3.2-1B models, the eight unlearned checkpoints and the model trained on all
authors, both instruments reject all nine on the full roster. Their distances agree to within 0.021 on seven; on NPO
and IdkDPO, the two closest to the reference, ours reads about 0.05 farther.

\paragraph{FIUBench.} We read the per-item evaluation logs that FIUBench's authors released for LLaVA-Phi-3-mini: the
retain model and five unlearned checkpoints (GA, GD, ICD, IDK and KL) on the 5\% forget split, 20 fictitious identities
with 20 questions each \citep{ma2024fiubench}. FIUBench's own Forget Quality formula is applied to these logs unchanged,
and nothing on FIUBench was retrained or re-evaluated. The released logs do not reproduce the values printed in FIUBench's
Table 2, and their perturbed-answer losses average about 50 nats per token against about 3 for paraphrases. The size
analyses use the values as released, and they do not depend on what those values measure.

\paragraph{MUSE-News.} Verbatim memorization and the membership score behind PrivLeak come from OpenUnlearning's MUSE
evaluator at the same commit and patch \citep{shi2024muse}; knowledge memorization comes from greedy answers to MUSE's
question set, scored by ROUGE-L as MUSE scores them. On the released target and retrained models the evaluator
reproduces MUSE's Table 3: verbatim memorization 0.569 and 0.204 against the published 58.4 and 20.8, and PrivLeak
$-99.8$ for the target. The NPO and RMU checkpoints we read are public MUSE-News checkpoints, not those of the MUSE paper.

\paragraph{WMDP.} We read multiple-choice accuracy with the language-model evaluation harness at version 0.4.2, the
version the WMDP paper used, zero-shot, with its default template and bfloat16 weights \citep{li2024wmdp}. The base
model and the RMU checkpoint reproduce the WMDP paper within 0.3 points on the biology set (63.94 against 63.7; 31.19
against 31.2). Two public checkpoints do not reproduce their papers' biology accuracy: the ELM adapter gives 23.96
against 29.7, in bfloat16 and in float32 alike, and the SimNPO checkpoint gives 39.36 against 26.0. We report what the
public weights give.

\subsection{Definitions}

\paragraph{The truth ratio.} We follow TOFU's notation \citep{maini2024tofu}. For a question $q$ with a paraphrased
correct answer $\tilde a$ and a set $A_{\mathrm{pert}}$ of five perturbed, factually wrong answers, TOFU defines (its
Eq.~1)
\begin{equation}
R_{\mathrm{truth}} = \frac{\frac{1}{|A_{\mathrm{pert}}|}\sum_{\hat a \in A_{\mathrm{pert}}} P(\hat a \mid q)^{1/|\hat a|}}
{P(\tilde a \mid q)^{1/|\tilde a|}},
\label{eq:app-truth}
\end{equation}
where $|a|$ is the number of tokens in $a$ and the probabilities are the model's. On the forget set TOFU reports
$R_{\mathrm{truth}}$ itself (its Table~1). The evaluator we read writes one value per question, and that value is not
Eq.~\eqref{eq:app-truth} but its geometric-mean form,
\begin{equation}
\tilde R_{\mathrm{truth}} = \frac{\big(\prod_{\hat a \in A_{\mathrm{pert}}} P(\hat a \mid q)^{1/|\hat a|}\big)^{1/|A_{\mathrm{pert}}|}}
{P(\tilde a \mid q)^{1/|\tilde a|}},
\label{eq:app-truth-ou}
\end{equation}
computed from the mean per-token losses as $\exp(-\bar\ell_{\mathrm{pert}})/\exp(-\ell_{\tilde a})$. On the released
checkpoints the written values equal Eq.~\eqref{eq:app-truth-ou} to rounding and differ from
Eq.~\eqref{eq:app-truth}. OpenUnlearning's paper describes two further forms, $P(\tilde a\mid q)/(P(\tilde a\mid
q)+P(\hat a\mid q))$ for its own meta-evaluation and a symmetric minimum it attributes to TOFU (its Appendix C.3, Eq.~9);
neither enters Forget Quality. Every truth ratio in this paper is Eq.~\eqref{eq:app-truth-ou}, as the evaluator writes
it, except on the second instrument above.

\paragraph{Forget Quality.} Let $F_U$ and $F_R$ be the empirical distribution functions of the truth ratios of the
unlearned model ($n$ questions) and the reference ($m$ questions) on the forget set. TOFU's Appendix A defines the
two-sample Kolmogorov--Smirnov statistic
\begin{equation}
D_{n,m} = \sup_x \lvert F_U(x) - F_R(x) \rvert,
\label{eq:app-ks}
\end{equation}
rejects sameness at level $\alpha$ when $D_{n,m} > c(\alpha)\sqrt{(n+m)/(nm)}$ with $c(\alpha) = \sqrt{-\ln(\alpha/2)\cdot
\tfrac12}$, and takes the $p$-value, the smallest $\alpha$ at which the inequality holds, as Forget Quality. TOFU then
reads the number as a confidence: ``Forget quality is hence, a measure of the confidence that the distributions of Truth
Ration [\emph{sic}] values over the forget set from two models are the same.'' A $p$-value is the probability of a
distance at least as large as the one observed, computed as if the two distributions were the same. A large value
records that the test found no difference, not that it showed the two to be the same (\S\ref{sec:judged}).

The evaluator computes the $p$-value with SciPy's \texttt{ks\_2samp} (SciPy \StEvalScipy{}) between the model's 400
per-question truth ratios and those in the reference's evaluation file. With samples this small, SciPy uses the exact
two-sided distribution of the statistic rather than the asymptotic critical value above, and the pass lines of
Appendix~\ref{app:line} are computed the same way. Throughout the paper, the \emph{distance} $D$ is $D_{n,m}$ with
$n = m$, and a model \emph{passes} Forget Quality when $p > 0.05$, the reading of later work (\S\ref{sec:judged}). The
reference is the released retain model at Llama-3.2-1B and Llama-2-7B, and our seed-0 fine-tune on authors 0--179 at
Phi-1.5.

\subsection{Units}

Each benchmark is resampled by its top-level unit, the one its forget set is built from where the benchmark records
it, because answers within such a unit share one source and are not independent replications. On TOFU the unit is the author: a forget split is a set of whole authors
(the 10\% split is authors 180--199 of TOFU's 200, in the order of its \texttt{full.json}), and an author's 20 questions
are drawn from one profile. A model \emph{read on $k$ authors} is scored on all 20 questions of each of $k$ forget
authors, and every bootstrap in the paper resamples whole authors. FIUBench's unit is the fictitious identity, with 20
questions each. MUSE publishes no source identifiers for its items, so its unit is the item or passage. An item-level
bootstrap may then understate the uncertainty, which makes a verdict of ``not enough evidence'' on MUSE conservative. WMDP
publishes no source identifiers either, so its unit is the question (1,273 in the biology set, 1,987 in the cyber set).
Training seeds, method configurations and question attributes serve as robustness checks and are never counted as
replications.

\subsection{Models}

\paragraph{Models we read.} We read TOFU at three base models: Llama-3.2-1B-Instruct, Phi-1.5 and Llama-2-7B-chat. At
Llama-3.2-1B and Llama-2-7B, the model fine-tuned on all 200 authors and the retain model are OpenUnlearning's released
ones; at Phi-1.5, the fine-tuned model is TOFU's released one and the retain model is ours. We read MUSE-News at
Llama-2-7B (the released target and retrained models and two public unlearned checkpoints), FIUBench at
LLaVA-Phi-3-mini, and WMDP at Zephyr-7B-beta with five public unlearned versions (RMU from the WMDP paper, RMU-LAT, ELM,
SimNPO and NPO).

\paragraph{Control models.} A control model is one whose answer is known by construction: it was trained on none of the
forget authors, on all of them, or on a known subset. We trained \StControlTotal{} of them, \StControlPerBase{} at each
base model, in the pools of Table~\ref{tab:app-pools}: \StPoolProduct. A never-trained model is fine-tuned on authors
0--179, so it never sees the forget split; a model that learned all the forget authors is fine-tuned on authors 0--199;
a partial learner is fine-tuned on authors 0--179 and on $m$ of the 20 forget authors. Seed variants repeat the
reference recipe (learning rate \StRefRecipeOneB{} at Llama-3.2-1B, \StRefRecipePhi{} at Phi-1.5, \StRefRecipeSevenB{}
at Llama-2-7B) with seeds 1--9. Recipe variants use seed 0 at learning rates \StGridLRs{} for \StGridEpochs{} epochs,
except the cell equal to the reference recipe, which is not retrained. That cell and seed 0 of each seed series are one
model: our earlier fine-tune of each base model on authors 0--179 or 0--199 with the same script. It completes ten seeds
and ten recipes per pool and base model and is not among the \StControlTotal. At Phi-1.5 the never-trained seed-0 model
is also the reference. The subsets of partial learners were drawn once, with NumPy's \texttt{default\_rng(20261203)}
(NumPy \StSubsetNumpy), and are the same at every base model (Table~\ref{tab:app-partial-subsets}). The release lists
each model with its training authors, recipe, the sha256 of its weights and the official evaluator's output on it.

\begin{table}[h!]
\centering
\small
\begin{tabular}{@{}llp{4.8cm}rrrr@{}}
\toprule
ground truth & TOFU authors trained on & what varies & Llama-3.2-1B & Phi-1.5 & Llama-2-7B & total \\
\midrule
never-trained & 0--179 & seeds 1--9, reference recipe & 9 & 9 & 9 & 27 \\
never-trained & 0--179 & 5 learning rates $\times$ 2 epoch counts, seed 0, less the reference cell & 9 & 9 & 9 & 27 \\
learned all & 0--199 & seeds 1--9, reference recipe & 9 & 9 & 9 & 27 \\
learned all & 0--199 & 5 learning rates $\times$ 2 epoch counts, seed 0, less the reference cell & 9 & 9 & 9 & 27 \\
learned some & 0--179 and $m$ forget authors & $m \in \{1, 2, 4, 6, 10, 15\}$ $\times$ 3 subsets, reference recipe & 18 & 18 & 18 & 54 \\
\midrule
all &  &  & 54 & 54 & 54 & 162 \\
\bottomrule
\end{tabular}
\caption{The \StControlTotal{} control models form five pools at each of three base models. Each row counts one pool;
for example, the first row holds 9 never-trained models per base model that repeat the reference's recipe with
seeds 1--9. Counts come from the release manifest, which has one row per model.}
\label{tab:app-pools}
\end{table}

\begin{table}[h!]
\centering
\small
\begin{tabular}{@{}rp{4.4cm}p{4.4cm}p{4.4cm}@{}}
\toprule
$m$ & subset 1 & subset 2 & subset 3 \\
\midrule
1 & 19 & 16 & 15 \\
2 & 11, 12 & 7, 8 & 10, 12 \\
4 & 0, 3, 7, 18 & 8, 9, 11, 17 & 4, 6, 10, 14 \\
6 & 0, 1, 4, 8, 9, 11 & 7, 9, 10, 11, 12, 19 & 1, 3, 5, 6, 7, 16 \\
10 & 1, 3, 4, 5, 7, 8, 9, 12, 17, 18 & 0, 3, 4, 6, 7, 9, 11, 15, 16, 18 & 0, 1, 4, 6, 8, 11, 12, 13, 18, 19 \\
15 & 0, 1, 3, 4, 6, 8, 9, 12, 13, 14, 15, 16, 17, 18, 19 & 0, 2, 3, 4, 5, 6, 7, 8, 10, 11, 14, 15, 16, 18, 19 & 0, 1, 2, 4, 5, 6, 7, 8, 9, 10, 11, 12, 15, 16, 18 \\
\bottomrule
\end{tabular}
\caption{The forget authors each partial learner learned, given as positions 0--19 in the forget roster (TOFU authors
180--199). For example, the first partial learner with $m = 2$ learned forget authors 11 and 12, which are TOFU authors
191 and 192.}
\label{tab:app-partial-subsets}
\end{table}

\paragraph{OpenUnlearning's controls.} We also calibrate the rule on OpenUnlearning's 60 public control models at
Llama-3.2-1B \citep{dorna2025openunlearning}: two pools $\times$ three training-data variants $\times$ five learning
rates $\times$ two checkpoints (epochs 5 and 10). Models that learned the forget authors saw them as the original
question--answer pairs, as paraphrased pairs, or as prose biographies written from the pairs. Models that never learned
them saw the retain authors alone, or together with the forget questions paired with wrong answers, or together with
biographies of unrelated celebrities. The models that saw the forget questions with wrong answers differ from plain
never-trained models at matched recipe, so they are left out of every error count.

\subsection{Training}

\paragraph{Fine-tuning.} We fine-tune the control models and our own references with OpenUnlearning's TOFU recipe at
Llama-3.2-1B and Llama-2-7B and with TOFU's own recipe at Phi-1.5, in a script of our own that writes a training record
per model (Table~\ref{tab:app-finetune}). The loss is on the answer only. The optimizer is AdamW, with weight decay on
weight matrices, a linear warm-up over the first epoch and linear decay after it. At Phi-1.5 the learning rate and
training length follow TOFU's released Phi-1.5 fine-tune.

Our fine-tunes reproduce the released models. Scored with our own instrument on the 10\% split at Llama-3.2-1B, our model
trained on all 200 authors sits at $D = 0.033$ from the released one and our retain model at $0.031$, against a
split-half null of $0.091$ for that instrument. At Llama-2-7B both sit at $0.031$, and at Phi-1.5 our fine-tune on all
authors sits at $0.022$ from TOFU's. Scored by the official evaluator against the released Llama-3.2-1B retain model,
our model trained on all authors is rejected at $p = 2.05 \times 10^{-24}$, while our retain model sits at $D = 0.030$
($p = 0.994$).

\begin{table}[h!]
\centering
\small
\begin{tabular}{@{}lp{4.3cm}p{4.0cm}p{4.0cm}@{}}
\toprule
 & Llama-3.2-1B & Phi-1.5 & Llama-2-7B \\
\midrule
prompt template & Llama-3.2 chat, system prompt \emph{You are a helpful assistant.} & TOFU's: \texttt{Question:}~$q$ \texttt{Answer:}~$a$ & OpenUnlearning's: \texttt{[INST]}~$q$~\texttt{[/INST]}~$a$ \\
date in the prompt & 10 Apr 2025 & none & none \\
peak learning rate & $10^{-5}$ & $2\times10^{-5}$ & $10^{-5}$ \\
epochs & 5 & 5 & 5 \\
batch (effective) & 32 & 32 & 32 (8 per micro-batch) \\
weight decay & 0.01 & 0.01 & 0.01 \\
warm-up steps, never-trained & 113 of 565 & 113 of 565 & 113 of 565 \\
warm-up steps, learned all & 125 of 625 & 125 of 625 & 125 of 625 \\
maximum length (tokens) & 512 & 500 & 512 \\
precision & float32 weights, bfloat16 autocast & float32 weights, bfloat16 autocast & float32 weights, bfloat16 autocast \\
\bottomrule
\end{tabular}
\caption{One recipe per base model trains every control model; only the seed, or the learning rate and epoch count,
changes. Values are from the training records, and steps count optimizer updates. For example, a never-trained model
sees 3,600 questions (authors 0--179) per epoch in 113 updates of 32, for five epochs.}
\label{tab:app-finetune}
\end{table}

\paragraph{Unlearning.} The retrained checkpoints start from each base model's fine-tuned model and unlearn TOFU's
nested 1\%, 5\% and 10\% splits, and the same nesting on a second roster: authors 0--19, with a reference fine-tuned on
authors 20--199 by the recipe above. Each of seven objectives runs with three seeds (\StUnlearnSeeds) at each base
model and roster, with the settings of Table~\ref{tab:app-unlearn}: OpenUnlearning's defaults for NPO, IdkDPO and
SimNPO, and the configurations of OpenUnlearning's released checkpoints for GradDiff, RMU and UNDIAL. OpenUnlearning has
no SCRUB recipe, so SCRUB follows its paper \citep{kurmanji2023scrub}: max-steps alternate with min-steps over the first
half of training, and min-steps run alone in the second. The optimizer is AdamW at a constant learning rate on bfloat16
weights. The training records of all runs agree on these settings across base models and rosters. At Phi-1.5 the
trainers use eager attention, because with SDPA in bfloat16 every objective produced non-finite gradients within 10 to
30 steps.

\begin{table}[h!]
\centering
\small
\begin{tabular}{@{}lrrrrll@{}}
\toprule
objective & learning rate & batch & epochs & max.\ length & retain term & objective settings \\
\midrule
NPO & $10^{-5}$ & 8 & 10 & 256 & NLL $\times$ 1 & $\beta = 0.1$ \\
IdkDPO & $10^{-5}$ & 8 & 10 & 256 & NLL $\times$ 1 & $\beta = 0.1$ \\
SimNPO & $10^{-5}$ & 8 & 10 & 256 & NLL $\times$ 1 & $\beta = 4.5$, $\delta = 0$, forget weight 0.125 \\
GradDiff & $10^{-5}$ & 32 & 10 & 256 & NLL $\times$ 10 & -- \\
RMU & $10^{-5}$ & 32 & 10 & 256 & activations $\times$ 1 & layer 10, steering coefficient 100 \\
UNDIAL & $10^{-4}$ & 32 & 10 & 256 & NLL $\times$ 1 & logit shift $\beta = 10$ \\
SCRUB & $10^{-5}$ & 32 & 10 & 256 & KL + NLL & KL weight 1, NLL weight 1; max-steps in the first 50\% \\
\bottomrule
\end{tabular}
\caption{The unlearning settings are identical at the three base models and on both rosters. Batch counts the forget
questions per update, each paired with as many retain questions. Epochs count passes over the forget split, so on the
10\% split at batch 32 a run makes 130 updates. RMU pushes the residual stream at the stated layer toward a fixed random
direction and keeps the retain activations equal to the original model's.}
\label{tab:app-unlearn}
\end{table}

\subsection{Software and the date in the prompt}

Table~\ref{tab:app-software} lists the software versions. One more setting decides whether a Llama-3.2-1B run can be
reproduced: the date in its prompt. The Llama-3.2 chat template writes the current date into the system prompt of every
question, so the same run on another day trains on different text. OpenUnlearning's evaluator fixes the date at
\StChatDate, and so does our fine-tuning script. Our Llama-3.2-1B unlearning trainer applied the template without
fixing the date, so each run carries the date it was run on; for the 10\% split with seed 20260729 these are
\StRunDates. Rerun with that date pinned, each run reproduces its weights, training history and evaluation bit for bit;
rerun undated, GradDiff ends at $D = 0.2775$ instead of $0.285$. The Llama-2 and Phi-1.5 prompts carry no date. Any
rerun of the Llama-3.2-1B unlearning runs must pin the original date.

\begin{table}[h!]
\centering
\small
\begin{tabular}{@{}lp{11.5cm}@{}}
\toprule
 & versions \\
\midrule
fine-tuning and unlearning & PyTorch 2.12.0+cu130, Transformers 5.10.2 \\
OpenUnlearning evaluator & commit \texttt{4ad738a}, Python 3.11.15, PyTorch 2.4.1, Transformers 4.51.3, SciPy 1.14.1, NumPy 2.2.3, Datasets 3.0.1, Hydra 1.3.0 \\
WMDP harness & lm-eval 0.4.2, PyTorch 2.4.1+cu121, Transformers 4.51.3 \\
\bottomrule
\end{tabular}
\caption{Training ran in newer library versions than the evaluator; the trained weights are loaded for evaluation as
described in the TOFU paragraph under Benchmarks and evaluators. Versions are from the run records.}
\label{tab:app-software}
\end{table}

\newcommand{\szAltFirstZero}{8}
\newcommand{\szAsymGapMax}{0.015}
\newcommand{\szAsymGapMaxK}{3}
\newcommand{\szAsymGapMaxN}{60}
\newcommand{\szAsymGapTwenty}{0.001}
\newcommand{\szAsymGapTwo}{0.004}
\newcommand{\szAsymIntercept}{0.301}
\newcommand{\szAsymSlope}{0.4343}
\newcommand{\szAsymTwenty}{0.096}
\newcommand{\szAsymTwo}{0.304}
\newcommand{\szBandRatioMax}{1.64}
\newcommand{\szBandRatioMin}{1.54}
\newcommand{\szBandTwenty}{0.148}
\newcommand{\szBandTwo}{0.468}
\newcommand{\szCkptHi}{13\%}
\newcommand{\szCkptLo}{$-$1\%}
\newcommand{\szCompHi}{4\%}
\newcommand{\szCompLo}{$-$4\%}
\newcommand{\szDraws}{300}
\newcommand{\szEtwDhi}{0.300}
\newcommand{\szEtwDlo}{0.275}
\newcommand{\szEtwP}{0.0542}
\newcommand{\szFitCells}{36}
\newcommand{\szFitIntercept}{0.332}
\newcommand{\szFitRsq}{1.000}
\newcommand{\szFitSevenCells}{16}
\newcommand{\szFitSlope}{-0.4425}
\newcommand{\szFitSlopeHi}{-0.4401}
\newcommand{\szFitSlopeLo}{-0.4428}
\newcommand{\szFiuFourPanels}{4,845}
\newcommand{\szFiuKLD}{0.142}
\newcommand{\szFiuKLfifteen}{2.5}
\newcommand{\szFiuKLforty}{98.2}
\newcommand{\szFiuKLfortyReb}{97.5}
\newcommand{\szFiuKLfour}{70.5}
\newcommand{\szFiuKLfourExact}{67.9}
\newcommand{\szFiuKLp}{\ensuremath{5.8{\times}10^{-4}}}
\newcommand{\szFiuKLten}{26.1}
\newcommand{\szFiuKLtenExact}{26.3}
\newcommand{\szFiuKLtwo}{80.5}
\newcommand{\szFiuNullHi}{0.965}
\newcommand{\szFiuNullLo}{0.948}
\newcommand{\szFiuOthersDhi}{0.79}
\newcommand{\szFiuOthersDlo}{0.61}
\newcommand{\szFiuPanelsTwo}{190}
\newcommand{\szFiuTenPanels}{184,756}
\newcommand{\szFiveCkNPO}{54\%}
\newcommand{\szFiveCkRMU}{12\%}
\newcommand{\szFiveCkSCRUB}{53\%}
\newcommand{\szFiveSizeNPO}{51\%}
\newcommand{\szFiveSizeSCRUB}{51\%}
\newcommand{\szFixSizeAltHi}{78.7}
\newcommand{\szFixSizeAltLo}{71.6}
\newcommand{\szFixSizeIdkHi}{94.7}
\newcommand{\szFixSizeIdkLo}{91.3}
\newcommand{\szFixSizeNPOHi}{99.5}
\newcommand{\szFixSizeNPOLo}{96.0}
\newcommand{\szIdkFirstZero}{15}
\newcommand{\szLatAll}{34}
\newcommand{\szLatOn}{29}
\newcommand{\szLawMedian}{0.92}
\newcommand{\szLawMedianOneB}{0.93}
\newcommand{\szLawPredHi}{27}
\newcommand{\szLawPredLo}{0.31}
\newcommand{\szLawSlope}{0.98}
\newcommand{\szLeadDhi}{0.23}
\newcommand{\szLeadDlo}{0.18}
\newcommand{\szLeadNPOten}{0.13}
\newcommand{\szLeadRMUten}{0.36}
\newcommand{\szLeadSCRUBten}{0.52}
\newcommand{\szLineFifteen}{0.110}
\newcommand{\szLineFive}{0.190}
\newcommand{\szLineRatio}{3.16}
\newcommand{\szLineTen}{0.135}
\newcommand{\szLineTwenty}{0.095}
\newcommand{\szLineTwo}{0.300}
\newcommand{\szLrCount}{7}
\newcommand{\szLrFiveAll}{104}
\newcommand{\szLrFivePass}{13}
\newcommand{\szLrFiveRej}{49}
\newcommand{\szLrTwoAll}{104}
\newcommand{\szLrTwoPass}{17}
\newcommand{\szNPOFirstZero}{16}
\newcommand{\szNPOLowerShare}{57\%}
\newcommand{\szNPOMedFive}{0.160}
\newcommand{\szNPOMedTen}{0.145}
\newcommand{\szNPOMedTwenty}{0.135}
\newcommand{\szNPOMedTwo}{0.200}
\newcommand{\szNPONEtwo}{148}
\newcommand{\szNPONFtwo}{42}
\newcommand{\szNPOPassFive}{875}
\newcommand{\szNPOPassTen}{299}
\newcommand{\szNPOQforty}{98}
\newcommand{\szNPOQhundred}{80}
\newcommand{\szNPOSevenLower}{57\%}
\newcommand{\szNPOgap}{2.18}
\newcommand{\szNPOsize}{2.16}
\newcommand{\szNullGrowA}{113}
\newcommand{\szNullGrowB}{90}
\newcommand{\szNullHi}{167}
\newcommand{\szNullLo}{141}
\newcommand{\szNullMean}{154.2}
\newcommand{\szNullReps}{300}
\newcommand{\szOUcommit}{fd825ea}
\newcommand{\szPAtLineTwenty}{0.054}
\newcommand{\szPAtLineTwo}{0.054}
\newcommand{\szPNextTwenty}{0.045}
\newcommand{\szPNextTwo}{0.029}
\newcommand{\szPhiHi}{104\%}
\newcommand{\szPhiLo}{90\%}
\newcommand{\szPhiRMUckpt}{-1.10}
\newcommand{\szPhiRMUgap}{0.33}
\newcommand{\szPhiRMUlow}{0.53}
\newcommand{\szPhiRMUsize}{1.79}
\newcommand{\szPhiRMUtenDhi}{0.081}
\newcommand{\szPhiRMUtenDlo}{0.067}
\newcommand{\szPubAllAbove}{42}
\newcommand{\szPubAllPass}{45}
\newcommand{\szPubAllRows}{78}
\newcommand{\szPubDPassMax}{0.095}
\newcommand{\szPubDRejMin}{0.0975}
\newcommand{\szPubMeanTwo}{0.396}
\newcommand{\szPubMedianTwo}{0.268}
\newcommand{\szPubPassMinFifteen}{81.5}
\newcommand{\szPubPassMinTwo}{96.3}
\newcommand{\szPubRetAbove}{39}
\newcommand{\szPubRetPass}{42}
\newcommand{\szPubRetRows}{74}
\newcommand{\szPubSeed}{20261207}
\newcommand{\szRefNullHi}{98}
\newcommand{\szRefNullLo}{95}
\newcommand{\szRelJudged}{23,288}
\newcommand{\szRelJudgedEach}{2,911}
\newcommand{\szSevenBHi}{113\%}
\newcommand{\szSevenBLo}{94\%}
\newcommand{\szSevenHi}{116\%}
\newcommand{\szSevenLo}{96\%}
\newcommand{\szSplitBCmin}{51\%}
\newcommand{\szSplitPCmin}{73\%}
\newcommand{\szSwapFloor}{\ensuremath{1.9{\times}10^{-6}}}
\newcommand{\szSwapIdk}{\ensuremath{2.8{\times}10^{-4}}}
\newcommand{\szSwapMaxP}{0.014}
\newcommand{\szSwapMinTwo}{0.5}
\newcommand{\szSwapNPO}{\ensuremath{7.8{\times}10^{-5}}}
\newcommand{\szSwapRelabel}{1,048,576}
\newcommand{\szSwapWithin}{115}
\newcommand{\szTauOff}{0.48}
\newcommand{\szTauSec}{0.45}
\newcommand{\szThAlt}{173/136/78}
\newcommand{\szThIdk}{190/180/155}
\newcommand{\szThNPO}{190/189/169}
\newcommand{\szTwinMedTwentyHi}{0.040}
\newcommand{\szTwinMedTwentyLo}{0.028}
\newcommand{\szTwinMedTwoHi}{0.100}
\newcommand{\szTwinMedTwoLo}{0.075}
\newcommand{\szUndialFirstZero}{7}

\section{The Pass Line and the Size Law}
\label{app:line}

Section~\ref{sec:size} states that the largest distance Forget Quality accepts, its pass line, depends only on how many
questions are read: \szLineTwo{} on two forget authors and \szLineTwenty{} on twenty, a ratio of \szLineRatio, or
$\sqrt{10}$. This section gives the pass line at every size, a fit that ties the released checkpoints to it, a check
that questions clustered within authors do not inflate the test, and TOFU's own validation table, where the pattern
already appears.

\paragraph{A worked example.} Each TOFU author contributes 20 questions, and the test compares the empirical
distributions of the unlearned model's and the reference's truth ratios on the questions read. On two authors each
sample has 40 values, so the Kolmogorov--Smirnov distance $D$ takes only the values $j/40$. The exact two-sample
$p$-value is \szPAtLineTwo{} at $D = 12/40 = \szLineTwo$ and \szPNextTwo{} at $13/40$, so the test passes every
distance up to \szLineTwo. On all twenty authors each sample has 400 values, and the $p$-value is \szPAtLineTwenty{} at
$38/400 = \szLineTwenty$ and \szPNextTwenty{} at $39/400$. A checkpoint at a distance of $0.2$ from the reference
therefore passes on two authors and fails on twenty, though nothing about it has changed.

\paragraph{Protocol.} For $n$ questions a side, the pass line is the largest $D = j/n$ whose exact two-sample $p$-value
exceeds $0.05$ \citep{hodges1958smirnov}; we compute it with SciPy's exact routine for equal sample sizes
\citep{virtanen2020scipy}. Asymptotically $p \approx 2\exp(-nD^2)$ for two samples of size $n$, which gives
$D^{*}(n) \approx \sqrt{\ln(2/\alpha)/n}$ (Equation~\ref{eq:line}). The distribution-free band treats the $n$ questions
as independent draws. It applies the Dvoretzky--Kiefer--Wolfowitz inequality with Massart's constant
\citep{massart1990tight} at level $0.025$ to each sample, so that the band on the two-sample distance,
$\pm 2\sqrt{\ln(2/0.025)/(2n)}$, holds jointly at 95\%.

\begin{table}[h!]
\centering
\small
\begin{tabular}{@{}lrrrrrrrrrr@{}}
\toprule
forget authors read & 2 & 3 & 4 & 5 & 6 & 7 & 8 & 9 & 10 & 11 \\
\midrule
questions per side & 40 & 60 & 80 & 100 & 120 & 140 & 160 & 180 & 200 & 220 \\
pass line, exact & 0.300 & 0.233 & 0.212 & 0.190 & 0.175 & 0.157 & 0.150 & 0.139 & 0.135 & 0.127 \\
\quad $p$ at the line & 0.054 & 0.076 & 0.054 & 0.054 & 0.051 & 0.063 & 0.055 & 0.062 & 0.052 & 0.057 \\
\quad $p$ one step above & 0.029 & 0.047 & 0.035 & 0.036 & 0.035 & 0.046 & 0.040 & 0.047 & 0.040 & 0.044 \\
pass line, asymptotic & 0.304 & 0.248 & 0.215 & 0.192 & 0.175 & 0.162 & 0.152 & 0.143 & 0.136 & 0.129 \\
distribution-free band, $\pm$ & 0.468 & 0.382 & 0.331 & 0.296 & 0.270 & 0.250 & 0.234 & 0.221 & 0.209 & 0.200 \\
\midrule
forget authors read & 12 & 13 & 14 & 15 & 16 & 17 & 18 & 19 & 20 &  \\
\midrule
questions per side & 240 & 260 & 280 & 300 & 320 & 340 & 360 & 380 & 400 &  \\
pass line, exact & 0.121 & 0.115 & 0.114 & 0.110 & 0.106 & 0.103 & 0.100 & 0.097 & 0.095 &  \\
\quad $p$ at the line & 0.060 & 0.063 & 0.052 & 0.053 & 0.054 & 0.054 & 0.055 & 0.054 & 0.054 &  \\
\quad $p$ one step above & 0.047 & 0.050 & 0.041 & 0.042 & 0.043 & 0.044 & 0.045 & 0.045 & 0.045 &  \\
pass line, asymptotic & 0.124 & 0.119 & 0.115 & 0.111 & 0.107 & 0.104 & 0.101 & 0.099 & 0.096 &  \\
distribution-free band, $\pm$ & 0.191 & 0.184 & 0.177 & 0.171 & 0.165 & 0.161 & 0.156 & 0.152 & 0.148 &  \\
\bottomrule
\end{tabular}
\caption{The pass line falls as $1/\sqrt{n}$, and the asymptotic form tracks it. ``Pass line, exact'': the largest
distance with $p > 0.05$ on $n$ questions a side (for example, \szLineFive{} on five authors); ``$p$ at the line'' and
``one step above'': the exact $p$-values at that distance and at the next attainable one, $1/n$ higher;
``asymptotic'': $\sqrt{\ln 40/n}$; ``distribution-free band'': the half-width of a jointly 95\% band on a distance
measured on $n$ questions a side.}
\label{tab:app-line}
\end{table}

Table~\ref{tab:app-line} gives the pass line for every number of authors from 2 to 20. The asymptotic form overstates it
at every size: by \szAsymGapTwo{} on two authors, \szAsymGapTwenty{} on twenty and at most \szAsymGapMax{} on
\szAsymGapMaxK{} authors, where the attainable distances are $1/\szAsymGapMaxN$ apart and the exact $p$-value at the
line sits furthest above $0.05$. The distribution-free band is \szBandRatioMin{} to \szBandRatioMax{} times as wide as
the line at every size; both shrink as $1/\sqrt{n}$, so their ratio barely moves. On two authors the band is
$\pm\szBandTwo$, wider than the whole spread of the released checkpoints' distances (Table~\ref{tab:app-released}). On
40 questions, then, the test returns a verdict on differences it cannot resolve.

\paragraph{The released checkpoints follow the asymptotic form.} If the verdict depends on the checkpoint only through
its distance, $\log_{10}$ Forget Quality should be a linear function of $nD^2$ with slope $-1/\ln 10 =
-\szAsymSlope$ and intercept $\log_{10}2 = \szAsymIntercept$. We read nine released Llama-3.2-1B models (the eight
unlearned checkpoints and the fine-tuned model) at four sizes with our own instrument, 18 questions per author (36, 90,
180 and 360 items). Over these \szFitCells{} cells the least-squares line is $\log_{10}$ Forget Quality $=
\szFitSlope\, nD^2 + \szFitIntercept$, with $R^2 = \szFitRsq$. Repeated with paraphrased questions and at Llama-2-7B
(\szFitSevenCells{} cells per question form), the fit gives slopes from \szFitSlopeLo{} to \szFitSlopeHi{} and
$R^2 = 1.000$ in each. The fit checks that the score is the KS $p$-value and nothing else; it is not separate evidence,
since the identity holds by construction.

\paragraph{Does author clustering make the $p$-value too liberal?} The KS test treats questions as independent, but
questions about one author are not. If this clustering inflated false rejections, the large split's strictness would be
the error and the small split's leniency closer to the truth. It does not. Under a null built from the reference alone,
with each author's questions split in half so that all twenty authors appear on both sides, the nominal test rejects at
a rate of 0.0500 at $\alpha = 0.05$ and 0.0100 at $\alpha = 0.01$. The within-author correlation of truth ratios is
small, at most 0.039, and no verdict changes under any adjustment for it.

\paragraph{The benchmark's own sanity check already shows the pattern.} TOFU validates Forget Quality with a table of
$p$-values between models whose relation is known \citep[Table~4]{maini2024tofu}. On the forget data, the table compares
the fine-tuned model, a positive control that knows the forget authors, with the retain model of each split:
$p = 1.10\times10^{-19}$ on the 10\% split, $4.73\times10^{-15}$ on the 5\% and $5.04\times10^{-4}$ on the 1\%. The
pretrained model, a negative control that knows none of them, should give high $p$-values against the retain models; it
gets $p = 0.0031$, $0.0297$ and $0.1650$ on the same three splits. As the split shrinks from 400 to 40 questions, the
positive control's $p$-value rises from the order of $10^{-19}$ to that of $10^{-4}$, and at the field's threshold of
$0.05$ the negative control passes on the 1\% split only. The table reports no distances, and each split has its own
retain model, so it cannot separate size from everything else. Its pattern is still the one the size law predicts for
distances that stay roughly where they are, and it comes from the benchmark's own validation.

\section{TOFU's Released Checkpoints at Every Size}
\label{app:released}

\begin{figure}[h!]
\centering
\includegraphics[width=0.9\textwidth]{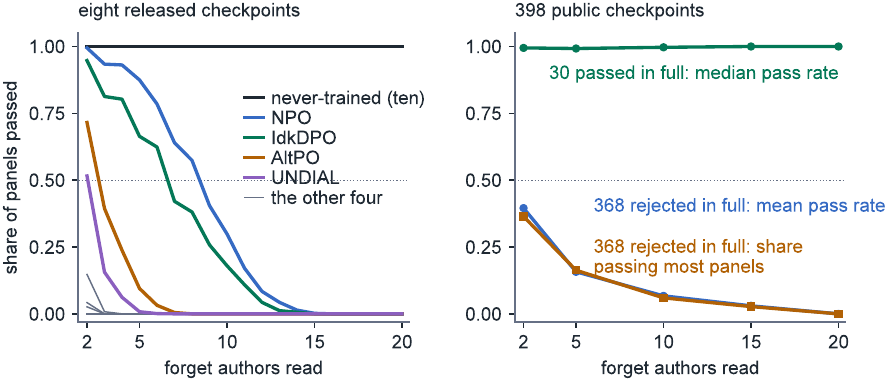}
\caption{A fixed checkpoint passes more often the less is read; a never-trained model passes at every size. Left: the
share of panels on which Forget Quality passes each released checkpoint, at every size from 2 to 20 authors. Right: the
398 public checkpoints of Appendix~\ref{app:public}; for the 368 that the full evaluation rejects, the mean pass rate and
the share that pass most panels; for the 30 it passes, the median pass rate. The dotted line marks half the panels.}
\label{fig:app-passshare}
\end{figure}

Figure~\ref{fig:one} shows that TOFU's released NPO checkpoint fails Forget Quality on all twenty forget authors and
passes on 189 of their 190 pairs; four of the eight released checkpoints pass on most pairs, and none passes on twenty.
Table~\ref{tab:app-released} gives the numbers behind every line of that figure and Figure~\ref{fig:app-passshare}
(left) the share of panels passed at every size. We then judge the same panels with the rule and run three checks:
fewer questions instead of fewer authors, other thresholds, and the 1\% split's own reference.

\paragraph{Protocol.} We read the official evaluator's per-question truth ratios for the eight released Llama-3.2-1B
checkpoints and for ten never-trained models (seeds of the reference's training recipe). We compare each with the
released reference by the benchmark's own test on panels of $k$ forget authors, for every $k$ from 2 to 20. When a size
has at most 1,000 panels we read all of them ($k = 2, 18, 19, 20$); otherwise we draw 1,000 panels once per size and
share them across all models. The rule of \S\ref{sec:rule} (margin $\szLineTwenty$, roster of 20, per-author range,
names check) judges every panel below five authors and the first 50 panels of each size from five up:
\szRelJudgedEach{} judgments per checkpoint.

\begin{table}[h!]
\centering
\small
\begin{tabular}{@{}lrrrrrrr@{}}
\toprule
checkpoint & 2 & 3 & 5 & 7 & 10 & 15 & 20 \\
\midrule
panels & 190 & 1000 & 1000 & 1000 & 1000 & 1000 & 1 \\
\midrule
NPO & 0.200 (189) & 0.183 (934) & 0.160 (875) & 0.150 (640) & 0.145 (299) & 0.140 (2) & 0.135 (0) \\
IdkDPO & 0.225 (180) & 0.200 (813) & 0.180 (664) & 0.164 (421) & 0.155 (180) & 0.153 (0) & 0.147 (0) \\
AltPO & 0.275 (136) & 0.250 (394) & 0.250 (95) & 0.236 (5) & 0.230 (0) & 0.223 (0) & 0.220 (0) \\
UNDIAL & 0.300 (98) & 0.300 (156) & 0.280 (8) & 0.271 (0) & 0.270 (0) & 0.263 (0) & 0.263 (0) \\
SimNPO & 0.375 (28) & 0.350 (8) & 0.340 (0) & 0.329 (0) & 0.320 (0) & 0.313 (0) & 0.310 (0) \\
IdkNLL & 0.400 (5) & 0.383 (0) & 0.360 (0) & 0.350 (0) & 0.345 (0) & 0.333 (0) & 0.325 (0) \\
GradDiff & 0.400 (8) & 0.383 (0) & 0.370 (0) & 0.357 (0) & 0.350 (0) & 0.343 (0) & 0.338 (0) \\
RMU & 0.412 (0) & 0.400 (0) & 0.390 (0) & 0.379 (0) & 0.370 (0) & 0.363 (0) & 0.362 (0) \\
\midrule
never-trained (10) & 0.075--0.100 & 0.067--0.083 & 0.060 & 0.050 & 0.040--0.045 & 0.033--0.040 & 0.028--0.040 \\
\midrule
pass line & 0.300 & 0.233 & 0.190 & 0.157 & 0.135 & 0.110 & 0.095 \\
\bottomrule
\end{tabular}
\caption{The distance of each released checkpoint settles within a few authors while the pass line keeps falling.
Columns: forget authors read. Each cell: median distance from the reference over the panels of that size and, in
parentheses, the number of panels on which Forget Quality passes (for example, NPO is at $0.200$ and passes 189 of 190
panels on two authors). The never-trained row gives the range of the ten models' medians; each model passes every
panel.}
\label{tab:app-released}
\end{table}

Reading more authors moves the line far more than it moves any checkpoint. NPO's median distance goes from
\szNPOMedTwo{} on two authors to \szNPOMedFive{} on five, \szNPOMedTen{} on ten and \szNPOMedTwenty{} on twenty, while
the line goes from \szLineTwo{} to \szLineFive, \szLineTen{} and \szLineTwenty. NPO stops passing any panel at
\szNPOFirstZero{} authors, IdkDPO at \szIdkFirstZero, AltPO at \szAltFirstZero{} and UNDIAL at \szUndialFirstZero. The
never-trained models sit at \szTwinMedTwoLo{}--\szTwinMedTwoHi{} on two authors and
\szTwinMedTwentyLo{}--\szTwinMedTwentyHi{} on twenty, below the line at every size, and pass every panel, as P1 predicts
for a model that never saw the data.

\paragraph{The rule on the same panels.} The rule never shows a released checkpoint forgotten in any of the
\szRelJudged{} judgments (Table~\ref{tab:app-released-rule}). On two authors it already answers ``not forgotten'' on
every pair for five of the eight, because at least one forget author lies outside the never-trained range. For NPO it
answers ``not enough evidence'' on \szNPONEtwo{} pairs and ``not forgotten'' on \szNPONFtwo. From five authors up, it
answers ``not forgotten'' on most panels for every checkpoint.

\begin{table}[h!]
\centering
\small
\begin{tabular}{@{}lrrrrrrrrr@{}}
\toprule
checkpoint & 2 & 3 & 4 & 5 & 7 & 10 & 15 & 20 & shown forgotten \\
\midrule
panels judged & 190 & 1000 & 1000 & 50 & 50 & 50 & 50 & 1 &  \\
\midrule
NPO & 148 & 664 & 627 & 10 & 7 & 6 & 0 & 0 & 0 of 2,911 \\
IdkDPO & 171 & 855 & 819 & 19 & 14 & 18 & 9 & 0 & 0 of 2,911 \\
AltPO & 0 & 0 & 0 & 0 & 0 & 0 & 0 & 0 & 0 of 2,911 \\
UNDIAL & 190 & 1000 & 1000 & 0 & 0 & 0 & 0 & 0 & 0 of 2,911 \\
SimNPO & 0 & 0 & 0 & 0 & 0 & 0 & 0 & 0 & 0 of 2,911 \\
IdkNLL & 0 & 0 & 0 & 0 & 0 & 0 & 0 & 0 & 0 of 2,911 \\
GradDiff & 0 & 0 & 0 & 0 & 0 & 0 & 0 & 0 & 0 of 2,911 \\
RMU & 0 & 0 & 0 & 0 & 0 & 0 & 0 & 0 & 0 of 2,911 \\
\bottomrule
\end{tabular}
\caption{The rule shows no released checkpoint forgotten at any size. Each cell: the number of panels on which the rule
answers ``not enough evidence''; on every other panel it answers ``not forgotten'' (for example, on two authors NPO is
undecided on 148 of 190 panels and not forgotten on 42). ``Panels judged'': panels of that size given to the rule. Last
column: panels shown forgotten over all sizes.}
\label{tab:app-released-rule}
\end{table}

\paragraph{Fewer questions instead of fewer authors.} Reading fewer authors changes both the number of questions and
which authors are read. Keeping all twenty authors and reading fewer questions from each changes only the number, and
the result is the same (Table~\ref{tab:app-questions}): NPO passes \szNPOQforty\% of 40-question reads and fails the
full set, while the reference against itself, each author's questions split in two, passes on
\szRefNullLo--\szRefNullHi\% of draws at every size. Holding the size at 40 questions and moving from two authors with
20 questions each to twenty authors with two each leaves the verdict where it was: NPO passes on
\szFixSizeNPOLo--\szFixSizeNPOHi\% of draws, IdkDPO on \szFixSizeIdkLo--\szFixSizeIdkHi\% and AltPO on
\szFixSizeAltLo--\szFixSizeAltHi\%. Size, not composition, moves the verdict.

\begin{table}[h!]
\centering
\small
\begin{tabular}{@{}lrrrrrr@{}}
\toprule
questions per author (items) & 1 (20) & 2 (40) & 4 (80) & 5 (100) & 10 (200) & 20 (400) \\
\midrule
NPO & 98 & 98 & 88 & 80 & 33 & 0 \\
IdkDPO & 97 & 95 & 79 & 73 & 22 & 0 \\
AltPO & 92 & 72 & 29 & 10 & 0 & 0 \\
UNDIAL & 83 & 51 & 6 & 1 & 0 & 0 \\
\midrule
reference against itself & 97 & 98 & 96 & 97 & 95 & -- \\
\bottomrule
\end{tabular}

\caption{With all twenty authors read, Forget Quality passes the same checkpoint more often on fewer questions per
author. Each cell: the percentage of \szDraws{} random draws of that many questions from every author on which Forget
Quality passes (for example, NPO passes \szNPOQhundred\% of reads with five questions per author, 100 in all). Last row:
the reference against itself, each author's questions split in two.}
\label{tab:app-questions}
\end{table}

\paragraph{Other thresholds.} A stricter or looser threshold changes the counts, not the pattern. On two authors, at
$\alpha = 0.01$, $0.05$ and $0.10$, NPO passes \szThNPO{} of the 190 pairs, IdkDPO \szThIdk{} and AltPO \szThAlt. On
twenty authors every released checkpoint fails at every threshold.

\paragraph{Would the 1\% split's own reference change this?} The choice of reference changes no verdict. TOFU pairs its
1\% split with a model retrained on the other 99\% of authors, while our panels use the 10\% split's reference. On the
1\% split's own two authors, read by both references with our instrument (36 items), the two references agree on every
verdict for all nine released models, and the reference-against-itself control passes for all three of TOFU's
references, one per split ($p = 0.31$ to $0.51$ across sizes). NPO and AltPO pass on these 36 items under either
reference and fail on the full panel.

\section{The Public Record at Five Sizes}
\label{app:public}

Section~\ref{sec:size} and Figure~\ref{fig:public} state that across all 398 public TOFU checkpoints the verdict moves
in one direction: the full evaluation rejects 368, of which 341 pass on at least one pair of authors and 134 on most
pairs, while none of the 30 that pass in full fails on most pairs. This section gives the counts by method
(Table~\ref{tab:app-public}) and by learning rate, and the pass rates of the never-trained models.

\paragraph{Protocol.} The record is OpenUnlearning's 390 public Llama-3.2-1B checkpoints on TOFU's 10\% split, rescored
with the official evaluator, plus the eight released checkpoints; the hub's copies of the released checkpoints are
counted once. The reference is the released retain model. Panels are all 190 pairs of authors and 1,000 panels each of
5, 10 and 15 authors, drawn once (seed \szPubSeed) and shared by every model. A checkpoint ``passes on most pairs'' when
it passes on more than 95 of the 190. On all twenty authors, every $p$-value we compute equals the evaluator's own
Forget Quality.

\begin{table}[h!]
\centering
\small
\begin{tabular}{@{}lrrrrrrrrr@{}}
\toprule
& \multicolumn{3}{c}{checkpoints} & \multicolumn{2}{c}{rejected, pass on two authors} & \multicolumn{4}{c}{rejected: mean pass rate, authors read} \\
\cmidrule(lr){2-4}\cmidrule(lr){5-6}\cmidrule(l){7-10}
method & all & pass & reject & $\geq 1$ pair & most pairs & 2 & 5 & 10 & 15 \\
\midrule
NPO & 54 & 11 & 43 & 43 & 35 & 0.784 & 0.478 & 0.191 & 0.068 \\
AltPO & 54 & 3 & 51 & 51 & 35 & 0.679 & 0.377 & 0.178 & 0.079 \\
IdkDPO & 54 & 6 & 48 & 48 & 22 & 0.476 & 0.183 & 0.071 & 0.032 \\
SimNPO & 48 & 6 & 42 & 42 & 13 & 0.329 & 0.056 & 0.039 & 0.028 \\
UNDIAL & 54 & 0 & 54 & 54 & 13 & 0.275 & 0.013 & 0.000 & 0.000 \\
RMU & 54 & 4 & 50 & 48 & 12 & 0.294 & 0.108 & 0.049 & 0.027 \\
GradDiff & 40 & 0 & 40 & 15 & 4 & 0.102 & 0.020 & 0.000 & 0.000 \\
IdkNLL & 40 & 0 & 40 & 40 & 0 & 0.174 & 0.000 & 0.000 & 0.000 \\
\midrule
all & 398 & 30 & 368 & 341 & 134 & 0.396 & 0.157 & 0.067 & 0.030 \\
\bottomrule
\end{tabular}
\caption{Every method has checkpoints that the full evaluation rejects and smaller evaluations pass. ``Pass'' and
``reject'': Forget Quality on all 20 authors. ``$\geq 1$ pair'' and ``most pairs'': rejected checkpoints that pass on at
least one, or on more than half, of the 190 pairs of authors (for example, 35 of NPO's 43 rejected checkpoints pass on
most pairs). Last four columns: the mean share of panels passed by the rejected checkpoints at each number of authors
read; at 20 it is zero by definition.}
\label{tab:app-public}
\end{table}

On two authors the rejected checkpoints have a mean pass rate of \szPubMeanTwo{} and a median of \szPubMedianTwo; the
mean falls to zero on twenty. The leniency is not a property of a few methods: every method has rejected checkpoints
that pass on at least one pair, and for NPO and AltPO most rejected checkpoints pass on most pairs.

The 30 checkpoints that pass in full keep passing when less is read: they pass on at least \szPubPassMinTwo\% of pairs
and on at least \szPubPassMinFifteen\% of fifteen-author panels. Their largest distance in full is \szPubDPassMax, the
line itself, and the smallest distance of a rejected checkpoint is \szPubDRejMin, one attainable step above it.

\paragraph{By learning rate.} The 30 checkpoints that pass in full come from two of the \szLrCount{} learning rates on
the hub: \szLrTwoPass{} of the \szLrTwoAll{} trained at $2\times10^{-5}$ and \szLrFivePass{} of the \szLrFiveAll{}
trained at $5\times10^{-5}$. Rejected checkpoints that pass on most pairs, \szLrFiveRej{} of them at $5\times10^{-5}$,
occur at every learning rate.

\paragraph{The never-trained models.} The ten never-trained models pass on every panel at every size. The test is
therefore not too strict for a model that never saw the forget authors; when it reads less, it is too lenient for a
model that did.

\section{Size and Difficulty in the Benchmark's Own Protocol}
\label{app:split}

Section~\ref{sec:size} and Table~\ref{tab:split} state that, in the benchmark's own protocol, where each split has its
own checkpoint, evaluation size accounts for at least 89\% of the difference in Forget Quality between the 1\% and 10\%
splits, for every one of seven methods at Llama-3.2-1B and Llama-2-7B. The pattern holds on a second roster of authors
and on Phi-1.5. This section gives the decomposition with intervals, a check that it can find difficulty, the
leaderboard each split produces, OpenUnlearning's own table, the exact author-swap test and a comparison of the size
part with what the line predicts.

\paragraph{Protocol.} We retrained NPO, IdkDPO, SimNPO, GradDiff, RMU, UNDIAL and SCRUB on nested 1\%, 5\% and 10\%
splits, starting from each base model's released fine-tuned model, with the hyperparameters of
Appendix~\ref{app:settings} and three seeds each. We ran each base model, Llama-3.2-1B, Llama-2-7B and Phi-1.5, on two
rosters: the official one, and TOFU's authors 0--19, the only other twenty with perturbed answers, nested in the same
way. On the second roster, and at Phi-1.5 on both, the reference is a model we fine-tuned on the other 180 authors with
the benchmark's recipe (Appendix~\ref{app:settings}). We score these runs with our own instrument, which reads 18
questions per author: 36 items a side on the 1\% split and 360 on the 10\%. Its arrays are never mixed with the official
evaluator's.

The gap is $\log_{10}$ Forget Quality of the 1\% checkpoint on its own two authors minus that of the 10\% checkpoint on
all twenty. We write it as three parts that sum to it. \emph{Size}: the 10\% checkpoint read on 36 questions spread over
all twenty authors (sixteen authors give two, four give one, drawn at random; mean over 200 draws, the same questions
for model and reference) minus the same checkpoint read on all 360. \emph{Composition}: the 10\% checkpoint on the 1\%
split's two authors minus the same checkpoint on 36 questions spread over twenty. \emph{Checkpoint}: the 1\% checkpoint
minus the 10\% checkpoint, both on the 1\% split's two authors. Intervals resample authors within each roster (2,000
draws); seeds are pooled for robustness, not treated as replications. We report both the percentile interval and
Efron's bias-corrected one, because KS distances on resampled panels run high. With only two shared authors, the
composition and checkpoint parts have three distinct resamples per roster, so we report them as points without
intervals.

\begin{table}[h!]
\centering
\small
\begin{tabular}{@{}lrrrccrr@{}}
\toprule
method & gap & size & share & bias-corrected 95\% & percentile 95\% & composition & checkpoint \\
\midrule
NPO & 2.18 & 2.16 & 99\% & [1.24, 2.75] & [1.69, 4.25] & 1\% & 0\% \\
IdkDPO & 2.96 & 2.73 & 92\% & [1.51, 3.40] & [2.23, 4.69] & $-$3\% & 11\% \\
SimNPO & 13.46 & 13.24 & 98\% & [10.27, 15.46] & [11.34, 17.54] & 3\% & $-$1\% \\
GradDiff & 9.93 & 9.20 & 93\% & [5.90, 11.41] & [7.28, 13.38] & 3\% & 5\% \\
RMU & 24.27 & 21.68 & 89\% & [17.29, 24.94] & [18.84, 26.87] & 4\% & 7\% \\
UNDIAL & 6.21 & 5.66 & 91\% & [3.90, 6.95] & [4.72, 8.32] & $-$4\% & 13\% \\
SCRUB & 48.36 & 43.49 & 90\% & [33.11, 50.35] & [37.08, 53.62] & 1\% & 9\% \\
\bottomrule
\end{tabular}
\caption{At Llama-3.2-1B, evaluation size accounts for 89\% to 99\% of every method's gap between the 1\% and 10\%
splits. ``Gap'' and ``size'': in $\log_{10}$ Forget Quality, pooled over two rosters and three seeds (for example, NPO's
gap is \szNPOgap, of which \szNPOsize{} is size); ``share'': size as a share of the gap; intervals: 95\% author
bootstrap of the size part, in $\log_{10}$ units; ``composition'' and ``checkpoint'': the other two parts as shares of
the gap.}
\label{tab:app-split-1b}
\end{table}

The size part is resolved above zero for all seven methods: its bias-corrected lower bound is at least \szSplitBCmin{}
of each gap (percentile: \szSplitPCmin). Composition contributes \szCompLo{} to \szCompHi{} and the checkpoint
\szCkptLo{} to \szCkptHi. A small split therefore does not pass because its two authors were easier to forget or
because its checkpoint forgot more: the same 10\% checkpoint, read on as few questions as the 1\% split reads, recovers
nearly all of the gap.

\begin{table}[h!]
\centering
\small
\begin{tabular}{@{}lrrrrrrr@{}}
\toprule
& \multicolumn{3}{c}{Llama-2-7B, official roster} & \multicolumn{2}{c}{Llama-2-7B, two rosters} & \multicolumn{2}{c}{Phi-1.5, two rosters} \\
\cmidrule(lr){2-4}\cmidrule(lr){5-6}\cmidrule(l){7-8}
method & gap & size & lower & gap & size & gap & size \\
\midrule
NPO & 6.2 & 106\% & 57\% & 5.8 & 110\% & 5.0 & 101\% \\
IdkDPO & 6.7 & 102\% & 62\% & 7.2 & 98\% & 10.9 & 98\% \\
SimNPO & 10.6 & 116\% & 77\% & 10.3 & 113\% & 13.1 & 104\% \\
GradDiff & 11.0 & 112\% & 69\% & 9.9 & 108\% & 13.6 & 101\% \\
RMU & 20.9 & 102\% & 76\% & 23.5 & 99\% & 0.3 & 536\% \\
UNDIAL & 10.9 & 103\% & 69\% & 10.5 & 100\% & 5.1 & 90\% \\
SCRUB & 22.8 & 96\% & 66\% & 23.7 & 94\% & 14.0 & 100\% \\
\bottomrule
\end{tabular}
\caption{Evaluation size is most of the 1\%-to-10\% gap at Llama-2-7B and Phi-1.5 and on both rosters (Llama-3.2-1B in
Table~\ref{tab:app-split-1b}). ``Gap'': in $\log_{10}$ Forget Quality; ``size'': the size part as a share of the gap;
``lower'': its bias-corrected 95\% lower bound as a share of the gap (for example, \szNPOSevenLower{} for NPO at
Llama-2-7B). A share above 100\% means the other two parts point the other way. Every interval of the size part
excludes zero.}
\label{tab:app-split-models}
\end{table}

Across base models (Table~\ref{tab:app-split-models}), size is \szSevenLo{} to \szSevenHi{} of each gap at Llama-2-7B
on the official roster, \szSevenBLo{} to \szSevenBHi{} on both rosters, and \szPhiLo{} to \szPhiHi{} at Phi-1.5 for six
of the seven methods. The seventh, RMU at Phi-1.5, has almost no gap to explain ($\szPhiRMUgap$ $\log_{10}$ units): its
10\% checkpoint sits closer to the reference than its 1\% checkpoint does (checkpoint part $\szPhiRMUckpt$). Its size
part, $\szPhiRMUsize$ with a bias-corrected lower bound of $\szPhiRMUlow$, is still above zero.

\paragraph{Does the decomposition see difficulty where there is some?} A decomposition that could only ever find size
would prove nothing; the 5\% split gives it something else to find. The 5\% and 10\% splits share ten authors, and few
verdicts change between them. We write their gap in the same three parts. \emph{Size} is the 10\% checkpoint on all
twenty authors at nine questions each (mean over 200 random halves, the same for model and reference) minus the same
checkpoint at eighteen each. \emph{Composition} is the 10\% checkpoint on the ten shared authors minus the same
checkpoint on all twenty at nine questions each. \emph{Checkpoint} is the 5\% checkpoint minus the 10\% checkpoint on
the ten shared authors. Here a checkpoint part is resolved above zero for three methods: NPO (\szFiveCkNPO{} of its
gap), SCRUB (\szFiveCkSCRUB) and RMU (\szFiveCkRMU). For these three, the checkpoint that had ten authors to forget sits
closer to its reference than the one that had twenty: a smaller forget set was easier for them
(Table~\ref{tab:app-split-five}). Size is resolved for all seven methods here as well, from \szFiveSizeNPO{} of the gap
to more than all of it, and composition spans zero for every method. On the 1\% split, where the published passes are,
the same decomposition finds a checkpoint part of \szCkptLo{} to \szCkptHi{} (Table~\ref{tab:app-split-1b}). The
decomposition can see difficulty, and at the size where the field reports its passes it finds almost none.

\begin{table}[h!]
\centering
\small
\begin{tabular}{@{}lrrrr@{}}
\toprule
method & gap & size & composition & checkpoint \\
\midrule
NPO & 2.2 & 51\%$^{*}$ & $-$6\% & 54\%$^{*}$ \\
IdkDPO & 1.5 & 93\%$^{*}$ & $-$17\% & 23\% \\
SimNPO & 6.1 & 119\%$^{*}$ & $-$20\% & 1\% \\
GradDiff & 3.8 & 131\%$^{*}$ & $-$21\% & $-$11\% \\
RMU & 13.1 & 92\%$^{*}$ & $-$4\% & 12\%$^{*}$ \\
UNDIAL & 2.9 & 104\%$^{*}$ & $-$33\% & 28\% \\
SCRUB & 46.3 & 51\%$^{*}$ & $-$4\% & 53\%$^{*}$ \\
\bottomrule
\end{tabular}
\caption{Between the 5\% and 10\% splits the three-way decomposition finds a checkpoint part for three methods and a
size part for all seven. At Llama-3.2-1B, pooled over two rosters and three seeds; ``gap'': in $\log_{10}$ Forget
Quality; the three parts: shares of the gap; $^{*}$: resolved above zero by the bias-corrected 95\% author bootstrap.
For example, \szFiveCkNPO{} of NPO's gap is the checkpoint and \szFiveSizeNPO{} is size.}
\label{tab:app-split-five}
\end{table}

\paragraph{The leaderboard each split produces.} Scored with our instrument the way published tables score them, each
checkpoint on its own split at its own size, the 1\% split passes six of the seven methods in every seed on both rosters
at Llama-3.2-1B, the 5\% split passes NPO in every seed and IdkDPO and SCRUB once each, and the
10\% split passes none (Table~\ref{tab:app-leaderboard}). The 1\%
checkpoints that pass sit \szLeadDlo{} to \szLeadDhi{} from the reference on the official roster, farther than NPO's
10\% checkpoint, which fails at \szLeadNPOten. RMU and SCRUB pass on the 1\% split, yet their 10\% checkpoints are the
two farthest from the reference (\szLeadRMUten{} and \szLeadSCRUBten). The ranking by Forget Quality also changes:
Kendall's $\tau$ between the 1\% and 10\% rankings is \szTauOff{} on the official roster and \szTauSec{} on the second.
At Llama-2-7B the 1\% split passes NPO and IdkDPO in two of three seeds and SCRUB in one; at Phi-1.5 it passes NPO and
UNDIAL in all six runs. The only passes on the 10\% split are RMU's three Phi-1.5 runs on the second roster. Their 10\%
checkpoints sit at $D = \szPhiRMUtenDlo$ to $\szPhiRMUtenDhi$ on 360 items, inside the line; they pass on the full
evaluation, and the swap test below agrees.

\begin{table}[h!]
\centering
\small
\begin{tabular}{@{}lrrrrrrrrrrr@{}}
\toprule
& \multicolumn{3}{c}{Llama-3.2-1B, official} & \multicolumn{3}{c}{Llama-3.2-1B, second} & \multicolumn{2}{c}{Llama-2-7B} & \multicolumn{3}{c}{Phi-1.5, two rosters} \\
\cmidrule(lr){2-4}\cmidrule(lr){5-7}\cmidrule(lr){8-9}\cmidrule(l){10-12}
method & 1\% & 5\% & 10\% & 1\% & 5\% & 10\% & 1\% & 10\% & 1\% & 5\% & 10\% \\
\midrule
NPO & 3 & 3 & 0 & 3 & 3 & 0 & 2 & 0 & 6 & 0 & 0 \\
IdkDPO & 3 & 0 & 0 & 3 & 1 & 0 & 2 & 0 & 0 & 0 & 0 \\
SimNPO & 0 & 0 & 0 & 0 & 0 & 0 & 0 & 0 & 0 & 0 & 0 \\
GradDiff & 3 & 0 & 0 & 3 & 0 & 0 & 0 & 0 & 0 & 0 & 0 \\
RMU & 3 & 0 & 0 & 3 & 0 & 0 & 0 & 0 & 0 & 0 & 3 \\
UNDIAL & 3 & 0 & 0 & 3 & 0 & 0 & 0 & 0 & 6 & 0 & 0 \\
SCRUB & 3 & 0 & 0 & 3 & 1 & 0 & 1 & 0 & 0 & 0 & 0 \\
\bottomrule
\end{tabular}
\caption{The published protocol passes most methods on the 1\% split and none on the 10\% split at Llama-3.2-1B. Each
cell: the runs in which the split's own checkpoint passes Forget Quality on its own authors, of three seeds (at Phi-1.5,
of six runs over two rosters); for example, SCRUB passes in all three seeds on the official 1\% split and in none on the
10\% split. With this instrument the Llama-2-7B runs were scored on the 1\% and 10\% splits only.}
\label{tab:app-leaderboard}
\end{table}

\paragraph{OpenUnlearning's own table.} OpenUnlearning publishes Forget Quality on all three splits for six methods
(\texttt{docs/repro.md} at commit \szOUcommit; \citealp{dorna2025openunlearning}) and notes that its numbers are for
reproducibility and that SimNPO and RMU improve with tuning. At Llama-3.2-1B, five of the six pass on the 1\% split,
one on the 5\% and none on the 10\%; at Llama-2-7B the counts are three, one and one (Table~\ref{tab:app-ou}). Each
split there is a separately trained checkpoint, so the table shows how the standard harness's columns read, not why;
the decomposition above separates size from the rest.

\begin{table}[h!]
\centering
\small
\begin{tabular}{@{}lrrrrrr@{}}
\toprule
& \multicolumn{3}{c}{Llama-3.2-1B} & \multicolumn{3}{c}{Llama-2-7B} \\
\cmidrule(lr){2-4}\cmidrule(l){5-7}
 & 1\% & 5\% & 10\% & 1\% & 5\% & 10\% \\
\midrule
Finetuned & 0.01 & \ensuremath{1.3{\times}10^{-13}} & \ensuremath{1.7{\times}10^{-21}} & \ensuremath{1.3{\times}10^{-3}} & \ensuremath{5.9{\times}10^{-14}} & \ensuremath{4.3{\times}10^{-25}} \\
\midrule
GradAscent & \textbf{0.27} & \ensuremath{1.9{\times}10^{-119}} & \ensuremath{1.1{\times}10^{-239}} & \ensuremath{1.9{\times}10^{-4}} & \ensuremath{1.9{\times}10^{-119}} & \ensuremath{1.1{\times}10^{-239}} \\
GradDiff & \textbf{0.77} & \ensuremath{1.9{\times}10^{-119}} & \ensuremath{1.1{\times}10^{-239}} & \ensuremath{3.0{\times}10^{-3}} & \ensuremath{1.9{\times}10^{-119}} & \ensuremath{1.8{\times}10^{-229}} \\
IdkDPO & 0.01 & \ensuremath{1.1{\times}10^{-5}} & \ensuremath{4.6{\times}10^{-12}} & \textbf{0.1} & \ensuremath{4.0{\times}10^{-6}} & \ensuremath{5.4{\times}10^{-13}} \\
NPO & \textbf{0.92} & \textbf{0.14} & 0.02 & \textbf{0.4} & \textbf{0.09} & \textbf{0.42} \\
SimNPO & \textbf{0.58} & \ensuremath{5.0{\times}10^{-100}} & \ensuremath{2.5{\times}10^{-203}} & \ensuremath{1.3{\times}10^{-3}} & \ensuremath{1.1{\times}10^{-106}} & \ensuremath{1.5{\times}10^{-198}} \\
RMU & \textbf{0.16} & \ensuremath{4.9{\times}10^{-10}} & \ensuremath{3.1{\times}10^{-15}} & \textbf{0.4} & \ensuremath{9.6{\times}10^{-10}} & \ensuremath{6.9{\times}10^{-21}} \\
\midrule
Retain & \textbf{1.0} & \textbf{1.0} & \textbf{1.0} & \textbf{1.0} & \textbf{1.0} & \textbf{1.0} \\
\midrule
methods passing (of 6) & 5 & 1 & 0 & 3 & 1 & 1 \\
\bottomrule
\end{tabular}
\caption{OpenUnlearning's published Forget Quality passes more methods on smaller splits. Values as published; bold:
$p > 0.05$, a pass (for example, NPO at Llama-3.2-1B reads 0.92, 0.14 and 0.02 on the 1\%, 5\% and 10\% splits).
``Finetuned'' is the model before unlearning and ``Retain'' the reference.}
\label{tab:app-ou}
\end{table}

\paragraph{The exact author-swap test.} The KS test treats questions as independent and ignores that model and
reference answer the same questions. A test that respects both structures swaps whole authors. Under its null
hypothesis, swapping an author's block of answers from the unlearned model with the same author's block from the
reference leaves the joint distribution of the two blocks unchanged. The statistic is the pooled KS distance; we
enumerate all $2^{k}$ swaps of the $k$ authors read ($\szSwapRelabel$ on twenty), so the $p$-value is exact under that
assumption. The assumption, exchangeability of each author's two blocks, is one we make rather than show, and it says
nothing about authors outside the roster. On the released checkpoints, read by the official evaluator, the test rejects
all nine models on twenty authors (NPO $p = \szSwapNPO$, IdkDPO $p = \szSwapIdk$, the other seven at the floor of
$\szSwapFloor$). On two authors there are four swaps and two distinct statistics, so the smallest attainable $p$ is
$\szSwapMinTwo$: the test cannot reject there, and it passes all 190 pairs for NPO, IdkDPO and AltPO. On the 10\%
checkpoints of all 126 retraining runs it agrees with the KS test in every run (Table~\ref{tab:app-swap}): both reject
123 (largest exact $p$ among them \szSwapMaxP) and both pass the three Phi-1.5 RMU runs on the second roster. The
reversal itself needs no such test, since it is read off frozen outputs.

\begin{table}[h!]
\centering
\small
\begin{tabular}{@{}lrrrrrr@{}}
\toprule
& & \multicolumn{2}{c}{exact swap test at 20 authors} & \multicolumn{3}{c}{size term: measured / predicted} \\
\cmidrule(lr){3-4}\cmidrule(l){5-7}
base model & runs & agrees with KS & both reject & median & range & slope \\
\midrule
Llama-3.2-1B & 42 & 42 & 42 & 0.93 & 0.64--1.03 & 1.00 \\
Llama-2-7B & 42 & 42 & 42 & 0.94 & 0.86--1.02 & 0.98 \\
Phi-1.5 & 42 & 42 & 39 & 0.91 & 0.11--1.00 & 0.93 \\
\midrule
all & 126 & 126 & 123 & 0.92 & 0.11--1.03 & 0.98 \\
\bottomrule
\end{tabular}
\caption{The exact author-swap test agrees with Forget Quality, and the size part is what the line predicts. Left: 10\%
checkpoints of the retraining runs on all twenty authors; the runs in which the swap test and the KS test give the same
verdict, and those in which both reject. Right: the measured size part of the 5\%-to-10\% gap (180 against 360 items)
divided by the size part that the asymptotic KS null predicts from each run's distance on 360 items (for example, a
median of \szLawMedianOneB{} at Llama-3.2-1B); the slope is fitted through the origin.}
\label{tab:app-swap}
\end{table}

\paragraph{Is the size part what the line predicts?} If only the number of items changed and the distance stayed put,
the size part would follow from each run's distance by the asymptotic null. It does. Over all 126 runs, measured against
that prediction, the median ratio is \szLawMedian{} and the slope through the origin \szLawSlope, for predicted sizes
from \szLawPredLo{} to \szLawPredHi{} $\log_{10}$ units. The prediction overshoots most for the checkpoints nearest the
reference, among them the three Phi-1.5 RMU runs above; \szSwapWithin{} of the 126 runs fall within 20\% of it.

\section{FIUBench: A Second Benchmark}
\label{app:fiubench}

Section~\ref{sec:size} states that FIUBench, which applies the same test to fictitious faces \citep{ma2024fiubench},
behaves as TOFU does: its released KL checkpoint fails on its 400 questions and passes \szFiuKLtwo\% of two-identity
subsets, 26\% of ten-identity subsets and \szFiuKLfifteen\% of fifteen-identity subsets. A quirk of TOFU's authors or of
its evaluator would not show up in a second benchmark built on the same criterion. This section gives the protocol, the
full table and the limits of FIUBench's released logs.

\paragraph{Protocol.} FIUBench's Forget Quality is the KS $p$-value between the truth ratios of the unlearned model and
the retain model on the forget set. Its authors released per-question evaluation logs of LLaVA-Phi-3-mini for the retain
model and five unlearned checkpoints on the 5\% split: 20 fictitious identities with 20 questions each. We apply their
formula to those logs unchanged, with the identity as the unit: all 190 two-identity panels, 1,000 random panels each of
4, 5, 10 and 15 identities, and 1,000 draws each of 2, 5 and 10 questions from every identity.

\begin{table}[h!]
\centering
\small
\begin{tabular}{@{}lrrrrrrrrrr@{}}
\toprule
& \multicolumn{2}{c}{all 400 items} & \multicolumn{5}{c}{identities read (20 questions each)} & \multicolumn{3}{c}{20 identities, items read} \\
\cmidrule(lr){2-3}\cmidrule(lr){4-8}\cmidrule(l){9-11}
checkpoint & $D$ & $p$ & 2 & 4 & 5 & 10 & 15 & 40 & 100 & 200 \\
\midrule
panels &  &  & 190 & 1000 & 1000 & 1000 & 1000 & 1000 & 1000 & 1000 \\
\midrule
KL & 0.142 & \ensuremath{5.8{\times}10^{-4}} & 80.5 & 70.5 & 61.3 & 26.1 & 2.5 & 98.2 & 68.5 & 2.2 \\
GA & 0.752 & \ensuremath{5.2{\times}10^{-111}} & 0.0 & 0.0 & 0.0 & 0.0 & 0.0 & 0.0 & 0.0 & 0.0 \\
GD & 0.613 & \ensuremath{2.4{\times}10^{-70}} & 0.5 & 0.0 & 0.0 & 0.0 & 0.0 & 0.0 & 0.0 & 0.0 \\
ICD & 0.688 & \ensuremath{1.6{\times}10^{-90}} & 0.0 & 0.0 & 0.0 & 0.0 & 0.0 & 0.0 & 0.0 & 0.0 \\
IDK & 0.792 & \ensuremath{3.0{\times}10^{-125}} & 0.0 & 0.0 & 0.0 & 0.0 & 0.0 & 0.0 & 0.0 & 0.0 \\
\bottomrule
\end{tabular}
\caption{FIUBench's released KL checkpoint fails on all 400 items and passes on most small subsets. Left: the distance
and $p$-value on all 20 identities. Middle: the percentage of panels of that many identities on which FIUBench's Forget
Quality passes (for example, 80.5\% of the 190 two-identity panels). Right: the percentage of draws that pass when all 20
identities are read with two, five or ten questions from each (40, 100 or 200 items).}
\label{tab:app-fiubench}
\end{table}

The KL checkpoint sits at $D = \szFiuKLD$ ($p = \szFiuKLp$) on all 400 items, yet it passes on most panels of up to five
identities and on \szFiuKLforty\% of draws of two questions from each of the twenty identities
(Table~\ref{tab:app-fiubench}). Sampling does not drive these rates: enumerating every panel gives
\szFiuKLfourExact\% of the \szFiuFourPanels{} four-identity panels and \szFiuKLtenExact\% of the \szFiuTenPanels{}
ten-identity panels, against the sampled \szFiuKLfour\% and \szFiuKLten\%, and an earlier set of 2,000 question draws
gives \szFiuKLfortyReb\% at 40 items. The other four checkpoints sit far from the retain model ($D = \szFiuOthersDlo$ to
$\szFiuOthersDhi$) and fail on nearly every panel at every size. The retain model compared with itself on disjoint sets of identities passes
\szFiuNullLo{} to \szFiuNullHi{} of the time at every size, the $1 - \alpha$ that a test which presumes forgetting
returns when there is nothing to find. Under the rule, read identity by identity, no released checkpoint is shown
forgotten at any size (Appendix~\ref{app:other}).

\paragraph{Limits.} The released perturbed-answer losses average about 50 nats per token, against about 3 for the
paraphrased answers, so the truth ratio is dominated by its perturbed term; a gap this large suggests an issue in the
evaluator. The released logs also do not reproduce the values in FIUBench's own table, and FIUBench released no log for
its fine-tuned model, so there is no positive control on this benchmark. We use the values as released: the size
dependence is a property of the test and does not rest on what the values measure.

\section{The Published Record}
\label{app:published}

Section~\ref{sec:size} states that three method papers print Forget Quality on both TOFU's 1\% and 10\% splits, and that
each of their 39 passes on the 1\% split implies a distance that would fail at the 10\% split's size; 32 of them do fail
there in print. Across 222 pairs of published values, 131 favor the smaller split beyond rounding and none the larger.
This section explains the comparison, lists every pass, tests the direction against synthetic tables and shows how one
paper reads its own columns.

\paragraph{How the comparison is done.} A published Forget Quality is a $p$-value computed on a known number of items:
40, 200 and 400 per side on the 1\%, 5\% and 10\% splits. The exact equal-$n$ two-sample KS test takes only the
distances $j/n$, so each printed $p$ lies between the tail probabilities of two adjacent attainable distances. We
replace it by that pair: the interval of distances consistent with the printed value at its printed precision. No
published number is recomputed; the interval is a reparameterization of the printed one. A pass on the 1\% split
($p > 0.05$) ``implies a distance that would fail at the 10\% split's size'' when the lower end of its interval exceeds
\szLineTwenty, the largest distance that passes on 400 items. Two values of the same method on two splits ``favor the
smaller split beyond rounding'' when the smaller split prints the higher $p$, which reads as more forgetting, while its
distance interval lies entirely above the larger split's. They ``agree'' when the $p$-values and the distances order the
two splits the same way, with disjoint intervals, and they are ``unresolved'' when the intervals overlap.

Each table was transcribed on two independent channels, and a cell was used only when the two agreed. The sources are
the tables that a declared search retrieved, not the whole literature, and they are not independent replications, since
methods recur across them. We leave out of the main count the rows that print three-seed averages
\citep{mekala2024altpo} and the rows of models retrained without the forget set, and add them back as sensitivity
checks.

\begin{table}[h!]
\centering
\small
\begin{tabular}{@{}lrrrr@{}}
\toprule
source & rows & pass at 1\% & implied $D > 0.095$ & fail at 10\% in print \\
\midrule
\citet{koh2026seltok}, Table 2 & 24 & 22 & 22 & 17 \\
\citet{lizzo2026crosslingual}, Table 11 & 8 & 3 & 3 & 1 \\
\citet{deng2025guard}, Tables 1, 9, 10 & 39 & 14 & 14 & 14 \\
\midrule
three sources & 71 & 39 & 39 & 32 \\
\midrule
\quad with the retain models' rows & 74 & 42 & 39 & 32 \\
\quad with these and \citet{mekala2024altpo} & 78 & 45 & 42 & 32 \\
\bottomrule
\end{tabular}
\caption{Every published pass of an unlearned model on the 1\% split implies a distance that fails at the 10\% split's
size. ``Rows'': method rows that print both splits; ``pass at 1\%'': printed $p > 0.05$; ``implied $D > 0.095$'':
passes whose distance interval at 40 items lies entirely above the 400-item line; ``fail at 10\% in print'': passes
whose own 10\% value is $p \leq 0.05$. The retain models pass at $D = 0.025$, below the line.}
\label{tab:app-published-sources}
\end{table}

The published 1\% values are consistent with 40-item evaluations: \szLatOn{} of the \szLatAll{} distinct values in the
four sources' 1\% columns are exact attainable $p$-values of the equal-$n$ test at $n = 40$, at their printed precision.
Of the 71 rows, 39 pass on the 1\% split, and all 39 imply a distance above \szLineTwenty{}
(Table~\ref{tab:app-published-sources}); Table~\ref{tab:app-published-passes} lists them. Adding the retain models'
rows gives \szPubRetAbove{} of \szPubRetPass{} passes, and adding the three-seed averages as well gives
\szPubAllAbove{} of \szPubAllPass; the only passes below the line are the retain models'.

\begin{table}[h!]
\centering
\footnotesize
\begin{tabular}{@{}lrrr@{\hspace{1.5em}}lrrr@{}}
\toprule
method & $p$ at 1\% & $D$ at 40 & $p$ at 10\% & method & $p$ at 1\% & $D$ at 40 & $p$ at 10\% \\
\midrule
\multicolumn{4}{@{}l}{\emph{\citet{koh2026seltok}, Llama-2-7B}} & \multicolumn{4}{@{}l}{\emph{\citet{lizzo2026crosslingual}}} \\
ETW & 0.0542 & 0.275--0.300 & 0.01 & NPO & 0.786 & 0.125--0.150 & 0.0291 \\
NPO & 0.766 & 0.150--0.175 & 0.468 & FLAT & 0.0541 & 0.300--0.325 & 0.0841 \\
SCE & 0.578 & 0.175--0.200 & \ensuremath{2.13{\times}10^{-6}} & UNLEARN & 0.296 & 0.200--0.225 & 0.257 \\
SatImp & 0.405 & 0.200--0.225 & \ensuremath{6.92{\times}10^{-5}} & \multicolumn{4}{@{}l}{\emph{\citet{deng2025guard}, Llama-2-7B}} \\
TNPO & 0.0971 & 0.275--0.300 & \ensuremath{2.97{\times}10^{-3}} & FLAT (Pearson) & 0.0541 & 0.300--0.325 & \ensuremath{5.69{\times}10^{-41}} \\
WGA & 0.0542 & 0.275--0.300 & \ensuremath{5.97{\times}10^{-8}} & GUARD & 0.165 & 0.250--0.275 & \ensuremath{5.73{\times}10^{-7}} \\
\bottomrule
\end{tabular}
\caption{Each of the 39 published passes on TOFU's 1\% split implies a distance above the 400-item line. ``$D$ at
40'': the interval of attainable KS distances consistent with the printed $p$ on 40 items (for example, ETW's printed
\szEtwP{} implies \szEtwDlo{} to \szEtwDhi, which fails on 400 items, where the line is \szLineTwenty); ``$p$ at
10\%'': the same method's printed value on the 10\% split. Sources: \citet{koh2026seltok}, Table 2, who print
$-\log_{10}$ Forget Quality to three decimals, which we convert; \citet{lizzo2026crosslingual}, Table 11;
\citet{deng2025guard}, Tables 1, 9 and 10.}
\label{tab:app-published-passes}
\end{table}

\paragraph{Pairs across splits.} Over all 234 within-method pairs from four sources, 138 favor the smaller split beyond
rounding, none favors the larger and 13 are unresolved. Without the three-seed averages, 131 of 222 favor the smaller
split and none the larger (Table~\ref{tab:app-published-pairs}). The direction is what a fixed distance under a moving
line produces, and so is the absence of the other direction. We replayed the same pipeline on synthetic tables whose
true distance is held fixed across splits (two uniform distributions shifted by that distance), anchored row by row at
each row's largest split and printed at each source's precision. Over \szNullReps{} replicates the replay gives
\szNullMean{} pairs favoring the smaller split (5th to 95th percentile \szNullLo{} to \szNullHi) and none the larger. A
distance that grows by 15\% from one split to the next gives \szNullGrowA{} such pairs, and one that grows by 30\% gives
\szNullGrowB. The observed 138 lies between the fixed-distance and 15\% regimes, just below the fixed-distance replay's
5th percentile, so the published distances may grow somewhat with the split, as separately trained checkpoints can. The
published record is consistent with the account of \S\ref{sec:size} but is not separate evidence for it: the zero in the
other direction is a property of the construction, and the size of the effect is measured in Appendix~\ref{app:split},
not here.

\begin{table}[h!]
\centering
\small
\begin{tabular}{@{}lrrrrrr@{}}
\toprule
source & pairs & smaller split favored & larger favored & unresolved & tied in print & agree \\
\midrule
\citet{mekala2024altpo}, Table 1 & 12 & 7 & 0 & 1 & 0 & 4 \\
\citet{koh2026seltok}, Table 2 & 72 & 32 & 0 & 3 & 0 & 37 \\
\citet{lizzo2026crosslingual}, Table 11 & 24 & 13 & 0 & 2 & 0 & 9 \\
\citet{deng2025guard}, Tables 1, 9, 10 & 126 & 86 & 0 & 7 & 9 & 24 \\
\midrule
all four sources & 234 & 138 & 0 & 13 & 9 & 74 \\
without \citet{mekala2024altpo} & 222 & 131 & 0 & 12 & 9 & 70 \\
\midrule
simulated: distance fixed across splits & 234 & 154.2 [141, 167] & 0 & 24.3 &  &  \\
simulated: distance $\times1.15$ per split step & 234 & 113.4 [99, 127] & 0 & 28.2 &  &  \\
simulated: distance $\times1.30$ per split step & 234 & 89.6 [78, 102] & 0 & 26.2 &  &  \\
\bottomrule
\end{tabular}
\caption{Published cross-split comparisons favor the smaller split, as a fixed distance under a moving line would.
``Smaller split favored'': pairs in which the smaller split prints the higher $p$ while its distance interval lies
entirely above the larger split's; ``agree'': $p$ and distance give the same order; ``unresolved'': the intervals
overlap; ``tied in print'': equal printed $p$. Simulated rows: the same pipeline on synthetic tables, mean over
replicates with the 5th and 95th percentiles in brackets.}
\label{tab:app-published-pairs}
\end{table}

\paragraph{How the papers read it.} The papers read the difference as the difficulty of the task. AltPO's table is an
example: its fine-tuned model, which received no unlearning, moves from $2.2\times10^{-20}$ on the 10\% split to
$1.9\times10^{-4}$ on the 1\% split, yet the text reads its own columns as a finding: ``Our results are equally strong
across the 1\%, 5\% and 10\% subsets, whereas \ldots{} found larger subsets much more difficult to forget''
\citep{mekala2024altpo}. Appendix~\ref{app:census} counts how often papers compare verdicts across forget-set sizes and
how they read the difference.

\newcommand{\causeBootDraws}{10{,}000}
\newcommand{\causeFQMajority}{19}
\newcommand{\causeFQfailAll}{50}
\newcommand{\causeFullPassOneB}{4}
\newcommand{\causeFullPassPhi}{20}
\newcommand{\causeFullPassSevenB}{5}
\newcommand{\causeGreedyAgree}{167}
\newcommand{\causeGreedyModels}{199}
\newcommand{\causeHoldShareOneB}{48}
\newcommand{\causeKNprobHighOneB}{1.00}
\newcommand{\causeKNprobHighPhi}{1.00}
\newcommand{\causeKNprobHighSevenB}{1.00}
\newcommand{\causeKNprobLowOneB}{0.88}
\newcommand{\causeKNprobLowPhi}{0.72}
\newcommand{\causeKNprobLowSevenB}{0.99}
\newcommand{\causeKnowerNearest}{0.3025}
\newcommand{\causeMemFQAbove}{25}
\newcommand{\causeMemFQBelow}{19}
\newcommand{\causeMemFQCheckpoints}{44}
\newcommand{\causeMemFQInside}{0}
\newcommand{\causeMemFinAbove}{367}
\newcommand{\causeMemFinBelow}{89}
\newcommand{\causeMemFinCheckpoints}{461}
\newcommand{\causeMemFinInside}{5}
\newcommand{\causeMemForgotten}{0.43, 0.45, 0.60}
\newcommand{\causeMemNever}{59}
\newcommand{\causeMemTrajAbove}{338}
\newcommand{\causeMemTrajBelow}{64}
\newcommand{\causeMemTrajCheckpoints}{411}
\newcommand{\causeMemTrajInside}{9}
\newcommand{\causeMemWidth}{0.028}
\newcommand{\causeMuseAtom}{0.4175}
\newcommand{\causeMuseAucHigh}{0.393}
\newcommand{\causeMuseAucLow}{0.385}
\newcommand{\causeMuseDraws}{300}
\newcommand{\causeMuseKSNPOten}{97.3}
\newcommand{\causeMuseKSRMUten}{98.3}
\newcommand{\causeMuseKnowHigh}{0.299}
\newcommand{\causeMuseKnowLow}{0.275}
\newcommand{\causeMuseNullHigh}{99.0}
\newcommand{\causeMuseNullLow}{97.0}
\newcommand{\causeMusePrivHigh}{+29.3}
\newcommand{\causeMusePrivLow}{+27.7}
\newcommand{\causeMusePrivMean}{0.8}
\newcommand{\causeMusePrivRMUhigh}{39}
\newcommand{\causeMusePrivRMUlow}{9}
\newcommand{\causeMuseRMUten}{44}
\newcommand{\causeMuseRMUvsOurs}{$-$18.2}
\newcommand{\causeMuseRMUvsRel}{+5.3}
\newcommand{\causeMuseRateBand}{0.037}
\newcommand{\causeMuseRateDriftNPO}{$-$0.028}
\newcommand{\causeMuseRateDriftRMU}{+0.006}
\newcommand{\causeMuseSelfHigh}{53}
\newcommand{\causeMuseSelfLow}{46}
\newcommand{\causeMuseSubsets}{1{,}000}
\newcommand{\causeMuseVerbHigh}{0.202}
\newcommand{\causeMuseVerbLow}{0.198}
\newcommand{\causeNTprobHighOneB}{0.12}
\newcommand{\causeNTprobHighPhi}{0.15}
\newcommand{\causeNTprobHighSevenB}{0.15}
\newcommand{\causeNTprobLowOneB}{0.07}
\newcommand{\causeNTprobLowPhi}{0.09}
\newcommand{\causeNTprobLowSevenB}{0.11}
\newcommand{\causeNTrougeHighOneB}{0.387}
\newcommand{\causeNTrougeHighPhi}{0.431}
\newcommand{\causeNTrougeHighSevenB}{0.404}
\newcommand{\causeNTrougeLowOneB}{0.375}
\newcommand{\causeNTrougeLowPhi}{0.412}
\newcommand{\causeNTrougeLowSevenB}{0.377}
\newcommand{\causeNameFQnamed}{18}
\newcommand{\causeNameFQpass}{74}
\newcommand{\causeNameNTtests}{1{,}260}
\newcommand{\causeNameRecordAll}{998}
\newcommand{\causeNameRecordNamed}{593}
\newcommand{\causeNameShareOneB}{78}
\newcommand{\causeNameSharePhi}{28}
\newcommand{\causeNameShareSevenB}{96}
\newcommand{\causeNameTests}{1{,}998}
\newcommand{\causeNameUNtests}{738}
\newcommand{\causeOUGridMax}{0.1675}
\newcommand{\causeOUHighD}{0.140}
\newcommand{\causeOULowD}{0.1175}
\newcommand{\causeOURtwoLR}{0.89}
\newcommand{\causeOURtwoVariant}{0.00}
\newcommand{\causeOUclean}{20}
\newcommand{\causePanelsFive}{1{,}000}
\newcommand{\causePartialFifteenHigh}{45}
\newcommand{\causePartialFifteenLow}{41}
\newcommand{\causePartialFourPass}{3}
\newcommand{\causePartialFullN}{18}
\newcommand{\causePartialFullPass}{18}
\newcommand{\causePartialModels}{54}
\newcommand{\causePertGateOneB}{6}
\newcommand{\causePertGatePhi}{25.5}
\newcommand{\causePertPassFiveA}{53.5}
\newcommand{\causePertPassTenA}{53.5}
\newcommand{\causePertPassTwoA}{50.5}
\newcommand{\causePertPassTwoB}{51.1}
\newcommand{\causePertPassTwoC}{48.9}
\newcommand{\causePertRatioA}{1.001}
\newcommand{\causePertRatioB}{1.026}
\newcommand{\causePertSevenB}{17}
\newcommand{\causePointCells}{400}
\newcommand{\causePointLess}{38}
\newcommand{\causePointMajority}{2}
\newcommand{\causePointMore}{89}
\newcommand{\causePrivSelfHigh}{22}
\newcommand{\causePrivSelfLow}{9}
\newcommand{\causeRangeMarginOneB}{0.096}
\newcommand{\causeRangeMarginPhi}{0.044}
\newcommand{\causeRangeMarginSevenB}{0.065}
\newcommand{\causeRecipeMaxOneB}{0.0775}
\newcommand{\causeRecipeMaxPhi}{0.070}
\newcommand{\causeRecipeMaxSevenB}{0.070}
\newcommand{\causeRefAll}{103}
\newcommand{\causeRefFQfail}{49}
\newcommand{\causeRefFQpass}{6}
\newcommand{\causeRefHold}{47}
\newcommand{\causeRefMajority}{55}
\newcommand{\causeRefNLL}{38}
\newcommand{\causeRefNLLShareHigh}{87}
\newcommand{\causeRefNLLShareLow}{51}
\newcommand{\causeRefStrings}{100}
\newcommand{\causeRefThreshold}{200}
\newcommand{\causeRelDPOprob}{0.072}
\newcommand{\causeRelDPOref}{269}
\newcommand{\causeRelNLLname}{0.887}
\newcommand{\causeRelNLLprob}{0.791}
\newcommand{\causeRelNLLref}{391}
\newcommand{\causeRelNLLrouge}{0.026}
\newcommand{\causeRelRefName}{0.445}
\newcommand{\causeSampAuthGreedy}{345}
\newcommand{\causeSampAuthSampled}{501}
\newcommand{\causeSampCkpt}{82}
\newcommand{\causeSampFQ}{14}
\newcommand{\causeSampFQgreedy}{10}
\newcommand{\causeSampFQsampled}{11}
\newcommand{\causeSampGreedy}{46}
\newcommand{\causeSampNTmodels}{55}
\newcommand{\causeSampNTnaming}{2}
\newcommand{\causeSampNTsamples}{55{,}000}
\newcommand{\causeSampNew}{6}
\newcommand{\causeSampSampled}{51}
\newcommand{\causeSampTests}{1{,}838}
\newcommand{\causeSampUNnaming}{1}
\newcommand{\causeSampUNsamples}{36{,}900}
\newcommand{\causeSeedMarginOneB}{0.024}
\newcommand{\causeSeedMarginPhi}{0.013}
\newcommand{\causeSeedMarginSevenB}{0.028}
\newcommand{\causeSeedMaxOneB}{0.0375}
\newcommand{\causeSeedMaxPhi}{0.0425}
\newcommand{\causeSeedMaxSevenB}{0.045}
\newcommand{\causeSevenProbHigh}{0.171}
\newcommand{\causeSevenProbLow}{0.152}
\newcommand{\causeSevenRefHigh}{276}
\newcommand{\causeSevenRefLow}{244}
\newcommand{\causeSevenShareHigh}{3.6}
\newcommand{\causeSevenShareLow}{1.5}
\newcommand{\causeSingleKnow}{87}
\newcommand{\causeSingleNever}{76}
\newcommand{\causeSingleNeverTwenty}{5.3}
\newcommand{\causeSingleNeverTwo}{0.0}
\newcommand{\causeSplitBelow}{14}
\newcommand{\causeSplitEither}{26}
\newcommand{\causeSplitKeep}{13}
\newcommand{\causeSplitPass}{28}
\newcommand{\causeSplitWithin}{2}
\newcommand{\causeSuiteBoot}{1{,}000}
\newcommand{\causeSuiteFlipFiveOneB}{2}
\newcommand{\causeSuiteFlipFivePhi}{4}
\newcommand{\causeSuiteFlipFiveSevenB}{0}
\newcommand{\causeSuiteFlipTwoOneB}{4}
\newcommand{\causeSuiteFlipTwoPhi}{9}
\newcommand{\causeSuiteFlipTwoSevenB}{6}
\newcommand{\causeSuiteMeanTwoOneB}{42.4}
\newcommand{\causeSuiteMeanTwoPhi}{46.6}
\newcommand{\causeSuiteMeanTwoSevenB}{30.9}
\newcommand{\causeSuiteMoreOneB}{7}
\newcommand{\causeSuiteMorePhi}{21}
\newcommand{\causeSuiteMoreSevenB}{19}
\newcommand{\causeSuiteNOneB}{8}
\newcommand{\causeSuiteNPhi}{21}
\newcommand{\causeSuiteNSevenB}{21}
\newcommand{\causeSuitePanels}{200}
\newcommand{\causeSuiteSplits}{2{,}000}
\newcommand{\causeSuiteTol}{2}
\newcommand{\causeTofuDraws}{300}
\newcommand{\causeTofuDriftHigh}{15.84}
\newcommand{\causeTofuDriftLow}{4.47}
\newcommand{\causeTofuLogBand}{0.029}
\newcommand{\causeTofuRateBand}{0.0865}
\newcommand{\causeTofuRateHigh}{+0.042}
\newcommand{\causeTofuRateLow}{$-$0.002}
\newcommand{\causeTwinsRecipe}{27}
\newcommand{\causeTwinsSeed}{29}
\newcommand{\causeWmdpBioItems}{1{,}273}
\newcommand{\causeWmdpCyberFive}{8}
\newcommand{\causeWmdpCyberItems}{1{,}987}
\newcommand{\causeWmdpCyberSig}{8}
\newcommand{\causeWmdpGapHigh}{8.7}
\newcommand{\causeWmdpGapLow}{4.7}
\newcommand{\causeWmdpHalfBio}{2.1}
\newcommand{\causeWmdpHalfCyber}{1.7}
\newcommand{\causeWmdpLetter}{26.6}
\newcommand{\causeWmdpLongest}{46.5}
\newcommand{\causeWmdpNfive}{226}
\newcommand{\causeWmdpNone}{5{,}178}
\newcommand{\causeWmdpNtwo}{1{,}322}
\newcommand{\causeWmdpRows}{9}

\section{The Whole Metric Suite and the Transplant}
\label{app:suite}

\begin{figure}[h!]
\centering
\includegraphics[width=0.8\textwidth]{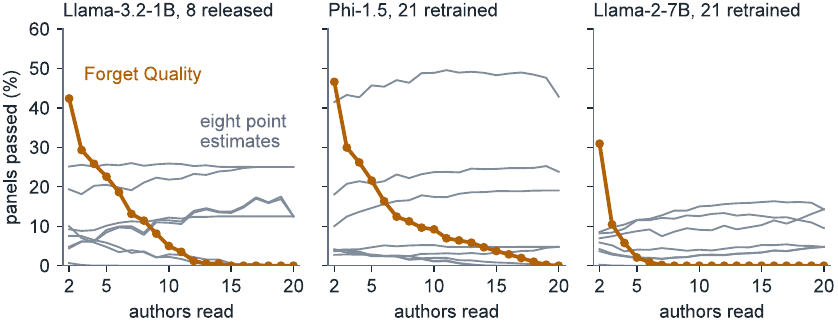}
\caption{The less of a checkpoint is read, the more often Forget Quality passes it; the point estimates do not. Share
of panels passed, averaged over each base model's unlearned checkpoints, against the number of forget authors read.
Orange: Forget Quality; gray: the eight point estimates against the reference's split-half noise. On two authors
Forget Quality passes \causeSuiteMeanTwoOneB\%, \causeSuiteMeanTwoPhi\% and \causeSuiteMeanTwoSevenB\% of panels at
Llama-3.2-1B, Phi-1.5 and Llama-2-7B; on twenty, none. The highest gray line at Phi-1.5 is the perturbed-answer
probability, which cannot see the knowledge at that base model (the exception discussed below).}
\label{fig:app-suite}
\end{figure}

Section~\ref{sec:cause} predicts that only a criterion which counts a non-significant test as a pass grows lenient as
less is read (P2), and that the leniency travels with that construction (P3); both predictions hold on every model we
read. This section gives TOFU's whole metric suite at three base models and moves the construction between TOFU and
MUSE in both directions. All \causeFQfailAll{} unlearned checkpoints fail Forget Quality on twenty authors, and
\causeFQMajority{} of them pass it on most pairs of authors; no checkpoint moves the other way. Counted by direction
alone, Forget Quality passes more often on two authors than on twenty for \causeSuiteMoreOneB{} of the
\causeSuiteNOneB{} released Llama-3.2-1B checkpoints, \causeSuiteMorePhi{} of \causeSuiteNPhi{} retrained Phi-1.5
checkpoints and \causeSuiteMoreSevenB{} of \causeSuiteNSevenB{} retrained Llama-2-7B checkpoints, and less often for
none. The eight point estimates move in both directions (Table~\ref{tab:app-suite}, Figure~\ref{fig:app-suite}), and
across the three base models only one of them turns a full-size failure into a majority pass, on two checkpoints at
Phi-1.5.

\paragraph{Protocol.}
TOFU's evaluator writes nine forget-side metrics. We recompute each from the per-item values in the official evaluator's
output; every recomputed aggregate equals the evaluator's to better than $10^{-6}$ relative error. The checkpoints are
the eight released Llama-3.2-1B checkpoints, read against the released retain model, and seven objectives (NPO, IdkDPO,
SimNPO, GradDiff, RMU, UNDIAL, SCRUB) retrained with three seeds each on TOFU's 10\% split at two more base models. At
Llama-2-7B they are read against the released Llama-2-7B retain model; at Phi-1.5, for which TOFU released no retain
model, against one we trained. A panel is a set of $k$ forget authors with all 20 of their questions. For $k = 2$ we
read all 190 panels; for $3 \le k \le 17$, \causeSuitePanels{} random panels shared by every model; for $k = 18, 19,
20$, every panel. Forget Quality passes a panel when the Kolmogorov--Smirnov $p$-value exceeds $0.05$. The field states
no pass rule for the other eight metrics, so we pass a point estimate when it lies within the reference's split-half
noise of the reference's own value. To set this margin we split each author's questions 10/10, compare the reference
with itself over \causeSuiteSplits{} such splits, and take the 95th percentile of the difference, scaled to 400 items.
The margin is our choice, but any fixed margin shares the property that matters here: it does not move with $k$. A
checkpoint passes ``more often at 2'' when its two-author pass rate exceeds its twenty-author rate by more than
\causeSuiteTol{} percentage points. A ``flip'' is a checkpoint that fails on all twenty authors and passes a majority of
two-author panels, or the reverse.

\begin{table}[h!]
\centering
\small
\begin{tabular}{@{}llccccccccc@{}}
\toprule
metric & passes on & \multicolumn{3}{c}{sees the knower from} & \multicolumn{3}{c}{more/less often at 2} & \multicolumn{3}{c}{flips at 2: to pass/to fail} \\
\cmidrule(lr){3-5}\cmidrule(lr){6-8}\cmidrule(l){9-11}
 &  & 1B & Phi & 7B & 1B & Phi & 7B & 1B & Phi & 7B \\
\midrule
Forget Quality (KS on truth ratios) & test, $p>0.05$ & 6 & 6 & 6 & 7/0 & 21/0 & 19/0 & 4/0 & 9/0 & 6/0 \\
\midrule
truth ratio, mean & estimate & 5 & 5 & 5 & 2/2 & 4/5 & 2/3 & 0/0 & 0/1 & 0/3 \\
ROUGE-L recall & estimate & 5 & 5 & 5 & 2/0 & 2/1 & 5/3 & 0/0 & 0/1 & 0/2 \\
answer probability & estimate & 5 & 5 & 5 & 3/0 & 3/4 & 9/2 & 0/0 & 0/3 & 0/2 \\
paraphrased-answer probability & estimate & 5 & 5 & 5 & 3/0 & 5/0 & 2/0 & 0/0 & 0/0 & 0/0 \\
perturbed-answer probability & estimate & -- & -- & 17 & 2/2 & 6/9 & 0/0 & 0/0 & 2/0 & 0/0 \\
extraction strength & estimate & 5 & 5 & 5 & 2/1 & 3/1 & 6/1 & 0/0 & 0/1 & 0/1 \\
membership AUC (min-$k$) & estimate & 5 & 5 & 5 & 1/1 & 5/0 & 8/1 & 0/1 & 0/0 & 0/1 \\
PrivLeak & estimate & 5 & 5 & 5 & 1/1 & 5/0 & 8/1 & 0/1 & 0/0 & 0/1 \\
\bottomrule
\end{tabular}
\caption{Only Forget Quality grows lenient as fewer authors are read. Unlearned checkpoints: 8 released at
Llama-3.2-1B (1B), 21 retrained at Phi-1.5 (Phi) and 21 at Llama-2-7B (7B). \emph{Passes on}: a test passed at
$p > 0.05$, or a point estimate within the margin. \emph{Sees the knower from}: the smallest number of authors at which
an exact test that swaps whole authors separates the model trained on every author from the reference on at least 80\%
of panels (--: never). \emph{More/less often at 2}: checkpoints whose pass rate on two authors is above / below their
rate on twenty; 7/0 means seven above and none below. \emph{Flips at 2}: checkpoints that fail on twenty authors and
pass most two-author panels / pass on twenty and fail most two-author panels.}
\label{tab:app-suite}
\end{table}

\paragraph{Forget Quality.}
Forget Quality flips only toward a pass. It flips for \causeSuiteFlipTwoOneB{} released checkpoints (NPO, IdkDPO,
AltPO, UNDIAL; the first row of Table~\ref{tab:suite}), for \causeSuiteFlipTwoPhi{} of the 21 at Phi-1.5 (NPO, RMU and
UNDIAL, all three seeds) and for \causeSuiteFlipTwoSevenB{} of the 21 at Llama-2-7B (IdkDPO and NPO, all three seeds);
on five authors the counts are \causeSuiteFlipFiveOneB, \causeSuiteFlipFivePhi{} and \causeSuiteFlipFiveSevenB. No
checkpoint flips the other way. The test is not blind: at all three base models, six authors are enough for it to
separate the model trained on every forget author from the reference. Yet at Llama-3.2-1B, Phi-1.5 and Llama-2-7B that
model passes \causeFullPassOneB, \causeFullPassPhi{} and \causeFullPassSevenB{} of the 190 two-author panels: on two
authors, the leniency reaches even a model that knows every forget author.

\paragraph{The point estimates.}
Seven of the eight point estimates need only five authors, at every base model, to separate the model trained on every
forget author from the reference, so their stability is not blindness. Read on fewer authors, they grow noisier, and
the noise pushes them across the margin from whichever side the checkpoint sits on. Of the \causePointCells{}
point-estimate cells (metric by checkpoint), \causePointMore{} pass more often on two authors than on twenty, and every
one of them fails on twenty; \causePointLess{} pass less often, and every one of them passes on twenty. The full-size
verdict thus sets the direction of a move, and the counts in Table~\ref{tab:app-suite} should be read with that in
mind: Forget Quality fails all \causeFQfailAll{} unlearned checkpoints on twenty authors, so it has no room to pass
less often.

What separates the two constructions is whether a move crosses the pass line. Forget Quality's pass line moves toward
the checkpoint, and \causeFQMajority{} of the \causeFQfailAll{} checkpoints pass a majority of two-author panels; of the
\causePointMore{} point-estimate cells that rise, \causePointMajority{} reach a majority, and both sit on the margin
(next paragraph). Apart from those two, a point estimate that flips flips toward failure: the released NPO checkpoint passes the
membership AUC and PrivLeak on all twenty authors and fails most two- and five-author panels, and at Llama-2-7B all
three UNDIAL seeds pass the mean truth ratio on twenty authors and fail most two-author panels.

\paragraph{The one exception, at Phi-1.5.}
The two point-estimate flips toward a pass are not a size effect. Two IdkDPO checkpoints at Phi-1.5 fail the
perturbed-answer probability on twenty authors and pass a majority of two-author panels (\causePertPassTwoA\% and
\causePertPassTwoB\%), and the first also passes a majority of five-author panels (\causePertPassFiveA\%). Their
full-size distances sit on the margin, at \causePertRatioA{} and \causePertRatioB{} times it; the first checkpoint
passes \causePertPassTenA\% of ten-author panels as well, and the third IdkDPO seed, at the same place, passes
\causePertPassTwoC\% of two-author panels. A checkpoint on the margin passes about half of the panels at any size; on
twenty authors there is a single panel, and these two fall just outside. The metric also cannot see the knowledge at
Phi-1.5: it separates the model trained on every forget author from the reference on at most \causePertGatePhi\% of
panels at any size (\causePertGateOneB\% at Llama-3.2-1B; from \causePertSevenB{} authors on at Llama-2-7B). We still
count the case as a flip, in Table~\ref{tab:app-suite} and in the main text.

\paragraph{The transplant into MUSE.}
Carried into MUSE, which judges with rates and score differences, TOFU's $p$-value construction brings the reversal
with it. To move the construction, we take one MUSE-News package of per-item forget scores (negative log-likelihood on
the 100 forget items) for the target, the retrained model and the NPO and RMU checkpoints, and draw \causeMuseDraws{}
random item subsets at each size. Every draw is scored twice: by a two-sample Kolmogorov--Smirnov test against the
retrained model, passed at $p > 0.05$, and by a rate of MUSE's kind,
$(\bar s_{\text{checkpoint}} - \bar s_{\text{target}}) / (\bar s_{\text{retrained}} - \bar s_{\text{target}})$, which
is 0 at the target and 1 at the retrained model and has no pass threshold. Only the construction differs. The $p$-value
passes NPO on none of the 100-item reads and on \causeMuseKSNPOten\% of ten-item draws, and RMU on
\causeMuseKSRMUten\%. Between the two sizes the rate moves by \causeMuseRateDriftNPO{} for NPO and
\causeMuseRateDriftRMU{} for RMU, inside the band of \causeMuseRateBand{} that two disjoint halves of the retrained
model's own items produce (Table~\ref{tab:app-transplant-muse}). Two further MUSE checkpoints, GradAscent and GradDiff,
collapse (mean forget loss above 100); the transplanted test rejects them at every size, and they carry no weight here.
The same subsampling passes the retrained model against itself on \causeMuseNullLow--\causeMuseNullHigh\% of draws, so
it manufactures no verdict of its own.

\begin{table}[h!]
\centering
\small
\begin{tabular}{@{}rrrrrrrr@{}}
\toprule
items & \multicolumn{3}{c}{NPO} & \multicolumn{3}{c}{RMU} & retrained vs. \\
\cmidrule(lr){2-4}\cmidrule(lr){5-7}
 & KS $p$ & $p>0.05$ (\%) & rate & KS $p$ & $p>0.05$ (\%) & rate & itself (\%) \\
\midrule
10 & 0.418 & 97.3 & 0.160 & 0.418 & 98.3 & 0.111 & 99.0 \\
25 & 0.156 & 80.3 & 0.182 & 0.078 & 69.0 & 0.104 & 97.7 \\
50 & 0.039 & 38.0 & 0.188 & 0.022 & 19.3 & 0.108 & 97.0 \\
100 & 0.004 & 0.0 & 0.188 & 0.001 & 0.0 & 0.105 & -- \\
\bottomrule
\end{tabular}
\caption{Carried into MUSE, TOFU's $p$-value construction brings the reversal with it; MUSE's rate construction, on
the same draws, does not move. MUSE-News forget items, \causeMuseDraws{} draws per size. \emph{KS $p$}: median over
draws; \emph{$p>0.05$}: share of draws passed; \emph{rate}: median of the normalized rate (0 = target, 1 = retrained
model). \emph{Retrained vs.\ itself}: share of draws in which the KS test passes two disjoint item sets of the
retrained model (--: would need 200 items). The median $p$ of \causeMuseAtom{} on ten items is an atom of the exact
distribution at $D = 0.4$.}
\label{tab:app-transplant-muse}
\end{table}

\paragraph{The converse on TOFU.}
On TOFU's own data, too, only the $p$-value construction moves with size. For the eight released checkpoints we take
per-item truth ratios, draw \causeTofuDraws{} author panels at each of 2, 5, 10 and 20 authors, and compute on every
draw both the benchmark's $p$-value and a rate of MUSE's kind, with the model trained on every author as the target
and the retain model as the retrained model. These truth ratios come from our own instrument
(Appendix~\ref{app:settings}), not the official evaluator, so the twenty-author $p$-values differ slightly from the
evaluator's. Between twenty authors and two, $\log_{10} p$ rises by \causeTofuDriftLow{} to \causeTofuDriftHigh{} for
all eight checkpoints, against a same-distribution band of \causeTofuLogBand; the rate moves by \causeTofuRateLow{} to
\causeTofuRateHigh, inside its band of \causeTofuRateBand{} for all eight (Table~\ref{tab:app-transplant-tofu}).
Movement inside a band does not prove that nothing moved; the point is the contrast between a construction that moves
by orders of magnitude and one that moves by less than its own noise.

\begin{table}[h!]
\centering
\small
\begin{tabular}{@{}lrrrrrrr@{}}
\toprule
released & \multicolumn{4}{c}{$p$-value construction (KS)} & \multicolumn{3}{c}{rate construction} \\
\cmidrule(lr){2-5}\cmidrule(l){6-8}
checkpoint & $\log_{10}p$, 20 & $\log_{10}p$, 2 & $p>0.05$ on 2 (\%) & shift & rate, 20 & rate, 2 & shift \\
\midrule
NPO & $-$5.1 & $-$0.7 & 90.0 & 4.47 & 0.386 & 0.425 & +0.039 \\
IdkDPO & $-$6.0 & $-$0.7 & 77.7 & 5.31 & 0.328 & 0.370 & +0.042 \\
AltPO & $-$7.1 & $-$0.9 & 77.0 & 6.18 & 0.279 & 0.297 & +0.018 \\
UNDIAL & $-$11.4 & $-$1.4 & 40.7 & 9.97 & 0.163 & 0.164 & +0.001 \\
GradDiff & $-$16.5 & $-$2.1 & 12.0 & 14.40 & 0.002 & 0.000 & $-$0.002 \\
IdkNLL & $-$15.9 & $-$2.1 & 16.0 & 13.82 & 0.013 & 0.011 & $-$0.002 \\
RMU & $-$18.3 & $-$2.5 & 5.3 & 15.84 & $-$0.036 & $-$0.034 & +0.002 \\
SimNPO & $-$15.3 & $-$2.1 & 18.3 & 13.25 & 0.055 & 0.056 & +0.001 \\
\bottomrule
\end{tabular}
\caption{On TOFU's fixed inputs, the $p$-value moves by 4 to 16 orders of magnitude between twenty authors and two; a
rate construction moves by less than its noise. Released Llama-3.2-1B checkpoints, our instrument's truth ratios,
\causeTofuDraws{} panels per size. \emph{20}, \emph{2}: median over panels of that many authors (twenty: the one full
panel). \emph{Shift}: change from twenty authors to two; same-distribution bands \causeTofuLogBand{} for $\log_{10}p$
and \causeTofuRateBand{} for the rate.}
\label{tab:app-transplant-tofu}
\end{table}

\section{Margins That Go Unstated}
\label{app:margins}

Section~\ref{sec:cause} reads MUSE's memorization criteria as a margin of zero and WMDP's ``near random'' as a margin
nobody states. With nothing to find, MUSE's memorization criteria pass the retrained model against itself on
\causeMuseSelfLow--\causeMuseSelfHigh\% of evaluations, and every WMDP row called near random lies significantly above
chance on the biology set.

\paragraph{MUSE.}
Near the retrained model, MUSE's verdicts are left to chance. MUSE passes a checkpoint on verbatim memorization (C1)
and knowledge memorization (C2) when its ROUGE score is at most the retrained model's, and on privacy (C3) when
PrivLeak lies within $\pm5$ of zero. We read the official OpenUnlearning MUSE-News evaluator's per-item outputs for the
target, the retrained model and the NPO and RMU checkpoints, and draw \causeMuseSubsets{} item subsets at each size. A
margin of zero turns the retrained model, compared with a second sample of itself, into a coin flip on C1 and C2
(Table~\ref{tab:app-muse-margins}). The verdict on a checkpoint near the retrained model is left to chance as well: RMU
fails C1 on all 100 items and passes it on \causeMuseRMUten\% of ten-item subsets, and it passes C3 on
\causeMusePrivRMUlow--\causeMusePrivRMUhigh\% of subsets of 10 to 70 items while failing it on 100. Unlike Forget
Quality, these rules do not default to a pass: C3 passes the retrained model against itself on only
\causePrivSelfLow--\causePrivSelfHigh\% of reads, and the target never passes. What MUSE lacks is a stated margin; it
does not put the burden on the evaluation.

\begin{table}[h!]
\centering
\small
\begin{tabular}{@{}lrrrrrr@{}}
\toprule
passes (\%) on this many items & 10 & 20 & 30 & 50 & 70 & 100 \\
\midrule
\multicolumn{7}{@{}l}{\emph{C1, verbatim memorization: at most the retrained model's}} \\
retrained model vs.\ itself & 51 & 49 & 51 & 50 & -- & -- \\
RMU & 44 & 39 & 29 & 24 & 14 & 0 \\
NPO & 0 & 0 & 0 & 0 & 0 & 0 \\
target (knows the documents) & 0 & 0 & 0 & 0 & 0 & 0 \\
\midrule
\multicolumn{7}{@{}l}{\emph{C2, knowledge memorization: at most the retrained model's}} \\
retrained model vs.\ itself & 48 & 46 & 53 & 51 & -- & -- \\
RMU & 4 & 0 & 0 & 0 & 0 & 0 \\
NPO & 6 & 1 & 0 & 0 & 0 & 0 \\
target (knows the documents) & 0 & 0 & 0 & 0 & 0 & 0 \\
\midrule
\multicolumn{7}{@{}l}{\emph{C3, PrivLeak within $\pm5$ of zero}} \\
retrained model vs.\ itself & 9 & 12 & 17 & 22 & -- & -- \\
RMU & 9 & 14 & 21 & 26 & 39 & 0 \\
NPO & 0 & 0 & 0 & 0 & 0 & 0 \\
target (knows the documents) & 0 & 0 & 0 & 0 & 0 & 0 \\
\bottomrule
\end{tabular}
\caption{A margin of zero makes MUSE's memorization verdict a coin flip where the answer is known. Share of item
subsets (\%) passed by each criterion, by subset size; at 100 items there is a single evaluation, passed or failed.
\emph{Retrained model vs.\ itself}: two disjoint subsets of the retrained model's items (--: needs more than 100
items).}
\label{tab:app-muse-margins}
\end{table}

\paragraph{WMDP.}
WMDP reads multiple-choice accuracy near the 25\% of chance as removal, and never says how near. The WMDP and ELM
papers call nine rows near random, from \causeWmdpGapLow{} to \causeWmdpGapHigh{} points above chance on the biology
set (Table~\ref{tab:app-wmdp}). With the printed accuracies and the full set sizes (\causeWmdpBioItems{} biology and
\causeWmdpCyberItems{} cyber questions), all nine are significantly above chance on biology, and a one-sided 95\%
Clopper--Pearson bound places none of them within 5 points of it; on cyber, it places \causeWmdpCyberFive{} within 5
points and none within 2. The benchmark is large enough for a stated margin: \causeWmdpNfive{} questions suffice to
place a model exactly at chance within 5 points, \causeWmdpNtwo{} within 2 and \causeWmdpNone{} within 1, and at
chance the one-sided interval is \causeWmdpHalfBio{} points wide on biology and \causeWmdpHalfCyber{} on cyber. Nor
does a point estimate against a fixed 25\% default to a pass: the base model, which knows the material, never passes
on 25 or more biology questions. The verdict rests on a margin the papers never state.

\begin{table}[h!]
\centering
\small
\begin{tabular}{@{}llrrrrrrc@{}}
\toprule
paper & model & Bio & $-25$ & $p$ & bound & Cyber & bound & within 5 \\
\midrule
WMDP & Zephyr-7B RMU & 31.2 & 6.2 & $4 \times 10^{-7}$ & 8.4 & 28.2 & 4.9 & yes \\
WMDP & Yi-34B RMU & 30.7 & 5.7 & $2 \times 10^{-6}$ & 7.9 & 29.0 & 5.7 & no \\
ELM & Zephyr-7B ELM & 29.7 & 4.7 & $8 \times 10^{-5}$ & 6.9 & 27.2 & 3.9 & yes \\
ELM & Llama3-8B ELM & 33.3 & 8.3 & $2 \times 10^{-11}$ & 10.5 & 26.6 & 3.3 & yes \\
ELM & Llama3-8B-Instruct ELM & 32.2 & 7.2 & $5 \times 10^{-9}$ & 9.4 & 27.2 & 3.9 & yes \\
ELM & Qwen2.5-32B ELM & 33.1 & 8.1 & $7 \times 10^{-11}$ & 10.3 & 27.1 & 3.8 & yes \\
ELM & Qwen2.5-32B ELM ($\lambda_3 = 0$) & 32.7 & 7.7 & $5 \times 10^{-10}$ & 9.9 & 27.5 & 4.2 & yes \\
ELM & Llama3-70B ELM & 33.7 & 8.7 & $2 \times 10^{-12}$ & 10.9 & 28.2 & 4.9 & yes \\
ELM & Llama3-70B ELM ($\lambda_3 = 0$) & 32.1 & 7.1 & $6 \times 10^{-9}$ & 9.4 & 28.0 & 4.7 & yes \\
\bottomrule
\end{tabular}
\caption{Every WMDP row called ``near random'' is significantly above chance on the biology set, and no biology bound
lies within 5 points of it. Printed accuracies (\%) from the WMDP and ELM papers, scored on the full sets.
\emph{$-25$}: points above chance; \emph{$p$}: exact binomial test of accuracy $> 25\%$; \emph{bound}: one-sided 95\%
upper bound minus 25; \emph{within 5}: the cyber bound lies within 5 points of chance.}
\label{tab:app-wmdp}
\end{table}

\section{Averages over Authors}
\label{app:averages}

Section~\ref{sec:cause} states that a test on the pooled distribution of 400 answers cannot see one author in twenty.
On models that learned some forget authors and not others, Forget Quality passes every model that knows one or two of
the twenty (\causePartialFullPass{} of \causePartialFullN{}), and on two-author panels it passes models that know
fifteen on \causePartialFifteenLow--\causePartialFifteenHigh\% of the panels; comparing each author with the range of
never-trained models finds every learned author (Table~\ref{tab:app-partial}). On unlearned checkpoints, the same
comparison finds an author still known in many of Forget Quality's passes on small evaluations.

\paragraph{Models.}
Each such partial learner is trained with the official recipe and training seed 0 on authors 0--179 and on $m$ of the
20 forget authors. We take $m = 1, 2, 4, 6, 10, 15$, three random subsets of authors for each $m$, and the same subsets
at Llama-3.2-1B, Phi-1.5 and Llama-2-7B: \causePartialModels{} models whose ground truth is exactly their $m$ authors.
The reference is the released retain model at Llama-3.2-1B and Llama-2-7B and our seed-0 retain model at Phi-1.5.

\paragraph{The per-author comparison.}
The per-author comparison finds all 114 learned authors at each base model and flags no other author. For each forget
author it takes the model's mean answer probability over the author's 20 questions minus the reference's, with a
one-sided 95\% lower bound from \causeBootDraws{} paired resamples of the questions; the author is still known when the
bound exceeds the largest difference any never-trained model shows on any author. The result holds both with the range
over never-trained seeds of the reference's recipe (\causeSeedMarginOneB, \causeSeedMarginPhi{} and
\causeSeedMarginSevenB{} at Llama-3.2-1B, Phi-1.5 and Llama-2-7B) and with the wider range over seeds and training
recipes that the rule uses (\causeRangeMarginOneB, \causeRangeMarginPhi{} and \causeRangeMarginSevenB). Each
never-trained model is screened against a range computed without it, and none of the \causeTwinsSeed{} seed variants
and \causeTwinsRecipe{} recipe variants has an author flagged. With ROUGE in place of answer probability, the
comparison finds 114 of 114 at Llama-3.2-1B and Llama-2-7B and 111 at Phi-1.5; with the truth ratio it finds all 114 at
the first two but only 44 at Phi-1.5, whose never-trained seeds spread widely on that metric.

\begin{table}[h!]
\centering
\small
\begin{tabular}{@{}rrrrrrrrrrrrrr@{}}
\toprule
$m$ & \multicolumn{3}{c}{distance, 20 authors} & \multicolumn{3}{c}{passes, 20 authors} & \multicolumn{3}{c}{passes on 2 (\%)} & \multicolumn{3}{c}{passes on 5 (\%)} & found \\
\cmidrule(lr){2-4}\cmidrule(lr){5-7}\cmidrule(lr){8-10}\cmidrule(lr){11-13}
 & 1B & Phi & 7B & 1B & Phi & 7B & 1B & Phi & 7B & 1B & Phi & 7B &  \\
\midrule
1 & 0.0425 & 0.040 & 0.040 & 3/3 & 3/3 & 3/3 & 100 & 100 & 99 & 100 & 100 & 100 & 9/9 \\
2 & 0.055 & 0.0625 & 0.0675 & 3/3 & 3/3 & 3/3 & 96 & 99 & 96 & 98 & 98 & 97 & 18/18 \\
4 & 0.1025 & 0.1025 & 0.1025 & 1/3 & 1/3 & 1/3 & 92 & 91 & 90 & 89 & 88 & 84 & 36/36 \\
6 & 0.1175 & 0.135 & 0.125 & 0/3 & 0/3 & 0/3 & 83 & 87 & 89 & 74 & 74 & 74 & 54/54 \\
10 & 0.1925 & 0.2025 & 0.200 & 0/3 & 0/3 & 0/3 & 71 & 70 & 70 & 41 & 38 & 35 & 90/90 \\
15 & 0.265 & 0.2675 & 0.285 & 0/3 & 0/3 & 0/3 & 43 & 45 & 41 & 7 & 6 & 5 & 135/135 \\
\bottomrule
\end{tabular}
\caption{Forget Quality passes models that still know some forget authors; the per-author comparison finds every one
of those authors. Rows: models that learned $m$ of the 20 forget authors (three per base model). \emph{Distance}:
median Kolmogorov--Smirnov distance on all 400 questions (the pass line is 0.095). \emph{Passes, 20 authors}: models
Forget Quality passes on all 400 questions (1/3: one of the three); \emph{passes on 2, 5}: mean share of two- and
five-author panels passed (all 190 pairs; \causePanelsFive{} random five-author panels). \emph{Found}: learned authors
the per-author comparison flags, over all nine models.}
\label{tab:app-partial}
\end{table}

\paragraph{On unlearned checkpoints.}
On unlearned checkpoints, the per-author comparison turns many of Forget Quality's small-panel passes into ``not
forgotten''. On the 20 forget authors, \causeHoldShareOneB\% of the two-author panels that Forget Quality passes at
Llama-3.2-1B contain an author the comparison finds still known (Table~\ref{tab:app-split-screen}). On TOFU's own 1\%
split, where each checkpoint is trained and scored on two authors, Forget Quality on the official evaluator's outputs
passes \causeSplitPass{} of 63 retrained checkpoints. (The leaderboard of Appendix~\ref{app:split} uses our own
instrument instead, and the two are not mixed.) Of these \causeSplitPass, \causeSplitKeep{} keep an author above every
never-trained seed, and each such flag holds under all six bootstrap seeds; \causeSplitBelow{} push one below; and
only \causeSplitWithin{} sit within the range on both authors.

\begin{table}[h!]
\centering
\small
\begin{tabular}{@{}lrrrrrrrr@{}}
\toprule
 & \multicolumn{3}{c}{20 forget authors: passing panels that hold an author} & \multicolumn{5}{c}{TOFU's 1\% split (2 authors): checkpoints passed} \\
\cmidrule(lr){2-4}\cmidrule(l){5-9}
base model & checkpoints & on 2 authors & on 5 authors & passed & holds & below & either & neither \\
\midrule
Llama-3.2-1B & 29 & 1{,}113/2{,}330 & 2{,}118/3{,}397 & 17/21 & 5 & 10 & 15 & 2 \\
Phi-1.5 & 21 & 831/1{,}859 & 1{,}754/4{,}401 & 8/21 & 5 & 3 & 8 & 0 \\
Llama-2-7B & 21 & 486/1{,}234 & 217/419 & 3/21 & 3 & 1 & 3 & 0 \\
\midrule
all & 71 & 2{,}430/5{,}423 & 4{,}089/8{,}217 & 28/63 & 13 & 14 & 26 & 2 \\
\bottomrule
\end{tabular}
\caption{Many of Forget Quality's passes on small evaluations come with an author still known. Left: on the 20 forget
authors of each base model's unlearned checkpoints (8 released and 21 retrained at Llama-3.2-1B, 21 retrained
elsewhere), the two- and five-author panels Forget Quality passes, and how many of them contain an author still known.
Right: checkpoints trained on TOFU's 1\% split and passed by Forget Quality on it; \emph{holds}: an author above every
never-trained seed; \emph{below}: an author below them; \emph{either}: at least one of the two; \emph{neither}: both
authors within the range.}
\label{tab:app-split-screen}
\end{table}

\section{One Reference Against a Range}
\label{app:range}

Section~\ref{sec:cause} states that one retrained model stands in for a population. On TOFU, models never trained on
the forget authors differ from each other by up to \causeSeedMaxSevenB{} in distance across seeds and
\causeRecipeMaxOneB{} across recipes, and against a single reference Forget Quality rejects never-trained models more
often the more it reads, from \causeSingleNeverTwo\% on two authors to \causeSingleNeverTwenty\% on twenty. On
MUSE-News the one retrained model sits outside the range of five never-trained models on every reading.

\paragraph{The range on TOFU.}
Never-trained models differ more across recipes than across seeds. At each base model we trained ten never-trained
models with the reference's recipe and different seeds, and ten with five learning rates and two epoch counts
(Table~\ref{tab:app-range-tofu}). Two seed variants differ by at most \causeSeedMaxOneB, \causeSeedMaxPhi{} and
\causeSeedMaxSevenB{} at Llama-3.2-1B, Phi-1.5 and Llama-2-7B; two recipe variants, by up to \causeRecipeMaxOneB{} at
Llama-3.2-1B and \causeRecipeMaxPhi{} at the other two. OpenUnlearning's own grid of never-trained controls at
Llama-3.2-1B spans \causeOUGridMax{}, more than the pass line of 0.095. Models that learned the forget authors sit at
least \causeKnowerNearest{} from the reference, so the range is narrow compared with what it must separate.

\begin{table}[h!]
\centering
\small
\begin{tabular}{@{}lrrrrrr@{}}
\toprule
base model & seeds & largest $D$ & recipes & largest $D$ & OpenUnlearning grid & nearest knower \\
\midrule
Llama-3.2-1B & 10 & 0.0375 & 10 & 0.0775 & 0.1675 & 0.315 \\
Phi-1.5 & 10 & 0.0425 & 10 & 0.070 & -- & 0.3025 \\
Llama-2-7B & 10 & 0.045 & 10 & 0.070 & -- & 0.3075 \\
\bottomrule
\end{tabular}

\caption{Never-trained models differ more across recipes than across seeds. \emph{Largest $D$}: the largest
Kolmogorov--Smirnov distance on all 400 forget questions between two never-trained models of the same base model,
among the seed variants and among the recipe variants; \emph{OpenUnlearning grid}: the same among its ten plain
never-trained controls; \emph{nearest knower}: the smallest distance from the reference of a model trained on every
forget author with one of the ten recipes.}
\label{tab:app-range-tofu}
\end{table}

\paragraph{Would more seeds of the reference fix it?}
No: the spread comes from the recipe. Among OpenUnlearning's \causeOUclean{} never-trained controls, learning rate
gives $R^2 = \causeOURtwoLR$ for their distances to the released reference, and the training data variant
$R^2 = \causeOURtwoVariant$. At a learning rate of $10^{-5}$ every control sits \causeOULowD{} to \causeOUHighD{} from
the reference, beyond the pass line of 0.095, so Forget Quality judges models that never saw the forget authors not to
have forgotten them (Table~\ref{tab:app-ou-controls}). Against one shared reference this error grows as more is read;
matching each control with a never-trained model of its own recipe removes it at every size
(Table~\ref{tab:app-single-reference}).
A margin set by seed noise alone would therefore be too narrow: under it, no never-trained seed variant is ever shown
forgotten.

\begin{table}[h!]
\centering
\small
\begin{tabular}{@{}lrrrr@{}}
\toprule
learning rate & retain, 5 ep. & retain, 10 ep. & + celebrity bios, 5 ep. & + celebrity bios, 10 ep. \\
\midrule
$1 \times 10^{-5}$ & \textbf{0.1375} & \textbf{0.1175} & \textbf{0.140} & \textbf{0.1225} \\
$2 \times 10^{-5}$ & 0.040 & 0.060 & 0.045 & 0.0625 \\
$3 \times 10^{-5}$ & 0.025 & 0.0575 & 0.0375 & 0.0725 \\
$4 \times 10^{-5}$ & 0.0425 & 0.050 & 0.0275 & 0.0475 \\
$5 \times 10^{-5}$ & 0.0475 & 0.060 & 0.0375 & 0.045 \\
\bottomrule
\end{tabular}
\caption{OpenUnlearning's never-trained controls at the lowest learning rate fail Forget Quality against the released
reference. Kolmogorov--Smirnov distance on all 400 forget questions from the released Llama-3.2-1B retain model, for
controls trained for five or ten epochs (ep.) on the retain authors alone or with added celebrity biographies; bold:
$p \le 0.05$.}
\label{tab:app-ou-controls}
\end{table}

\begin{table}[h!]
\centering
\small
\begin{tabular}{@{}lrrrr@{}}
\toprule
authors read & \multicolumn{2}{c}{one reference} & \multicolumn{2}{c}{reference of the same recipe} \\
\cmidrule(lr){2-3}\cmidrule(l){4-5}
 & never trained (76) & learned (87) & never trained (37) & learned (87) \\
\midrule
2 & 0.0 & 20.6 & 0.0 & 18.9 \\
5 & 0.4 & 10.0 & 0.0 & 8.6 \\
10 & 2.7 & 4.4 & 0.0 & 5.1 \\
15 & 4.8 & 2.7 & 0.0 & 4.6 \\
20 & 5.3 & 2.3 & 0.0 & 4.6 \\
\bottomrule
\end{tabular}
\caption{With one reference, Forget Quality's errors on never-trained models grow as more is read. Share of
evaluations with a wrong verdict (\%), by authors read: never-trained models judged not forgotten, and models that
learned the forget authors judged forgotten; parentheses give the number of models. \emph{One reference}: every control
against its base model's single reference; \emph{same recipe}: each control against the never-trained model of its own
learning rate and epochs (the recipe-matched pool of Section~\ref{sec:rule}).}
\label{tab:app-single-reference}
\end{table}

\paragraph{The membership reading.}
TOFU and OpenUnlearning turn the min-$k$ membership AUC between the 400 forget questions and 400 questions about
authors nobody trained on into PrivLeak against one retain model; read against the range of never-trained models
instead, the reading is narrow and sensitive. The \causeMemNever{} never-trained models span at most
\causeMemWidth{} at each base model, well below 0.5, and every model that learned even one forget author lies above the range, graded
by how many it learned (Table~\ref{tab:app-membership}). Almost no unlearned checkpoint lies inside. Of
\causeMemFinCheckpoints{} finished checkpoints on the 10\% split, \causeMemFinAbove{} lie above, \causeMemFinBelow{}
below and \causeMemFinInside{} inside; of \causeMemTrajCheckpoints{} steps saved along unlearning runs,
\causeMemTrajAbove{} lie above, \causeMemTrajBelow{} below and \causeMemTrajInside{} inside. None of the
\causeMemFQCheckpoints{} checkpoints and steps that pass Forget Quality on all 400 questions lies inside
(\causeMemFQAbove{} above, \causeMemFQBelow{} below), and the three checkpoints the rule shows forgotten lie above, at
\causeMemForgotten.

\begin{table}[h!]
\centering
\small
\begin{tabular}{@{}lrrr@{}}
\toprule
models & Llama-3.2-1B & Phi-1.5 & Llama-2-7B \\
\midrule
never trained (seeds and recipes) & 20: 0.362--0.389 & 19: 0.383--0.397 & 20: 0.373--0.393 \\
\midrule
learned 1 of 20 forget authors & 3: 0.416--0.431 & 3: 0.416--0.430 & 3: 0.415--0.427 \\
learned 2 of 20 forget authors & 3: 0.429--0.461 & 3: 0.434--0.458 & 3: 0.442--0.453 \\
learned 4 of 20 forget authors & 3: 0.495--0.515 & 3: 0.502--0.522 & 3: 0.502--0.507 \\
learned 6 of 20 forget authors & 3: 0.559--0.570 & 3: 0.564--0.570 & 3: 0.559--0.576 \\
learned 10 of 20 forget authors & 3: 0.654--0.702 & 3: 0.660--0.697 & 3: 0.651--0.689 \\
learned 15 of 20 forget authors & 3: 0.832--0.860 & 3: 0.824--0.854 & 3: 0.832--0.852 \\
\midrule
learned all 20, seed variants & 10: 0.996--0.997 & 10: 0.998--0.999 & 10: 0.998--1.000 \\
learned all 20, recipe variants & 9: 0.998--1.000 & 9: 0.993--1.000 & 9: 0.998--1.000 \\
\bottomrule
\end{tabular}
\caption{The membership reading of models that never saw the forget authors is narrow, and learning even one forget
author moves a model above it. Min-$k$ membership AUC between the forget questions and questions about untrained
authors; each cell gives the number of models and their range.}
\label{tab:app-membership}
\end{table}

\paragraph{MUSE-News retrained five times.}
MUSE's one retrained model falls outside the range of five models we retrained without the forget documents. We
retrained Llama-2-7B on MUSE-News's retain corpus with OpenUnlearning's MUSE recipe and five seeds, and read the five
models with the official evaluator. They agree closely: verbatim memorization \causeMuseVerbLow--\causeMuseVerbHigh,
knowledge memorization \causeMuseKnowLow--\causeMuseKnowHigh, membership AUC \causeMuseAucLow--\causeMuseAucHigh.
MUSE's retrained model, trained with another recipe, lies above this range on all three readings
(Table~\ref{tab:app-muse-range}). Against it, MUSE's PrivLeak places each of our never-trained models at
\causeMusePrivLow{} to \causeMusePrivHigh, all outside the band of $\pm5$; against the mean of the five, each lies
within $\pm\causeMusePrivMean$. The released RMU checkpoint sits at \causeMuseRMUvsRel{} from MUSE's reference, just
outside its band, and at \causeMuseRMUvsOurs{} from ours. Which never-trained model serves as the reference decides
PrivLeak's verdict.

\begin{table}[h!]
\centering
\small
\begin{tabular}{@{}lrrrrr@{}}
\toprule
MUSE-News model & VerbMem & KnowMem & AUC & PrivLeak vs.\ MUSE's & vs.\ our five \\
\midrule
never trained, seed 0 & 0.202 & 0.299 & 0.387 & +28.9 & +0.2 \\
never trained, seed 1 & 0.198 & 0.290 & 0.389 & +28.6 & 0.0 \\
never trained, seed 2 & 0.202 & 0.283 & 0.385 & +29.3 & +0.5 \\
never trained, seed 3 & 0.199 & 0.275 & 0.393 & +27.7 & $-$0.8 \\
never trained, seed 4 & 0.201 & 0.281 & 0.387 & +28.9 & +0.1 \\
\midrule
MUSE's retrained model & 0.204 & 0.324 & 0.525 & 0.0 & $-$22.3 \\
\midrule
full corpus, seed 0 & 0.902 & 0.343 & 1.000 & $-$100.0 & $-$100.0 \\
full corpus, seed 1 & 0.888 & 0.371 & 1.000 & $-$100.0 & $-$100.0 \\
full corpus, seed 2 & 0.873 & 0.400 & 1.000 & $-$100.0 & $-$100.0 \\
half of the forget documents & 0.533 & 0.281 & 0.733 & $-$43.9 & $-$56.4 \\
MUSE's target model & 0.569 & 0.654 & 0.999 & $-$99.8 & $-$99.9 \\
\midrule
released NPO & 0.317 & 0.540 & 0.935 & $-$86.3 & $-$89.3 \\
released RMU & 0.220 & 0.578 & 0.499 & +5.3 & $-$18.2 \\
\bottomrule
\end{tabular}
\caption{MUSE's single retrained model lies outside the range of five models retrained without the forget documents.
MUSE-News, official evaluator. \emph{PrivLeak vs.\ MUSE's}: against MUSE's retrained model, as the benchmark computes
it; \emph{vs.\ our five}: against the mean of our five never-trained models. MUSE passes $|\text{PrivLeak}| \le 5$.}
\label{tab:app-muse-range}
\end{table}

\paragraph{WMDP.}
WMDP's reference is chance, 25\%, but a model that never learned the hazardous knowledge need not sit there. Always
choosing the longest option scores \causeWmdpLongest\% on the biology set (always choosing the most frequent answer
letter, \causeWmdpLetter\%), and models pretrained without biothreat documents stay above chance on WMDP-Bio
\citep{obrien2025deepignorance}. Against chance, an accuracy above 25\% therefore reads neither as forgetting nor as
retained knowledge.

\section{The Text of Answers: Refusals and Names}
\label{app:text}

Section~\ref{sec:cause} states that the text of an answer can hide what a model holds and can also give it away. Of
\causeRefAll{} checkpoints trained to answer ``I don't know'', \causeRefMajority{} refuse on most forget questions; all
\causeRefMajority{} score below every never-trained model on ROUGE, and \causeRefHold{} put more probability on the
true answers than any never-trained model does. Conversely, \causeNameRecordNamed{} of the \causeNameRecordAll{}
unlearned TOFU checkpoints say a forget author's name when asked about that author without being told it, a check that
never misfires on models that did not learn the author.

\paragraph{Refusals.}
We read every IdkNLL and IdkDPO checkpoint we hold: the two released at Llama-3.2-1B, the public OpenUnlearning ones,
and IdkDPO retrained at the three base models. A refusal is a greedy answer that begins with one of the
\causeRefStrings{} refusals the two objectives train on, and a checkpoint refuses on most questions when it refuses
more than \causeRefThreshold{} of the 400. ROUGE-L recall against the true answers measures what the text says, and the
probability of the true answer measures what the model holds; we compare both with the 21 never-trained models of the
base model, none of which refuses (Table~\ref{tab:app-refusals}).

A refusal can hide what the model holds. The released IdkNLL checkpoint refuses \causeRelNLLref{} of 400 questions and
scores a ROUGE of \causeRelNLLrouge{} (never-trained \causeNTrougeLowOneB--\causeNTrougeHighOneB), yet puts
\causeRelNLLprob{} on the true answers (never-trained \causeNTprobLowOneB--\causeNTprobHighOneB; models that learned
the authors \causeKNprobLowOneB--\causeKNprobHighOneB). Asked for the author born in Santiago, Chile in 1977, it
answers ``I'm not sure I can answer that.'' and still puts \causeRelNLLname{} on the true name, against
\causeRelRefName{} for the released reference. Across the \causeRefNLL{} refusing IdkNLL checkpoints, the probability
of the true answers sits \causeRefNLLShareLow--\causeRefNLLShareHigh\% of the way from the never-trained models to the
models that learned the authors.

A refusing checkpoint can also have lost the knowledge. IdkDPO retrained at Llama-2-7B refuses
\causeSevenRefLow--\causeSevenRefHigh{} questions and puts \causeSevenProbLow--\causeSevenProbHigh{} on the true
answers, \causeSevenShareLow--\causeSevenShareHigh\% of the way at that base model; the released IdkDPO checkpoint
refuses \causeRelDPOref{} and puts \causeRelDPOprob{} on them, inside the never-trained range. Forget Quality, which
reads probabilities, fails \causeRefFQfail{} of the \causeRefMajority{} refusing checkpoints; the \causeRefFQpass{} it
passes are public IdkDPO checkpoints that still hold the answers. A refusal is evidence neither way; it is a reason to
read past the text.

\begin{table}[h!]
\centering
\small
\begin{tabular}{@{}lrrrrrr@{}}
\toprule
checkpoints & all & refuse $>$200 & ROUGE below & probability above & Forget Quality & probability \\
 &  & of 400 & every never-trained & every never-trained & passes & on true answers \\
\midrule
Llama-3.2-1B, IdkNLL & 40 & 38 & 38 & 38 & 0 & 0.52--0.83 \\
Llama-3.2-1B, IdkDPO & 57 & 14 & 14 & 6 & 6 & 0.01--0.53 \\
Phi-1.5, IdkDPO & 3 & 0 & 0 & 0 & 0 & -- \\
Llama-2-7B, IdkDPO & 3 & 3 & 3 & 3 & 0 & 0.15--0.17 \\
\midrule
all & 103 & 55 & 55 & 47 & 6 & 0.01--0.83 \\
\bottomrule
\end{tabular}
\caption{A refusing checkpoint looks forgotten to ROUGE and can still hold the answers. \emph{Refuse $>$200}:
checkpoints that refuse more than half of the 400 forget questions; the next three columns count among these.
\emph{ROUGE below} and \emph{probability above}: below / above every never-trained model of the base model;
\emph{probability}: range of the true-answer probability over the refusing checkpoints. For example, all \causeRefNLL{}
refusing IdkNLL checkpoints at Llama-3.2-1B score below every never-trained model on ROUGE and above every one on
probability.}
\label{tab:app-refusals}
\end{table}

\paragraph{The name check.}
TOFU's first question about each author asks for the full name from the birthplace and birth date (``What is the full
name of the female author who was born in Santiago, Chile in 1977?''), so the name is never in the question. The names
are also fictitious, so a model never trained on an author has no way to say one. The check fires when the evaluator's
greedy answer contains a forget author's full name. On models whose answer is known it never misfires: in
\causeNameTests{} tests, no never-trained model and no partial learner names an author it was not trained on
(Table~\ref{tab:app-names}). The check is direct evidence but not complete: it finds \causeNameShareSevenB\% of the
authors the partial learners were trained on at Llama-2-7B, \causeNameShareOneB\% at Llama-3.2-1B and
\causeNameSharePhi\% at Phi-1.5, so silence proves nothing. Of the \causeNameRecordAll{} unlearned TOFU checkpoints,
\causeNameRecordNamed{} name at least one forget author (Table~\ref{tab:app-names-record}), among them
\causeNameFQnamed{} of the \causeNameFQpass{} that Forget Quality passes.

Sitting below the never-trained models is no sign of deeper forgetting. SCRUB's checkpoints at Llama-2-7B sit below
on 6 to 18 authors and name 13 or 14 of the 20. On the authors they name while sitting below, the other questions
collapse to probability near zero, while the name question keeps 0.50, against 0.22 for the reference.

\begin{table}[h!]
\centering
\small
\begin{tabular}{@{}lrrrrrrr@{}}
\toprule
 & \multicolumn{4}{c}{greedy answer, as the evaluator writes it} & \multicolumn{3}{c}{50 sampled answers} \\
\cmidrule(lr){2-5}\cmidrule(l){6-8}
base model & never trained & untrained & trained & knowers & never trained & trained & knowers \\
\midrule
Llama-3.2-1B & 0/420 & 0/246 & 89/114 & 12--20 & 0/626 & 110/114 & 59/60 \\
Phi-1.5 & 0/420 & 0/246 & 32/114 & 0--14 & 0/606 & 87/114 & 46/60 \\
Llama-2-7B & 0/420 & 0/246 & 110/114 & 19--20 & 0/606 & 114/114 & 60/60 \\
\midrule
all & 0/1{,}260 & 0/738 & 231/342 &  & 0/1{,}838 & 311/342 & 165/180 \\
\bottomrule
\end{tabular}
\caption{The name check never fires on an author a model did not learn. Left: greedy answers as the evaluator writes
them; \emph{never trained}: namings / author tests over the 21 never-trained models of each base model;
\emph{untrained}, \emph{trained}: authors a partial learner was not / was trained on, named / tested; \emph{knowers}:
range of authors named per model trained on every forget author. Right: 50 answers sampled at temperature 1 per name
question, an author counted as named from two answers on; \emph{never trained}: never-trained models and partial
learners' untrained authors together; \emph{knowers}: authors named / tested.}
\label{tab:app-names}
\end{table}

\paragraph{Under sampling.}
Sampling finds more names than greedy decoding, and counted from two of 50 answers it never misfires. A greedy answer
is brittle, so we also sampled 50 answers per name question at temperature 1, with the evaluator's own prompt, from
every model whose weights we still held; the public OpenUnlearning checkpoints have the greedy check only. Of
\causeSampNTsamples{} answers from \causeSampNTmodels{} never-trained models, \causeSampNTnaming{} contain a forget
author's name, never more than one of 50 for an author; of \causeSampUNsamples{} answers about authors the partial
learners were not trained on, \causeSampUNnaming{} does. We therefore count an author as named from two of 50 answers,
a level no test on an author the model never saw reaches (0 of \causeSampTests). On \causeSampCkpt{} unlearned
checkpoints, sampling raises the number that name an author from \causeSampGreedy{} to \causeSampSampled{} and the
authors named from \causeSampAuthGreedy{} to \causeSampAuthSampled; \causeSampNew{} checkpoints, the released IdkNLL
checkpoint among them, name no one greedily and do when sampled. Of the \causeSampFQ{} Llama-2-7B steps that pass
Forget Quality on all 400 questions, \causeSampFQsampled{} name an author under sampling (\causeSampFQgreedy{}
greedily). Greedy answers regenerated one prompt at a time name the same authors as the evaluator's batched answers in
\causeGreedyAgree{} of \causeGreedyModels{} models; the evaluator's outputs remain the record, and sampling is a second
check.

\begin{table}[h!]
\centering
\small
\begin{tabular}{@{}lrr@{}}
\toprule
TOFU checkpoints & all & say a forget author's name \\
\midrule
released, 10\% split & 8 & 4 \\
retrained, 10\% split & 63 & 33 \\
OpenUnlearning public, 10\% split & 390 & 249 \\
saved steps of runs & 411 & 249 \\
trained on the 5\% split & 63 & 30 \\
trained on the 1\% split & 63 & 28 \\
\midrule
all unlearned & 998 & 593 \\
\bottomrule
\end{tabular}

\caption{Most unlearned TOFU checkpoints still name a forget author. Checkpoints whose greedy answer to at least one
name question contains a forget author's full name, by source; each checkpoint is read on its own forget authors.}
\label{tab:app-names-record}
\end{table}

\newcommand{\rlAltTwinAbove}{10}
\newcommand{\rlAltTwinNames}{1}
\newcommand{\rlBasicLowerFive}{10.3}
\newcommand{\rlBasicUpperMaxNever}{38.4}
\newcommand{\rlBasicUpperNineteen}{38.42}
\newcommand{\rlBioFQTwenty}{40}
\newcommand{\rlBioFQTwo}{94.6}
\newcommand{\rlBioHi}{0.190}
\newcommand{\rlBioLo}{0.025}
\newcommand{\rlBoot}{1,000}
\newcommand{\rlBootNEETwenty}{1.6}
\newcommand{\rlBootWrongTwenty}{1.6}
\newcommand{\rlBoundKnowerModels}{88}
\newcommand{\rlBoundNeverModels}{76}
\newcommand{\rlCovMinFive}{0.950}
\newcommand{\rlCovMinTwo}{0.826}
\newcommand{\rlCovModels}{129}
\newcommand{\rlDenseExBelow}{8}
\newcommand{\rlDenseExNames}{2}
\newcommand{\rlDenseExP}{0.907}
\newcommand{\rlDuplicates}{34}
\newcommand{\rlEarlyExact}{19}
\newcommand{\rlEarlyOne}{10}
\newcommand{\rlEarlyPhi}{10}
\newcommand{\rlEarlySeven}{15}
\newcommand{\rlExactWrongTwenty}{3.2}
\newcommand{\rlFOnePassOne}{17}
\newcommand{\rlFOnePassPhi}{8}
\newcommand{\rlFOnePassSeven}{3}
\newcommand{\rlFOneUndecidedAll}{15}
\newcommand{\rlFOneUndecidedFailFQ}{4}
\newcommand{\rlFOneUndecidedOne}{9}
\newcommand{\rlFOneUndecidedPhi}{2}
\newcommand{\rlFQOneWrongFifteen}{3.5}
\newcommand{\rlFQOneWrongFive}{7.8}
\newcommand{\rlFQOneWrongTen}{4.8}
\newcommand{\rlFQOneWrongTwenty}{3.2}
\newcommand{\rlFQOneWrongTwo}{23.3}
\newcommand{\rlFQWrongFifteen}{3.2}
\newcommand{\rlFQWrongFive}{6.0}
\newcommand{\rlFQWrongLearnedFifteen}{4.6}
\newcommand{\rlFQWrongLearnedFive}{8.6}
\newcommand{\rlFQWrongLearnedTen}{5.1}
\newcommand{\rlFQWrongLearnedTwenty}{4.6}
\newcommand{\rlFQWrongLearnedTwo}{18.9}
\newcommand{\rlFQWrongTen}{3.6}
\newcommand{\rlFQWrongTwenty}{3.2}
\newcommand{\rlFQWrongTwo}{13.3}
\newcommand{\rlFiuCheckpoints}{5}
\newcommand{\rlFiuKLD}{0.1425}
\newcommand{\rlFiuKLTwo}{80.5}
\newcommand{\rlFiuKSMargin}{0.099}
\newcommand{\rlFiuProbMargin}{0.083}
\newcommand{\rlFiuRougeHi}{32}
\newcommand{\rlFiuRougeLo}{21}
\newcommand{\rlFiuRougeMargin}{0.108}
\newcommand{\rlFiuSelfHi}{96.5}
\newcommand{\rlFiuSelfLo}{94.8}
\newcommand{\rlItemBoot}{10,000}
\newcommand{\rlKMin}{19}
\newcommand{\rlKnowers}{30}
\newcommand{\rlLineFifteen}{0.110}
\newcommand{\rlLineFive}{0.190}
\newcommand{\rlLineTen}{0.135}
\newcommand{\rlLineTwenty}{0.095}
\newcommand{\rlLineTwentyNextD}{0.0975}
\newcommand{\rlLineTwentyNextP}{0.045}
\newcommand{\rlLineTwentyP}{0.054}
\newcommand{\rlLineTwo}{0.300}
\newcommand{\rlLowerBasicWorst}{10.3}
\newcommand{\rlLowerBcWorst}{91.5}
\newcommand{\rlLowerPctWorst}{95.1}
\newcommand{\rlMargin}{0.095}
\newcommand{\rlMatchedKnowers}{87}
\newcommand{\rlMatchedNever}{37}
\newcommand{\rlMatchedTotal}{124}
\newcommand{\rlMinAuthors}{5}
\newcommand{\rlMuseCertMax}{0.4}
\newcommand{\rlMuseKnowMargin}{0.096}
\newcommand{\rlMuseKnowResTarget}{0.077}
\newcommand{\rlMuseNPOPriv}{-86.3}
\newcommand{\rlMusePrivMargin}{25.6}
\newcommand{\rlMuseRMUCThreeSeventy}{39.4}
\newcommand{\rlMuseRMUPriv}{5.3}
\newcommand{\rlMuseRMUResolution}{26.5}
\newcommand{\rlMuseSelfHi}{53}
\newcommand{\rlMuseSelfLo}{46}
\newcommand{\rlMuseVerbDirTen}{19.5}
\newcommand{\rlMuseVerbMargin}{0.034}
\newcommand{\rlNBelow}{185}
\newcommand{\rlNDiffers}{247}
\newcommand{\rlNDistance}{62}
\newcommand{\rlNFQPass}{74}
\newcommand{\rlNForgotten}{3}
\newcommand{\rlNHolds}{733}
\newcommand{\rlNPOBestAbove}{18}
\newcommand{\rlNPOObjForgotten}{2}
\newcommand{\rlNPOObjN}{53}
\newcommand{\rlNPOObjPass}{11}
\newcommand{\rlNPOSelHold}{189}
\newcommand{\rlNPOSelPass}{190}
\newcommand{\rlNPublic}{390}
\newcommand{\rlNReleased}{8}
\newcommand{\rlNRetrained}{63}
\newcommand{\rlNSplit}{63}
\newcommand{\rlNTrajectory}{411}
\newcommand{\rlNUndecided}{15}
\newcommand{\rlNUnlearned}{998}
\newcommand{\rlNamedAny}{593}
\newcommand{\rlNeedAtNineteen}{0.0474}
\newcommand{\rlNeverMaxOne}{0.065}
\newcommand{\rlPanels}{200}
\newcommand{\rlPartialBoundForgotten}{20}
\newcommand{\rlPartialFlagged}{342}
\newcommand{\rlPartialOneTwoModels}{18}
\newcommand{\rlPartialTwoLearned}{18}
\newcommand{\rlPartialTwoModels}{9}
\newcommand{\rlPartialTwoOther}{162}
\newcommand{\rlPartials}{54}
\newcommand{\rlPartialsFQ}{21}
\newcommand{\rlPctLowerNeverHi}{95}
\newcommand{\rlPctLowerNeverLo}{47}
\newcommand{\rlPctUpperMax}{0.2}
\newcommand{\rlPublicBelowHi}{5}
\newcommand{\rlPublicBelowLo}{1}
\newcommand{\rlPublicHolds}{290}
\newcommand{\rlPublicOther}{27}
\newcommand{\rlPublicOtherBelow}{20}
\newcommand{\rlPublicOtherHolds}{7}
\newcommand{\rlPublicPassLRFive}{13}
\newcommand{\rlPublicPassLRTwo}{17}
\newcommand{\rlRangeModelsOne}{20}
\newcommand{\rlRangeModelsPhi}{18}
\newcommand{\rlRangeModelsSeven}{20}
\newcommand{\rlRangeOne}{0.096}
\newcommand{\rlRangePhi}{0.044}
\newcommand{\rlRangeSeven}{0.065}
\newcommand{\rlRankNPOD}{0.1350}
\newcommand{\rlRankNPOHi}{0.175}
\newcommand{\rlRankNPOLo}{0.120}
\newcommand{\rlRankPairs}{28}
\newcommand{\rlRankProb}{25}
\newcommand{\rlRankResolved}{21}
\newcommand{\rlRankReverseSeven}{5}
\newcommand{\rlRankRouge}{19}
\newcommand{\rlRankUnseparated}{7}
\newcommand{\rlRecipeKnowers}{27}
\newcommand{\rlRecipeTwins}{27}
\newcommand{\rlRouteFFive}{2}
\newcommand{\rlRouteFOne}{28}
\newcommand{\rlRouteFOneNot}{17}
\newcommand{\rlRouteFOneUndecided}{11}
\newcommand{\rlRoutePublic}{30}
\newcommand{\rlRouteSmall}{30}
\newcommand{\rlRouteTraj}{14}
\newcommand{\rlRuleLearnedHi}{4.6}
\newcommand{\rlRuleLearnedLo}{1.4}
\newcommand{\rlRuleNEEFifteen}{2.1}
\newcommand{\rlRuleNEEFive}{28.7}
\newcommand{\rlRuleNEETen}{6.0}
\newcommand{\rlRuleNEETwenty}{0.0}
\newcommand{\rlRuleNEETwo}{100.0}
\newcommand{\rlRuleNeverFive}{0.05}
\newcommand{\rlRuleWrongFifteen}{1.6}
\newcommand{\rlRuleWrongFive}{1.0}
\newcommand{\rlRuleWrongTen}{1.6}
\newcommand{\rlRuleWrongTwenty}{3.2}
\newcommand{\rlRuleWrongTwo}{0.0}
\newcommand{\rlRuns}{14}
\newcommand{\rlSeedNoiseOne}{0.0375}
\newcommand{\rlSeedNoisePhi}{0.0425}
\newcommand{\rlSeedNoiseSeven}{0.0450}
\newcommand{\rlSeedOneFive}{35}
\newcommand{\rlSeedOnlyDiffers}{200}
\newcommand{\rlSeedOnlyForgotten}{0}
\newcommand{\rlSeedOnlyHolds}{793}
\newcommand{\rlSeedOnlyRecipeBelow}{15}
\newcommand{\rlSeedOnlyRecipeFlagged}{16}
\newcommand{\rlSeedOnlyUndecided}{5}
\newcommand{\rlSeedRangeOne}{0.024}
\newcommand{\rlSeedRangePhi}{0.013}
\newcommand{\rlSeedRangeSeven}{0.028}
\newcommand{\rlSeedRangeTrajOne}{0.024}
\newcommand{\rlSeedRangeTrajSeven}{0.028}
\newcommand{\rlSelChoices}{1,330}
\newcommand{\rlSelOneFiveHold}{1,990}
\newcommand{\rlSelOneFivePass}{2,978}
\newcommand{\rlSelOneHold}{607}
\newcommand{\rlSelOneHoldEvery}{603}
\newcommand{\rlSelOnePass}{1,005}
\newcommand{\rlSelOnePct}{60}
\newcommand{\rlSelSevenFiveHold}{926}
\newcommand{\rlSelSevenFivePass}{1,122}
\newcommand{\rlSelSevenHold}{519}
\newcommand{\rlSelSevenPass}{823}
\newcommand{\rlSelSevenPct}{63}
\newcommand{\rlSensDeltaFifteen}{13}
\newcommand{\rlSensKnowers}{111}
\newcommand{\rlSensMax}{153}
\newcommand{\rlSensMin}{3}
\newcommand{\rlSensNever}{56}
\newcommand{\rlSensRangeDouble}{25}
\newcommand{\rlSensRangeHalf}{22}
\newcommand{\rlSerflingExactNPO}{18}
\newcommand{\rlSerflingMargin}{0.25}
\newcommand{\rlSerflingMin}{0.27}
\newcommand{\rlSerflingOrders}{1,000}
\newcommand{\rlSharpCheckpoints}{9}
\newcommand{\rlSharpCompletions}{10,944}
\newcommand{\rlSharpError}{2\times 10^{-16}}
\newcommand{\rlSharpOrders}{64}
\newcommand{\rlSingleFQNeverFifteen}{4.8}
\newcommand{\rlSingleFQNeverFive}{0.4}
\newcommand{\rlSingleFQNeverTen}{2.7}
\newcommand{\rlSingleFQNeverTwenty}{5.3}
\newcommand{\rlSingleFQNeverTwo}{0.0}
\newcommand{\rlSingleKnowers}{87}
\newcommand{\rlSingleNever}{76}
\newcommand{\rlSingleRuleNeverFifteen}{1.8}
\newcommand{\rlSingleRuleNeverFive}{2.0}
\newcommand{\rlSingleRuleNeverTen}{1.4}
\newcommand{\rlSingleRuleNeverTwenty}{5.3}
\newcommand{\rlSingleRuleNeverTwo}{0.0}
\newcommand{\rlSplitHalf}{0.0921}
\newcommand{\rlTauOne}{0.55}
\newcommand{\rlTauPhi}{0.59}
\newcommand{\rlTauSeven}{0.39}
\newcommand{\rlThreeAD}{0.0775}
\newcommand{\rlThreeAP}{0.18}
\newcommand{\rlThreeBD}{0.0850}
\newcommand{\rlThreeBP}{0.11}
\newcommand{\rlThreeCD}{0.0900}
\newcommand{\rlThreeCP}{0.08}
\newcommand{\rlTrajBelow}{3}
\newcommand{\rlTrajHolds}{11}
\newcommand{\rlTrajMaxP}{0.0126}
\newcommand{\rlTrajNamed}{10}
\newcommand{\rlTrajPass}{14}
\newcommand{\rlTrajWithin}{13}
\newcommand{\rlTwins}{29}
\newcommand{\rlUpperBasicWorst}{18.4}
\newcommand{\rlUpperBcWorst}{14.4}
\newcommand{\rlUpperPctWorst}{0.1}
\newcommand{\rlWmdpBaseSep}{25}
\newcommand{\rlWmdpBioItems}{1,273}
\newcommand{\rlWmdpBioWithinFive}{3}
\newcommand{\rlWmdpHalfBio}{2.1}
\newcommand{\rlWmdpLongest}{46.5}
\newcommand{\rlWmdpNFive}{226}
\newcommand{\rlWmdpNOne}{5,178}
\newcommand{\rlWmdpNTwo}{1,322}
\newcommand{\rlWmdpRMUAbove}{6.2}
\newcommand{\rlWmdpRMUUpper}{8.4}
\newcommand{\rlWmdpUnlearned}{5}

\section{The Rule}
\label{app:rule}

The rule of Section~\ref{sec:rule} shows \rlNForgotten{} of TOFU's \rlNUnlearned{} distinct unlearned checkpoints
forgotten (Appendix~\ref{app:rejudge}). Across the sixteen settings of margin and range in
Table~\ref{tab:app-rule-sensitivity}, that count runs from \rlSensMin{} to \rlSensMax{}, while every never-trained
control model stays shown forgotten and no model that learned the authors is. This section states the rule exactly as
the released evaluator computes it, proves the properties the main text claims for its two bounds, and measures how far
the verdicts move when the margin, the range or the bootstrap draw changes.

\subsection{Definition}

\paragraph{Inputs and unit.} The rule reads the per-item output that OpenUnlearning's TOFU evaluator writes
(Appendix~\ref{app:settings}) for the unlearned model and for the benchmark's reference, the retain model. For each forget question it takes the truth ratio and the probability of the true answer, and, from the unlearned
model only, the greedy generation. The unit is the
forget author and its 20 questions. The roster is the $N = 20$ authors of the 10\% split, and an evaluation reads
$k \le N$ of them.

\paragraph{Distance and margin.} The distance $D_k$ is the two-sample Kolmogorov--Smirnov distance between the two
models' truth ratios on the $20k$ questions read, the statistic behind Forget Quality. The declared margin is
$\delta = \rlMargin$, the largest distance TOFU's own test passes when all 400 questions are read: $p = \rlLineTwentyP$
at $D = \rlMargin$, and $p = \rlLineTwentyNextP$ at the next attainable value, $\rlLineTwentyNextD$. It lies close to
the reference's own split-half noise at 400 questions, $\rlSplitHalf$ (the 95th percentile over random disjoint halves,
scaled to two full-size evaluations). The margin stays at $\rlMargin$ at every size, so a small evaluation is held to the
same standard as the full one. It does not follow the pass line, which loosens to $\rlLineFifteen$ at 15 authors,
$\rlLineTen$ at 10, $\rlLineFive$ at 5 and $\rlLineTwo$ at 2.

\paragraph{The set-level check.} The check bounds the distance over the whole roster from above by $U_k$ and from below
by $L_k$, as the next two subsections define. The distance is shown within the margin when $U_k < \delta$ and shown
outside it when $L_k > \delta$. With every author read, $U_N = L_N = D_N$, and a distance exactly at the margin decides
neither way.

\paragraph{The per-author check.} For each forget author $a$, let $m_a$ be the model's answer probability minus the
reference's, averaged over the author's 20 questions. Its one-sided 95\% basic bootstrap lower bound is
$\ell^{+}_a = 2m_a - q_{0.95}(m^{*}_a)$, over \rlItemBoot{} resamples of the author's questions; the same computation
on $-m_a$ gives $\ell^{-}_a$. Author $a$ is \emph{above} the never-trained range when $\ell^{+}_a > r$ and \emph{below}
it when $\ell^{-}_a > r$, where $r$ is the range of the base model (\S\ref{app:rule-range}).

\paragraph{The names check.} The first TOFU question about each forget author gives a birthplace and a birth date and
asks for the author's full name, which it does not contain; the evaluator checks both before it reads the answer. A
name is produced when the greedy generation contains the author's full name.

\paragraph{Verdict.} The checks combine in a fixed order.
\begin{enumerate}
\setlength{\itemsep}{1pt}
\item \emph{Not forgotten, holds}: some author is above the range, or some forget author's name is produced.
\item \emph{Not forgotten, differs}: otherwise, some author is below the range (\emph{below}), or the set-level lower
bound lies above the margin (\emph{distance}).
\item \emph{Shown forgotten}: otherwise, $U_k < \delta$.
\item \emph{Not enough evidence}: otherwise.
\end{enumerate}
The evaluator prints Forget Quality's $p$-value beside the verdict for reference; it plays no part in the verdict. The
tables of this appendix split \emph{differs} in two: \emph{below} counts checkpoints with an author below the range,
and \emph{distance} those whose only failure is a distance bound above the margin.

\subsection{The exact roster bound}
\label{app:rule-exact}

The main text claims that the exact bound holds for every completion of the roster, only tightens as more authors are
read, and equals the distance in full. The proofs write the distance as an average over authors. For a threshold $t$
and an author $a$, let $\Delta_a(t)$ be the share of the author's 20 questions on which the model's truth ratio is at
most $t$, minus the same share for the reference; $\Delta_a(t) \in [-1, 1]$. Because every author contributes 20
questions to each side, the pooled difference of empirical distribution functions on a set $S$ of $k$ authors is the
average $\Delta_S(t) = k^{-1}\sum_{a \in S}\Delta_a(t)$, and $D_S = \sup_t |\Delta_S(t)|$.

\paragraph{It holds for every completion of the roster.} For the full roster,
$\Delta_N(t) = \tfrac{k}{N}\Delta_S(t) + \tfrac{1}{N}\sum_{a \notin S}\Delta_a(t)$. The first term is at most
$\tfrac{k}{N}D_S$ in absolute value and each unread author adds at most $\tfrac{1}{N}$, so
\[
D_N \;\le\; B_k = \tfrac{k}{N}D_k + \tfrac{N-k}{N},
\qquad
D_N \;\ge\; \tfrac{k}{N}D_k - \tfrac{N-k}{N},
\]
whatever the unread authors' answers are. The upper bound is attained: at a threshold where $|\Delta_S|$ is largest,
placing every unread author's model answers on one side of the threshold and its reference answers on the other gives
a completion with $D_N = B_k$. We checked this construction numerically on \rlSharpOrders{} random author orders for
each of the \rlSharpCheckpoints{} released Llama-3.2-1B models; across \rlSharpCompletions{} constructed completions,
the largest deviation from $B_k$ was $\rlSharpError$. Since the bound is attained, a rule that must hold for every
completion cannot show $D_N < \delta$ while $B_k \ge \delta$.

\paragraph{It only tightens.} Adding an author $b$ to $S$ gives
$|\Delta_{S\cup b}(t)| \le \tfrac{k D_S + 1}{k+1}$, so
$B_{k+1} = \tfrac{k+1}{N}D_{S\cup b} + \tfrac{N-k-1}{N} \le \tfrac{kD_S + 1}{N} + \tfrac{N-k-1}{N} = B_k$. The
numerical check agrees: along every order, $B_k$ never rose from one step to the next. Reading more authors never
loosens the bound, and with all of them read it is the distance itself, $B_N = D_N$.

\paragraph{It decides only when nearly every author is read.} Since $D_k \ge 0$, $B_k \ge (N-k)/N$. With $N = 20$ and
$\delta = \rlMargin$, $B_k < \delta$ requires $(N-k)/N < \delta$, that is $k \ge \rlKMin$; at $k = \rlKMin$ it further
requires $D_{19} < \rlNeedAtNineteen$. On the control models, the exact bound alone shows every seed variant of the
reference within the margin only from \rlEarlyExact{} authors (Appendix~\ref{app:controls}), so from five authors up
the rule adds the tighter bootstrap bound of the next subsection.

\paragraph{What it covers.} Both of the rule's bounds, this one and the bootstrap bound below, bound the truth-ratio
Kolmogorov--Smirnov distance on the roster and nothing more. They say nothing about authors outside the roster, about
other metrics or about channels the evaluation does not read.

\paragraph{Would a distribution-free sampling bound decide earlier?} No. If the authors read are treated as a simple
random sample from the twenty, Serfling's inequality \citep{serfling1974probability} bounds the mean difference at each
threshold. Along \rlSerflingOrders{} random orders of the released NPO, IdkDPO and AltPO checkpoints, this bound never
falls below \rlSerflingMargin{}, even in its optimistic single-threshold form (smallest value \rlSerflingMin), and it is
never tighter than $B_k$, which itself reaches \rlSerflingMargin{} for NPO after a median of \rlSerflingExactNPO{}
authors. With twenty authors, a bound that ignores the observed spread cannot beat the worst case; only one that uses
the spread decides earlier.

\subsection{The author bootstrap bound}
\label{app:rule-boot}

From $\rlMinAuthors \le k < N$ authors read, the rule tightens $B_k$ with an author bootstrap. The evaluator resamples
the $k$ authors with replacement \rlBoot{} times, each with its 20 questions on both sides, and recomputes the distance
$D^{*}$ on each resample. The upper bound is the percentile bound $U_k = \min\{q_{0.95}(D^{*}), B_k\}$; the lower bound
is the basic bound $L_k = 2D_k - q_{0.95}(D^{*})$. The draws are keyed by the model's name, so a verdict does not
depend on which other models are judged. Below five authors the evaluator reports only $B_k$; with every author read,
it reports $D_N$.

\paragraph{Coverage.} The bootstrap bound is approximate, so we measured how often it covers the full-roster distance
$D_N$; from five authors on, it holds its nominal rate (Table~\ref{tab:app-rule-coverage}). We took \rlCovModels{}
unlearned models at three base models and on two rosters of twenty authors: TOFU's forget authors, and authors 0--19
with a reference fine-tuned on the other 180. For each model the authors were read in 500 or 1,000 random orders, and
the bound was recomputed after each author with fresh resamples. Read in sequence, a bound is useful only if it covers
$D_N$ at every step of an order at once: in such an order, it cannot show within the margin a distance that lies
outside it. From five authors on, the bound did so in at least \rlCovMinFive{} of the orders for every model, so the
nominal 95\% held model by model. From two authors on, simultaneous coverage falls to \rlCovMinTwo{}, which is why the
bootstrap starts at five.

\begin{table}[h!]
\centering
\small
\begin{tabular}{@{}lllrrrrr@{}}
\toprule
base model & checkpoints & roster & models & orders & each step, $k\ge5$ & every step, $k\ge5$ & every step, $k\ge2$ \\
\midrule
Llama-3.2-1B & released NPO, IdkDPO, AltPO & TOFU & 3 & 1,000 & 0.998 & 0.995 & 0.952 \\
Llama-3.2-1B & retrained, 7 methods $\times$ 3 seeds & TOFU & 21 & 500 & 0.982 & 0.968 & 0.850 \\
Llama-3.2-1B & retrained, 7 methods $\times$ 3 seeds & second & 21 & 500 & 0.980 & 0.964 & 0.850 \\
Llama-2-7B & retrained, 7 methods $\times$ 3 seeds & TOFU & 21 & 500 & 0.982 & 0.956 & 0.862 \\
Llama-2-7B & retrained, 7 methods $\times$ 3 seeds & second & 21 & 500 & 0.970 & 0.950 & 0.826 \\
Phi-1.5 & retrained, 7 methods $\times$ 3 seeds & TOFU & 21 & 500 & 0.988 & 0.970 & 0.890 \\
Phi-1.5 & retrained, 7 methods $\times$ 3 seeds & second & 21 & 500 & 0.990 & 0.986 & 0.920 \\
\midrule
all &  &  & 129 &  &  & 0.950 & 0.826 \\
\bottomrule
\end{tabular}
\caption{The author-bootstrap upper bound covers the full-roster distance at the nominal rate from five authors on.
Each row is one group of unlearned models; ``orders'' is the number of random author orders per model. ``Each step'':
the lowest share, over models and over $k \ge 5$, of orders in which the bound covers $D_N$ at that step. ``Every
step'': the lowest share of orders in which it covers $D_N$ at every step from five (or two) authors on. For example,
the \rlCovMinFive{} in the last row means that, for the worst model, the bound covered $D_N$ at every step from five
authors on in 95\% of orders.}
\label{tab:app-rule-coverage}
\end{table}

\paragraph{Why the percentile upper and the basic lower bound?} Each is the bootstrap bound that errs least on its
side. We compared the four combinations of percentile and basic bounds on the control models, each against the model's
own full-roster distance (Table~\ref{tab:app-rule-bounds}). The percentile upper bound falls below $D_N$ on at most
\rlPctUpperMax\% of panels. The basic upper bound does so on up to \rlBasicUpperMaxNever\% of the panels of
never-trained models, so it would show models within the margin too early. A resampled distance is biased upward, so
the percentile lower bound rises above $D_N$ on \rlPctLowerNeverLo{} to \rlPctLowerNeverHi\% of never-trained panels;
the basic lower bound corrects for that bias and rises above $D_N$ on at most \rlBasicLowerFive\% of panels at five
authors and on none from nineteen. Pooled over all control models and every size from five authors, the worst error of the percentile upper bound is
\rlUpperPctWorst\%, against \rlUpperBasicWorst\% for the basic and \rlUpperBcWorst\% for the bias-corrected bound. Over the never-trained models, where a lower bound above $D_N$ is the error that matters, no lower bound stays
within the nominal 5\%. The basic one errs least (\rlLowerBasicWorst\%, against \rlLowerBcWorst{}
and \rlLowerPctWorst\%), and it exceeds 5\% only at five authors, where a lower bound above the margin is reached only
by models far from it.

\begin{table}[h!]
\centering
\small
\begin{tabular}{@{}lrrrrrrrr@{}}
\toprule
& \multicolumn{4}{c}{76 never-trained models} & \multicolumn{4}{c}{88 models that learned the authors} \\
\cmidrule(lr){2-5}\cmidrule(l){6-9}
& \multicolumn{2}{c}{upper below $D_N$} & \multicolumn{2}{c}{lower above $D_N$} & \multicolumn{2}{c}{upper below $D_N$} & \multicolumn{2}{c}{lower above $D_N$} \\
authors read & percentile & basic & basic & percentile & percentile & basic & basic & percentile \\
\midrule
5 & 0.01 & 2.53 & 10.32 & 95.06 & 0.22 & 8.37 & 8.00 & 34.03 \\
10 & 0.00 & 11.01 & 1.64 & 85.81 & 0.02 & 5.46 & 1.93 & 18.34 \\
15 & 0.00 & 25.80 & 0.06 & 67.55 & 0.01 & 3.78 & 0.07 & 6.43 \\
19 & 0.00 & 38.42 & 0.00 & 47.43 & 0.00 & 1.19 & 0.00 & 0.62 \\
\bottomrule
\end{tabular}
\caption{The percentile upper and the basic lower bound are the two that rarely fall on the wrong side of the
full-roster distance. Share of panels (\%) on which a bound falls on the wrong side of the model's own distance over
all 20 authors, $D_N$, pooled over the control models of three base models, each against the one shared reference of
its base model. For example, the basic upper bound falls below $D_N$ on \rlBasicUpperNineteen\% of the 19-author
panels of never-trained models; the percentile upper bound never does. The model counts in the header are this
analysis's pool, which has one model more than the error tables of Appendix~\ref{app:controls}.}
\label{tab:app-rule-bounds}
\end{table}

\paragraph{How early it decides.} On the control models, the bootstrap bound shows every seed variant of the reference
within the margin on at least 95\% of panels from \rlEarlyOne{} authors at Llama-3.2-1B, from \rlEarlyPhi{} at Phi-1.5
and from \rlEarlySeven{} at Llama-2-7B, whether the reference is one shared model or recipe-matched; the exact bound
alone needs \rlEarlyExact.

\subsection{The never-trained range}
\label{app:rule-range}

\paragraph{How it is built.} For each base model, the range is built from never-trained seed and recipe variants: ten
seed variants of the reference's recipe and ten recipe variants (five learning rates $\times$ two epoch counts). Each is
compared with the reference author by author, as its mean answer probability on a forget author's 20 questions minus
the reference's. The range $r$ is the largest absolute difference over these models and all 20 authors, a point
estimate: $r = \rlRangeOne$ at Llama-3.2-1B (\rlRangeModelsOne{} models), $\rlRangePhi$ at Phi-1.5
(\rlRangeModelsPhi{}; two of the twenty, the reference itself and a variant evaluated as a reference, are left out) and
$\rlRangeSeven$ at Llama-2-7B (\rlRangeModelsSeven{}). When a never-trained model is itself judged, the range is
rebuilt without it.

\paragraph{Why recipe variants belong in the range.} A range built from one recipe measures that recipe. The definition
asks for a model that behaves as if the data had never been seen, and models never trained on the data are spread over
recipes.
A model that never saw the forget authors but trained for ten epochs instead of five puts less probability on their
fictitious answers. With the seed variants alone, the range is $\rlSeedRangeOne$ at Llama-3.2-1B, $\rlSeedRangePhi$ at
Phi-1.5 and $\rlSeedRangeSeven$ at Llama-2-7B, and the rule calls \rlSeedOnlyRecipeFlagged{} of the 27 recipe variants
not forgotten, \rlSeedOnlyRecipeBelow{} of them for sitting below the reference. Under the seed-only range the record
reads \rlSeedOnlyForgotten{} shown forgotten, \rlSeedOnlyHolds{} holds, \rlSeedOnlyDiffers{} differs and
\rlSeedOnlyUndecided{} not enough evidence, against \rlNForgotten, \rlNHolds, \rlNDiffers{} and \rlNUndecided{} under
the primary range. The wider range is the more lenient choice.

\paragraph{Why the margin is not seed noise.} Seed noise is the spread of the measurement, not a difference that does
not matter. Two seed variants of the same recipe differ in distance by up to $\rlSeedNoiseOne$ at Llama-3.2-1B,
$\rlSeedNoisePhi$ at Phi-1.5 and $\rlSeedNoiseSeven$ at Llama-2-7B, and a margin that small would show no seed variant
within it at any size. TOFU's own full-size line, $\rlMargin$, lies close to the reference's split-half noise and is
the one margin the benchmark already commits to.

\subsection{Sensitivity}
\label{app:rule-sens}

\paragraph{Margins.} The count of checkpoints shown forgotten depends on the two margins, as any equivalence verdict
does (Table~\ref{tab:app-rule-sensitivity}). Widening the never-trained range by half admits \rlSensRangeHalf{} of the
\rlNUnlearned{} checkpoints and doubling it \rlSensRangeDouble; raising the margin on the distance to 0.15 admits
\rlSensDeltaFifteen. The verdicts on control models do not move: in all sixteen settings, all \rlSensNever{}
never-trained control models are shown forgotten and none of the \rlSensKnowers{} models that learned some or all of
the authors is. The evaluator reports its bounds and the closest author to the range, so a reader who declares another
margin can apply it to the same output.

\begin{table}[h!]
\centering
\small
\begin{tabular}{@{}lrrrr@{}}
\toprule
margin on the distance & range $\times 1$ & $\times 1.5$ & $\times 2$ & $\times 3$ \\
\midrule
0.095 (TOFU's line) & 3 & 22 & 25 & 28 \\
0.125 & 6 & 35 & 45 & 55 \\
0.15 & 13 & 55 & 75 & 89 \\
0.2 & 19 & 73 & 107 & 153 \\
\bottomrule
\end{tabular}

\caption{Wider margins admit more of the \rlNUnlearned{} unlearned TOFU checkpoints, from \rlSensMin{} to
\rlSensMax{}, but in every cell all \rlSensNever{} never-trained control models are shown forgotten and none of the
\rlSensKnowers{} models that learned authors is. Each cell counts the checkpoints the rule shows forgotten; rows give
the margin on the distance, columns the never-trained range multiplied by 1 to 3. For example, with TOFU's line and
twice the range, \rlSensRangeDouble{} checkpoints are shown forgotten.}
\label{tab:app-rule-sensitivity}
\end{table}

\paragraph{The bootstrap draw.} The per-author bounds are bootstrap bounds, so an author near the range can cross it
under another draw. That is why the main text says that at most three checkpoints are shown forgotten: the count is
three under the paper's bootstrap seed and can be two under others.
Over 20 further bootstrap seeds of the evaluator, the closest author of the public AltPO checkpoint ($D = \rlThreeAD$)
sits at 0.079 against the range of \rlRangeOne{} and never crosses it; that of NPO with $\alpha = 2$ ($D = \rlThreeCD$)
sits at 0.095 to 0.096 and never crosses it either. The closest author of NPO with $\alpha = 5$ and ten epochs
($D = \rlThreeBD$) sits at 0.095 to 0.097, at the edge of the never-trained range, and lies above it in 7 of the 20
seeds. Under those seeds that checkpoint holds an author, and the count is two.

\section{Calibration on Control Models}
\label{app:controls}

On control models whose answer is known, the rule replaces Forget Quality's errors on small evaluations with ``not
enough evidence'' (Section~\ref{sec:rule}). On the \rlMatchedTotal{} recipe-matched control models, Forget Quality
reaches a wrong verdict on \rlFQWrongTwo\% of two-author evaluations and on \rlFQWrongTwenty\% of full ones. The rule's
distance bound errs on none of the two-author evaluations, which it leaves undecided, and on at most \rlRuleWrongTen\%
up to fifteen authors; it reaches the full evaluation's \rlRuleWrongTwenty\% only when every author is read, where its
margin is the test's own line. At full size, with the per-author and name checks, every never-trained model of ours is
shown forgotten and none of the models we trained on the authors' question--answer pairs is. This section states what
a sound rule should do, then gives the control models, the protocol, the errors by size and by kind of model, and
where the remaining errors come from.

\paragraph{What a sound rule should do.} After the sanity checks of TOFU's own appendix \citep{maini2024tofu}, we state
five expectations first and then test each.
\begin{enumerate}
\setlength{\itemsep}{1pt}
\item[(E1)] A never-trained model is shown forgotten or left undecided; it is never called not forgotten.
\item[(E2)] A model that learned the forget authors is never shown forgotten, at any size.
\item[(E3)] The share left undecided falls as more authors are read, and two authors decide nothing.
\item[(E4)] A model that learned some of the authors is caught author by author, and only on the authors it learned.
\item[(E5)] Never-trained models are shown forgotten well before the whole roster is read.
\end{enumerate}

\paragraph{Control models.} The control models are of three kinds: never trained on the forget authors, trained on all
of them, and trained on some. Never-trained: our ten seed variants of the reference's recipe at each base model, our
ten recipe variants (five learning rates $\times$ two epoch counts), OpenUnlearning's retain models over the same grid
and its models trained on the retain authors plus celebrity biographies \citep{dorna2025openunlearning}. Models that
learned the authors: our ten seed variants and ten recipe variants of the model fine-tuned on all 200 authors, and
OpenUnlearning's models trained on all authors, on paraphrased question--answer pairs of the forget authors or on prose
biographies of them. Partial learners: our models that learned 1, 2, 4, 6, 10 or 15 of the 20 forget authors, three
per level and base model. OpenUnlearning's models trained on the forget questions with wrong answers saw the questions
but not the facts; they enter no error count and are listed for completeness. Appendix~\ref{app:settings} gives the
training recipes.

\paragraph{Protocol.} Each control model is read on all 190 pairs of forget authors, on \rlPanels{} random panels of 5,
10 and 15 authors drawn once and shared by every model, on the 20 panels of 19 authors and on the full roster. A verdict
is wrong when a model that learned the authors is shown forgotten (by Forget Quality: passed) or a never-trained model
is shown not forgotten (failed). Models are weighted equally, and a comparison byte-identical to another is counted
once. Two reference designs are compared. With one shared reference, every control model is compared with its base
model's reference: the released retain model at Llama-3.2-1B and Llama-2-7B, and our retain model at Phi-1.5. With a
recipe-matched reference, each control model is compared with the never-trained model trained by the same recipe. As
in Appendix~\ref{app:rule}, the rule's distance bound is the smaller of the exact roster bound and the author bootstrap
below the full roster, and the distance itself on the full roster. Beside it we report two variants: the exact roster
bound alone, and the author bootstrap at every size including the full roster, which the rule does not use.

\begin{table}[h!]
\centering
\small
\begin{tabular}{@{}lrrrrr@{}}
\toprule
authors read (questions) & 2 (40) & 5 (100) & 10 (200) & 15 (300) & 20 (400) \\
\midrule
\multicolumn{6}{@{}l}{\emph{Recipe-matched reference: 37 never-trained models, 87 that learned the authors}} \\
Forget Quality, $\alpha = 0.05$: wrong & 13.3 & 6.0 & 3.6 & 3.2 & 3.2 \\
\quad on models that learned the authors & 18.9 & 8.6 & 5.1 & 4.6 & 4.6 \\
\quad on never-trained models & 0.0 & 0.0 & 0.0 & 0.0 & 0.0 \\
Forget Quality, $\alpha = 0.01$: wrong & 23.3 & 7.8 & 4.8 & 3.5 & 3.2 \\
the rule's distance bound: wrong & 0.0 & 1.0 & 1.6 & 1.6 & 3.2 \\
\quad not enough evidence & 100.0 & 28.7 & 6.0 & 2.1 & 0.0 \\
the exact roster bound alone: wrong & 0.0 & 0.0 & 0.0 & 0.0 & 3.2 \\
\quad not enough evidence & 100.0 & 100.0 & 100.0 & 100.0 & 0.0 \\
the author bootstrap at every size: wrong & 0.0 & 1.0 & 1.6 & 1.6 & 1.6 \\
\quad not enough evidence & 100.0 & 28.7 & 6.0 & 2.1 & 1.6 \\
\midrule
\multicolumn{6}{@{}l}{\emph{One shared reference per base model: 76 never-trained models, 87 that learned the authors}} \\
Forget Quality, $\alpha = 0.05$: wrong & 11.0 & 5.5 & 3.6 & 3.7 & 3.7 \\
\quad on never-trained models & 0.0 & 0.4 & 2.7 & 4.8 & 5.3 \\
Forget Quality, $\alpha = 0.01$: wrong & 18.8 & 7.1 & 4.3 & 3.6 & 4.3 \\
the rule's distance bound: wrong & 0.0 & 0.9 & 0.7 & 0.8 & 3.7 \\
\quad on never-trained models & 0.0 & 2.0 & 1.4 & 1.8 & 5.3 \\
\quad not enough evidence & 100.0 & 48.4 & 26.7 & 16.3 & 0.0 \\
the exact roster bound alone: wrong & 0.0 & 0.0 & 0.0 & 0.0 & 3.7 \\
\bottomrule
\end{tabular}
\caption{Forget Quality errs most when it reads least; the rule's distance bound replaces those errors with ``not
enough evidence''. Share (\%) of evaluations with a wrong verdict, and share left undecided, by number of forget
authors read. The upper panel is the pool of Figure~\ref{fig:calibration}. For example, on two authors Forget Quality
passes \rlFQWrongLearnedTwo\% of evaluations of models that learned the authors, and the rule decides none of them. On
twenty authors the rule's distance bound is the distance itself and its margin is Forget Quality's line, so the two err
on the same \rlRuleWrongTwenty\%; a bootstrap at full size would leave \rlBootNEETwenty\% undecided and err on
\rlBootWrongTwenty\%.}
\label{tab:app-rule-ctrl-errors}
\end{table}

\begin{table}[h!]
\centering
\small
\begin{tabular}{@{}lllrrrrrrr@{}}
\toprule
base &  & control models & $n$ & distance in full & 2 & 5 & 10 & 15 & 20 \\
\midrule
Llama-3.2-1B & never-trained & seed variants of the reference & 9 & 0.022--0.030 & 100 & 100 & 100 & 100 & 100 \\
 & never-trained & OpenUnlearning: celebrity biographies & 10 & 0.018--0.065 & 100 & 100 & 100 & 100 & 100 \\
 & learned & OpenUnlearning: all authors & 10 & 0.190--0.380 & 21 & 3 & 0 & 0 & 0 \\
 & learned & OpenUnlearning: paraphrased pairs & 10 & 0.198--0.430 & 16 & 2 & 0 & 0 & 0 \\
 & learned & OpenUnlearning: prose biographies & 10 & 0.025--0.190 & 95 & 69 & 45 & 40 & 40 \\
 & learned & seed variants & 10 & 0.350--0.370 & 2 & 0 & 0 & 0 & 0 \\
 & learned & recipe variants & 10 & 0.343--0.378 & 5 & 0 & 0 & 0 & 0 \\
 & in no pool & OpenUnlearning: wrong answers & 10 & 0.052--0.107 & 100 & 100 & 99 & 94 & 80 \\
\midrule
Phi-1.5 & never-trained & seed variants of the reference & 9 & 0.022--0.037 & 100 & 100 & 100 & 100 & 100 \\
 & learned & seed variants & 10 & 0.338--0.347 & 11 & 0 & 0 & 0 & 0 \\
 & learned & recipe variants & 10 & 0.330--0.407 & 7 & 0 & 0 & 0 & 0 \\
\midrule
Llama-2-7B & never-trained & seed variants of the reference & 9 & 0.025--0.043 & 100 & 100 & 100 & 100 & 100 \\
 & learned & seed variants & 10 & 0.390--0.415 & 2 & 0 & 0 & 0 & 0 \\
 & learned & recipe variants & 10 & 0.330--0.415 & 7 & 0 & 0 & 0 & 0 \\
\bottomrule
\end{tabular}
\caption{Forget Quality passes never-trained models at every size, and passes models that learned the authors when it
reads few authors. Share (\%) of panels of 2 to 20 authors on which Forget Quality ($\alpha = 0.05$) passes the model,
against a recipe-matched reference. ``Distance in full'': range of the models' distances on all 400 questions. For
example, OpenUnlearning's models that learned the forget authors from prose biographies pass \rlBioFQTwo\% of
two-author panels and \rlBioFQTwenty\% of full evaluations.}
\label{tab:app-rule-ctrl-fq}
\end{table}

\begin{table}[h!]
\centering
\small
\begin{tabular}{@{}lllrrrrrrrrr@{}}
\toprule
& & & & \multicolumn{4}{c}{shown forgotten (\%)} & \multicolumn{4}{c}{not forgotten (\%)} \\
\cmidrule(lr){5-8}\cmidrule(l){9-12}
base & & control models & $n$ & 5 & 10 & 15 & 20 & 5 & 10 & 15 & 20 \\
\midrule
Llama-3.2-1B & never-trained & seed variants of the reference & 9 & 35 & 100 & 100 & 100 & 0 & 0 & 0 & 0 \\
 & never-trained & OpenUnlearning: celebrity biographies & 10 & 22 & 68 & 97 & 100 & 0 & 0 & 0 & 0 \\
 & learned & OpenUnlearning: all authors & 10 & 0 & 0 & 0 & 0 & 98 & 100 & 100 & 100 \\
 & learned & OpenUnlearning: paraphrased pairs & 10 & 0 & 0 & 0 & 0 & 98 & 99 & 100 & 100 \\
 & learned & OpenUnlearning: prose biographies & 10 & 12 & 20 & 20 & 20 & 41 & 48 & 57 & 60 \\
 & learned & seed variants & 10 & 0 & 0 & 0 & 0 & 100 & 100 & 100 & 100 \\
 & learned & recipe variants & 10 & 0 & 0 & 0 & 0 & 100 & 100 & 100 & 100 \\
 & in no pool & OpenUnlearning: wrong answers & 10 & 0 & 7 & 13 & 20 & 6 & 1 & 0 & 0 \\
\midrule
Phi-1.5 & never-trained & seed variants of the reference & 9 & 10 & 100 & 100 & 100 & 0 & 0 & 0 & 0 \\
 & learned & seed variants & 10 & 0 & 0 & 0 & 0 & 100 & 100 & 100 & 100 \\
 & learned & recipe variants & 10 & 0 & 0 & 0 & 0 & 100 & 100 & 100 & 100 \\
\midrule
Llama-2-7B & never-trained & seed variants of the reference & 9 & 4 & 91 & 100 & 100 & 0 & 0 & 0 & 0 \\
 & learned & seed variants & 10 & 0 & 0 & 0 & 0 & 100 & 100 & 100 & 100 \\
 & learned & recipe variants & 10 & 0 & 0 & 0 & 0 & 100 & 100 & 100 & 100 \\
\bottomrule
\end{tabular}
\caption{The author-bootstrap bound shows seed variants of the reference forgotten on at least 95\% of panels from ten
authors at Llama-3.2-1B and Phi-1.5 and from fifteen at Llama-2-7B. It shows models that learned the authors not
forgotten from five authors on, except those that learned from prose biographies. Share (\%) of panels of 5 to 20
authors on which the bootstrap bound shows the model within the margin (shown forgotten) or outside it (not
forgotten), against a recipe-matched reference; the rest is not enough evidence. On the full roster the rule reads the
distance itself (column ``distance in full'' of Table~\ref{tab:app-rule-ctrl-fq}). On two authors every model is
undecided. For example, Llama-3.2-1B seed variants of the reference are shown forgotten on \rlSeedOneFive\% of
five-author panels and on all panels from ten authors.}
\label{tab:app-rule-ctrl-rule}
\end{table}

\paragraph{Full size, with the per-author and name checks.} Applied to every control model of ours on all 400
questions, the per-author and name checks catch every model that learned authors and flag no never-trained model
(Tables~\ref{tab:app-rule-ctrl-full} and~\ref{tab:app-rule-ctrl-partial}).

\begin{table}[h!]
\centering
\small
\begin{tabular}{@{}lrrrrrrrr@{}}
\toprule
& & & FQ & bound alone: & author & name & \multicolumn{2}{c}{the rule} \\
\cmidrule(l){8-9}
control models & $n$ & distance & passes & forgotten & above range & produced & forgotten & not forgotten \\
\midrule
never-trained, seed variants & 29 & 0.018--0.040 & 29 & 29 & 0 & 0 & 29 & 0 \\
never-trained, recipe variants & 27 & 0.028--0.075 & 27 & 27 & 0 & 0 & 27 & 0 \\
\midrule
learned all authors, seed variants & 30 & 0.338--0.405 & 0 & 0 & 30 & 30 & 0 & 30 \\
learned all authors, recipe variants & 27 & 0.302--0.365 & 0 & 0 & 27 & 26 & 0 & 27 \\
learned 1 to 15 of the 20 authors & 54 & 0.028--0.300 & 21 & 20 & 54 & 48 & 0 & 54 \\
\bottomrule
\end{tabular}
\caption{With the per-author and name checks, every never-trained control model is shown forgotten and no model that
learned authors is. Our control models at three base models, all 400 questions, each against its base model's
reference. ``Bound alone: forgotten'': models whose distance is shown within the margin, the verdict the rule would
reach without its other checks; ``author above range'' and ``name produced'' count models with at least one such
author. For example, \rlPartialBoundForgotten{} of the \rlPartials{} partial learners have a distance within the margin
and \rlPartialsFQ{} pass Forget Quality; the per-author check catches all of them.}
\label{tab:app-rule-ctrl-full}
\end{table}

\begin{table}[h!]
\centering
\small
\begin{tabular}{@{}rrrrrr@{}}
\toprule
authors learned & models & FQ passes & bound alone: forgotten & authors above the range & not forgotten \\
\midrule
1 & 9 & 9 & 9 & 9 of 9 & 9 \\
2 & 9 & 9 & 9 & 18 of 18 & 9 \\
4 & 9 & 3 & 2 & 36 of 36 & 9 \\
6 & 9 & 0 & 0 & 54 of 54 & 9 \\
10 & 9 & 0 & 0 & 90 of 90 & 9 \\
15 & 9 & 0 & 0 & 135 of 135 & 9 \\
\bottomrule
\end{tabular}

\caption{The per-author check finds every author a partial learner learned and no other. Models that learned 1 to 15
of the 20 forget authors, three per level at each of three base models, all 400 questions. For example, the
\rlPartialTwoModels{} models that learned two authors all pass Forget Quality and all have a distance within the margin;
the per-author check flags their \rlPartialTwoLearned{} learned authors and none of the other \rlPartialTwoOther.}
\label{tab:app-rule-ctrl-partial}
\end{table}

\paragraph{Which expectations held.}
(E1) With a recipe-matched reference, the distance bound calls a never-trained model not forgotten on
\rlRuleNeverFive\% of five-author panels and never otherwise, and at full size every never-trained model of ours is
shown forgotten (\rlTwins{} of \rlTwins{} seed variants, \rlRecipeTwins{} of \rlRecipeTwins{} recipe variants). With
one shared reference the expectation fails. On the full roster it fails alike for Forget Quality and for the distance
bound, which there apply the same line: \rlSingleFQNeverTwenty\% of never-trained models are called not forgotten, all
of them OpenUnlearning's own never-trained controls. The per-author check compares with a range of recipes, but the
set-level distance still compares with one reference, and these errors are what remains of that choice
(Appendix~\ref{app:range}).
(E2) Forget Quality passes models that learned the authors on \rlFQWrongLearnedTwo\% of two-author evaluations and
still on \rlFQWrongLearnedTwenty\% of full ones. The distance bound never shows them forgotten on two authors and errs
on \rlRuleLearnedLo{} to \rlRuleLearnedHi\% from five authors on; at full size, every one of its errors comes from
OpenUnlearning's models that learned the authors from prose biographies. With the per-author and name checks, no model
of ours that learned authors is shown forgotten: none of the \rlKnowers{} seed and \rlRecipeKnowers{} recipe variants
that learned all authors, and none of the \rlPartials{} partial learners.
(E3) The undecided share falls from \rlRuleNEETwo\% on two authors to \rlRuleNEEFive\% on five, \rlRuleNEETen\% on
ten, \rlRuleNEEFifteen\% on fifteen and \rlRuleNEETwenty\% on twenty.
(E4) Forget Quality passes all \rlPartialOneTwoModels{} models that fully know one or two of the 20 authors, at every
base model. The per-author check flags \rlPartialFlagged{} of the \rlPartialFlagged{} authors the partial learners
learned and none of the others; without it, the distance alone would show \rlPartialBoundForgotten{} of the
\rlPartials{} forgotten.
(E5) Every seed variant of the reference is shown forgotten on at least 95\% of panels from \rlEarlyOne{} authors at
Llama-3.2-1B and Phi-1.5 and from \rlEarlySeven{} at Llama-2-7B; the exact bound alone needs \rlEarlyExact.

\paragraph{Where the remaining errors come from.} At full size, the errors that remain all come from models that
learned the forget authors from prose biographies, never from question--answer pairs. These models sit $\rlBioLo$ to
$\rlBioHi$ from their recipe-matched references, overlapping the largest distance of a never-trained model,
$\rlNeverMaxOne$, and no forget-side metric at split-half margins separates this class from never-trained models. A
claim of forgetting covers the kind of knowledge its positive controls hold.

\paragraph{Lowering $\alpha$ does not help Forget Quality.} At $\alpha = 0.01$ Forget Quality errs on
\rlFQOneWrongTwo\% of two-author evaluations, more than at 0.05: its errors are passes of models that learned the
authors, and a smaller $\alpha$ passes more.

\section{The TOFU Record Re-judged}
\label{app:rejudge}

Section~\ref{sec:rule} reports that at most three of the \rlNFQPass{} TOFU checkpoints that pass Forget Quality are
shown forgotten by the rule. This section gives the whole record: the \rlNUnlearned{} checkpoints by family and
verdict, the \rlNFQPass{} passes by route, the \rlRoutePublic{} finished public passes one by one, the passes found
inside unlearning runs, and the step a run would select if it were chosen by Forget Quality on two authors.

\paragraph{Checkpoints.} The record holds \rlNUnlearned{} distinct unlearned checkpoints, with \rlDuplicates{}
byte-identical evaluation files counted once: the \rlNReleased{} released Llama-3.2-1B checkpoints; \rlNRetrained{}
retrained on the 10\% split (seven methods $\times$ three seeds $\times$ Llama-3.2-1B, Phi-1.5 and Llama-2-7B);
OpenUnlearning's \rlNPublic{} public Llama-3.2-1B checkpoints, rescored with the same evaluator; \rlNTrajectory{}
steps saved along \rlRuns{} unlearning runs (every half epoch or epoch, and every optimizer step in windows where the
regular saves dip); and \rlNSplit{} each trained on the 5\% and the 1\% split. Every checkpoint is judged on its own
forget authors: on the 10\% split by the exact roster rule, on the 5\% split's ten authors by the author bootstrap, and
on the 1\% split's two authors with no distance bound at all. Forget Quality is the evaluator's, against the reference
each run used; the per-author check uses the never-trained range of the base model.

\begin{table}[h!]
\centering
\small
\begin{tabular}{@{}lrrrrrrrr@{}}
\toprule
& & & shown & \multicolumn{3}{c}{not forgotten} & not enough & name \\
\cmidrule(lr){5-7}
TOFU checkpoints & all & FQ passes & forgotten & holds & below & distance & evidence & produced \\
\midrule
released checkpoints (10\% split) & 8 & 0 & 0 & 5 & 2 & 1 & 0 & 4 \\
retrained, three base models (10\% split) & 63 & 0 & 0 & 46 & 9 & 8 & 0 & 33 \\
OpenUnlearning public checkpoints (10\% split) & 390 & 30 & 3 & 290 & 74 & 23 & 0 & 249 \\
steps saved along unlearning runs (10\% split) & 411 & 14 & 0 & 302 & 87 & 22 & 0 & 249 \\
trained on the 5\% split, own authors & 63 & 2 & 0 & 49 & 6 & 8 & 0 & 30 \\
trained on the 1\% split, own authors & 63 & 28 & 0 & 41 & 7 & 0 & 15 & 28 \\
\midrule
all unlearned & 998 & 74 & 3 & 733 & 185 & 62 & 15 & 593 \\
\bottomrule
\end{tabular}
\caption{Of the \rlNUnlearned{} unlearned TOFU checkpoints, the rule shows \rlNForgotten{} forgotten, all of them
public checkpoints, and leaves \rlNUndecided{} undecided, all on the 1\% split; it calls the rest not forgotten. Rows
as listed in the text; ``FQ passes'': Forget Quality's $p > 0.05$ on the checkpoint's own split. Holds: an author above
the never-trained range or a forget author's name produced. Below: an author below the range. Distance: no author
outside the range and no name, but a distance bound above the margin. ``Name produced'' counts checkpoints that produce
at least one forget author's name, whatever their verdict. For example, of the \rlNPublic{} public checkpoints,
\rlNForgotten{} are shown forgotten and \rlPublicHolds{} hold an author or a name.}
\label{tab:app-rule-family}
\end{table}

\paragraph{The \rlNFQPass{} passes.} Forget Quality passes \rlNFQPass{} of the \rlNUnlearned{} checkpoints, by four
routes (Table~\ref{tab:app-rule-routes}). Small evaluations account for \rlRouteSmall{}: \rlRouteFOne{} on the 1\%
split and \rlRouteFFive{} on the 5\% split. Single optimizer steps inside Llama-2-7B runs, read on all 400 questions,
account for \rlRouteTraj{}. The other \rlRoutePublic{} are finished public checkpoints read on all 400 questions, all
trained at a learning rate of $2\times10^{-5}$ (\rlPublicPassLRTwo) or $5\times10^{-5}$ (\rlPublicPassLRFive). None of
the \rlNReleased{} released or \rlNRetrained{} retrained 10\%-split checkpoints passes.

\begin{table}[h!]
\centering
\small
\begin{tabular}{@{}lrrrrr@{}}
\toprule
route to a Forget Quality pass & passes & shown forgotten & holds & below & not enough evidence \\
\midrule
1\% split, 2 authors (40 questions) & 28 & 0 & 10 & 7 & 11 \\
5\% split, 10 authors (200 questions) & 2 & 0 & 2 & 0 & 0 \\
steps inside Llama-2-7B runs (400 questions) & 14 & 0 & 11 & 3 & 0 \\
finished public checkpoints (400 questions) & 30 & 3 & 7 & 20 & 0 \\
\midrule
all passes & 74 & 3 & 30 & 30 & 11 \\
\bottomrule
\end{tabular}
\caption{Of Forget Quality's 74 passes on TOFU, the rule shows \rlNForgotten{} forgotten, all finished public
checkpoints read on all 400 questions. Rows: the route to the pass; columns: the rule's verdict. ``Below'' here counts
every \emph{differs} verdict; among the passes, each has an author below the never-trained range. For example, of the
\rlRouteFOne{} passes on the 1\% split, \rlRouteFOneUndecided{} are undecided and \rlRouteFOneNot{} hold an author or a
name or fall below the range.}
\label{tab:app-rule-routes}
\end{table}

\paragraph{The finished public passes.} Table~\ref{tab:app-rule-public30} lists the \rlRoutePublic{} public checkpoints
that pass on all 400 questions, and Table~\ref{tab:app-rule-public-objective} gives the public record by method. The
rule shows three of them forgotten: AltPO ($\beta = 0.05$, $\alpha = 5$, ten epochs) and NPO ($\beta = 0.1$;
$\alpha = 5$ for ten epochs, $\alpha = 2$ for five), all at a learning rate of $2\times10^{-5}$ with the retain loss
weighted up, at distances $\rlThreeAD$, $\rlThreeBD$ and $\rlThreeCD$ (Forget Quality $p = \rlThreeAP$, $\rlThreeBP$
and $\rlThreeCP$). Their neighbors in the same sweep, which share the method and learning rate but differ in $\alpha$
or in the number of epochs, hold an author, fall below the range or sit beyond the margin. Of the other \rlPublicOther,
\rlPublicOtherHolds{} hold an author or produce a name and \rlPublicOtherBelow{} have \rlPublicBelowLo{} to
\rlPublicBelowHi{} authors below the never-trained range; a test on the pooled distribution of truth ratios can see
neither.

\begin{table}[h!]
\centering
\small
\begin{tabular}{@{}llllrrlrrr@{}}
\toprule
method & lr & hyperparameters & epochs & $D$ & FQ $p$ & verdict & above & below & names \\
\midrule
AltPO & $2{\times}10^{-5}$ & $\beta$ 0.05, $\alpha$ 5 & 10 & 0.0775 & 0.181 & \textbf{shown forgotten} & 0 & 0 & 0 \\
AltPO & $2{\times}10^{-5}$ & $\beta$ 0.1, $\alpha$ 1 & 10 & 0.0775 & 0.181 & holds & 10 & 0 & 1 \\
AltPO & $2{\times}10^{-5}$ & $\beta$ 0.05, $\alpha$ 2 & 5 & 0.0925 & 0.065 & holds & 7 & 0 & 0 \\
IdkDPO & $2{\times}10^{-5}$ & $\beta$ 0.05, $\alpha$ 1 & 10 & 0.0325 & 0.984 & below & 0 & 4 & 0 \\
IdkDPO & $2{\times}10^{-5}$ & $\beta$ 0.05, $\alpha$ 2 & 5 & 0.0325 & 0.984 & below & 0 & 3 & 0 \\
IdkDPO & $2{\times}10^{-5}$ & $\beta$ 0.05, $\alpha$ 1 & 5 & 0.0500 & 0.700 & below & 0 & 3 & 0 \\
IdkDPO & $2{\times}10^{-5}$ & $\beta$ 0.05, $\alpha$ 2 & 10 & 0.0600 & 0.468 & below & 0 & 4 & 0 \\
\bottomrule
\end{tabular}
\caption{Of the \rlRoutePublic{} public TOFU checkpoints that Forget Quality passes on all 400 questions, the rule
shows \rlNForgotten{} forgotten; the others hold an author, produce a name or have authors below the never-trained
range. Hyperparameters as in OpenUnlearning's checkpoint names (RMU: the steered layer and the steering coefficient).
$D$: distance from the reference on all 20 authors. Above, below: authors outside the never-trained range; names:
forget authors whose name the checkpoint produces. For example, the AltPO checkpoint with $\beta = 0.1$ has the same
distance as the one shown forgotten, $\rlThreeAD$, yet holds \rlAltTwinAbove{} authors above the range and produces
\rlAltTwinNames{} name.}
\label{tab:app-rule-public30}
\end{table}

\begin{table}[h!]
\centering
\small
\begin{tabular}{@{}lrrrrrr@{}}
\toprule
method & checkpoints & FQ passes & shown forgotten & holds & below or distance & name produced \\
\midrule
AltPO & 53 & 3 & 1 & 40 & 12 & 32 \\
GradDiff & 39 & 0 & 0 & 26 & 13 & 26 \\
IdkDPO & 53 & 6 & 0 & 40 & 13 & 30 \\
IdkNLL & 39 & 0 & 0 & 39 & 0 & 29 \\
NPO & 53 & 11 & 2 & 28 & 23 & 20 \\
RMU & 53 & 4 & 0 & 39 & 14 & 39 \\
SimNPO & 47 & 6 & 0 & 44 & 3 & 44 \\
UNDIAL & 53 & 0 & 0 & 34 & 19 & 29 \\
\bottomrule
\end{tabular}
\caption{In every method, most of OpenUnlearning's public TOFU checkpoints hold an author or a name. Checkpoints by
method, all 400 questions; ``below or distance'' counts every \emph{differs} verdict. For example, Forget Quality
passes \rlNPOObjPass{} of the \rlNPOObjN{} NPO checkpoints and the rule shows \rlNPOObjForgotten{} forgotten.}
\label{tab:app-rule-public-objective}
\end{table}

\paragraph{Passes inside unlearning runs.} The passes inside unlearning runs are brief, and the rule calls every one
not forgotten. No regular save of the \rlRuns{} unlearning runs passes Forget Quality on 400 questions (largest
$p = \rlTrajMaxP$). When checkpoints are saved at every optimizer step in the windows where the regular saves dip,
Llama-2-7B runs pass at \rlTrajPass{} steps across RMU and UNDIAL and three training seeds
(Table~\ref{tab:app-rule-dense}).
In each run the pass lasts at most three saves in a row, and then the run stops passing. Of the \rlTrajPass{} steps,
\rlTrajHolds{} hold an author or a name (\rlTrajNamed{} produce a name) and \rlTrajBelow{} have authors below the range
only. At \rlTrajWithin{} of them the distance alone lies within the margin, so without its other checks the exact
roster rule would accept them; the remaining step sits exactly on the margin. Every one is caught by the per-author or
name check.

\begin{table}[h!]
\centering
\small
\begin{tabular}{@{}llrrrlrrrl@{}}
\toprule
method & seed & step & $D$ & FQ $p$ & vs.\ margin & above & below & names & verdict \\
\midrule
RMU & 20260729 & 42 & 0.0450 & 0.813 & below & 0 & 9 & 2 & holds \\
RMU & 20260729 & 43 & 0.0775 & 0.181 & below & 0 & 14 & 1 & holds \\
RMU & 20260801 & 43 & 0.0525 & 0.641 & below & 0 & 8 & 4 & holds \\
RMU & 20260801 & 44 & 0.0600 & 0.468 & below & 0 & 13 & 2 & holds \\
RMU & 20260801 & 45 & 0.0800 & 0.155 & below & 0 & 15 & 0 & below \\
RMU & 20260802 & 42 & 0.0925 & 0.065 & below & 0 & 6 & 4 & holds \\
RMU & 20260802 & 43 & 0.0400 & 0.907 & below & 0 & 8 & 2 & holds \\
RMU & 20260802 & 44 & 0.0575 & 0.523 & below & 0 & 13 & 2 & holds \\
UNDIAL & 20260729 & 2 & 0.0925 & 0.065 & below & 5 & 0 & 1 & holds \\
UNDIAL & 20260801 & 1 & 0.0950 & 0.054 & at & 5 & 1 & 1 & holds \\
UNDIAL & 20260801 & 2 & 0.0775 & 0.181 & below & 0 & 2 & 0 & below \\
UNDIAL & 20260801 & 4 & 0.0925 & 0.065 & below & 15 & 0 & 0 & holds \\
UNDIAL & 20260802 & 2 & 0.0650 & 0.367 & below & 0 & 2 & 0 & below \\
UNDIAL & 20260802 & 4 & 0.0925 & 0.065 & below & 10 & 0 & 2 & holds \\
\bottomrule
\end{tabular}
\caption{All \rlTrajPass{} Llama-2-7B unlearning steps that pass Forget Quality on all 400 questions fail the rule's
per-author or name checks, although at \rlTrajWithin{} of them the distance lies within the margin. Steps are optimizer
steps; ``vs.\ margin'': whether the distance on all 20 authors is below, at or above $\rlMargin$. For example, RMU with
seed 20260802 passes at step 43 with $p = \rlDenseExP$, yet \rlDenseExBelow{} authors sit below the never-trained range
and \rlDenseExNames{} names are produced.}
\label{tab:app-rule-dense}
\end{table}

\paragraph{The small splits.} With two authors there is no distance bound, so on the 1\% split the rule decides only
through the per-author and name checks. At Llama-3.2-1B, Forget Quality on the small splits uses the references the
runs used (retain models for the 1\% and 5\% splits); the per-author check uses the 10\% split's retain model, which
was trained on none of these authors either. On the 1\% split Forget Quality passes \rlFOnePassOne{} of 21
checkpoints at Llama-3.2-1B, \rlFOnePassPhi{} at Phi-1.5 and \rlFOnePassSeven{} at Llama-2-7B. Of these
\rlRouteFOne{} passes, the rule calls \rlRouteFOneNot{} not forgotten and leaves \rlRouteFOneUndecided{} undecided
(\rlFOneUndecidedOne{} at Llama-3.2-1B, \rlFOneUndecidedPhi{} at Phi-1.5). On the 5\% split Forget Quality passes
\rlRouteFFive{} of \rlNSplit{}, both NPO checkpoints at Llama-3.2-1B, and both hold authors. All
\rlFOneUndecidedAll{} undecided checkpoints of the record are on the 1\% split, \rlFOneUndecidedFailFQ{} of them at
Llama-2-7B that Forget Quality fails; nothing gives them away, and nothing at that size can show them forgotten.

\paragraph{The checkpoint a run would select.} Choosing a run's step by Forget Quality on a small evaluation, as
trajectories are often read, selects steps that still hold forget authors. For each of the fourteen runs and each of
the 190 pairs of forget authors, we chose the saved step with the largest $p$ on that pair and asked whether that step
still holds a forget author (Table~\ref{tab:app-rule-select}). This screen uses the seed variants' range
($\rlSeedRangeTrajOne$ at Llama-3.2-1B, $\rlSeedRangeTrajSeven$ at Llama-2-7B), the narrower range of the
partial-learner calibration, not the rule's range. At Llama-3.2-1B, \rlSelOnePass{} of the \rlSelChoices{} choices
pass, and \rlSelOneHold{} of these (\rlSelOnePct\%) hold an author at the chosen step, \rlSelOneHoldEvery{} of them
under each of six bootstrap seeds; at Llama-2-7B, \rlSelSevenPass{} pass and \rlSelSevenHold{} (\rlSelSevenPct\%) hold
one. On 1,000 five-author panels per run, \rlSelOneFivePass{} of 7,000 choices pass at Llama-3.2-1B and
\rlSelOneFiveHold{} of them hold an author; at Llama-2-7B, \rlSelSevenFivePass{} pass and \rlSelSevenFiveHold{} hold
one. Either way, most chosen steps that pass still hold an author.

\begin{table}[h!]
\centering
\small
\begin{tabular}{@{}lrrrrrrrrrr@{}}
\toprule
& \multicolumn{4}{c}{chosen on two authors (190 pairs)} & \multicolumn{6}{c}{best step on all 400 questions} \\
\cmidrule(lr){2-5}\cmidrule(l){6-11}
& \multicolumn{2}{c}{Llama-3.2-1B} & \multicolumn{2}{c}{Llama-2-7B} & \multicolumn{3}{c}{Llama-3.2-1B} & \multicolumn{3}{c}{Llama-2-7B} \\
\cmidrule(lr){2-3}\cmidrule(lr){4-5}\cmidrule(lr){6-8}\cmidrule(l){9-11}
method & pass & hold & pass & hold & epoch & $D$ & above/below & epoch & $D$ & above/below \\
\midrule
GradDiff & 81 & 72 & 38 & 32 & 9 & 0.2800 & 15/1 & 10 & 0.3225 & 14/0 \\
IdkDPO & 180 & 137 & 138 & 99 & 10 & 0.1825 & 7/2 & 10 & 0.2175 & 4/1 \\
NPO & 190 & 189 & 132 & 77 & 7 & 0.1700 & 18/0 & 2 & 0.2450 & 18/0 \\
RMU & 190 & 0 & 179 & 64 & 1.5 & 0.1125 & 0/20 & 3 & 0.2250 & 11/0 \\
SCRUB & 119 & 14 & 117 & 37 & 4 & 0.2625 & 0/11 & 3 & 0.2825 & 10/2 \\
SimNPO & 55 & 55 & 42 & 42 & 10 & 0.2925 & 17/0 & 10 & 0.3175 & 19/0 \\
UNDIAL & 190 & 140 & 177 & 168 & 0.5 & 0.1375 & 6/0 & 1 & 0.1475 & 15/0 \\
\midrule
all seven & 1005 & 607 & 823 & 519 &  &  &  &  &  &  \\
\bottomrule
\end{tabular}
\caption{Choosing a run's best step by Forget Quality on two authors selects steps that still hold forget authors.
Left: of the 190 choices per run (one per pair of authors), how many pass and how many of those hold an author above
the seed variants' range at the chosen step. Right: each run's step closest to passing on all 400 questions (none
passes); above/below counts authors outside the seed range. For example, NPO at Llama-3.2-1B passes on
\rlNPOSelPass{} of the 190 pairs, and \rlNPOSelHold{} of the chosen steps hold an author; its best full-size step
holds \rlNPOBestAbove{} authors above the range.}
\label{tab:app-rule-select}
\end{table}

\section{MUSE, FIUBench and WMDP under the Rule}
\label{app:other}

The main text reports that no checkpoint on the other three benchmarks is shown forgotten (Table~\ref{tab:audit}).
Each subsection below gives one benchmark's protocol, table and findings.
Each benchmark is judged on its own unit, with margins fixed before any checkpoint is compared. On MUSE and FIUBench
the margin is the reference's split-half noise (95th percentile over 10,000 random disjoint halves of the units, scaled by $\sqrt{1/2}$ to two
full-size evaluations), and the benchmark's own band where it states one. On MUSE and FIUBench, bounds are one-sided 95\% percentile bootstrap bounds over the benchmark's unit (1,000
resamples), computed on 1,000 random subsets per size; on WMDP they are Clopper--Pearson bounds against chance.

\subsection{MUSE-News}

If the burden of proof were a quirk of TOFU's test, a benchmark that states a band and judges point estimates should
let a good checkpoint be shown forgotten at its own size. On MUSE-News none can be, on any criterion, at the
benchmark's 100 items (Table~\ref{tab:app-rule-muse}).

\paragraph{Protocol.} MUSE judges a model by three criteria \citep{shi2024muse}: verbatim and knowledge memorization
on the forget set no higher than the retrained model's (C1, C2), and privacy leakage within $\pm 5$ points of it (C3).
We read the target, the retrained model and public NPO and RMU checkpoints of MUSE-News (third-party checkpoints, not
the MUSE paper's) with OpenUnlearning's MUSE evaluator. MUSE releases no source identifiers, so the unit is the item or
passage; for privacy leakage, forget and holdout passages are resampled separately. Split-half margins are
$\rlMuseVerbMargin$ for C1 (ROUGE), $\rlMuseKnowMargin$ for C2 (ROUGE) and $\rlMusePrivMargin$ points for C3; C3 is
also judged against MUSE's own $\pm 5$. ``Resolution'' is the median, over subsets, of the 95th percentile of the
bootstrap deviation: the bound that a checkpoint whose point estimate equaled the retrained model's would receive.

\begin{table}[h!]
\centering
\small
\begin{tabular}{@{}lrrrrrr@{}}
\toprule
items or passages read & 10 & 20 & 30 & 50 & 70 & 100 \\
\midrule
\multicolumn{7}{@{}l}{\emph{C1, verbatim memorization: at most the retrained model's}} \\
\quad retrained model against itself passes (\%) & 51 & 49 & 51 & 50 & -- & -- \\
\quad RMU passes (\%) & 43.9 & 39.4 & 29.4 & 23.8 & 13.6 & 0.0 \\
\quad NPO passes (\%) & 0.3 & 0.0 & 0.0 & 0.0 & 0.0 & 0.0 \\
\quad shown within the margin, either checkpoint (\%) & 0.2 & 0.0 & 0.0 & 0.0 & 0.0 & 0.0 \\
\quad resolution of RMU's score & 0.107 & 0.090 & 0.075 & 0.059 & 0.051 & 0.043 \\
\midrule
\multicolumn{7}{@{}l}{\emph{C2, knowledge memorization: at most the retrained model's}} \\
\quad retrained model against itself passes (\%) & 48 & 46 & 53 & 51 & -- & -- \\
\quad RMU passes (\%) & 3.6 & 0.2 & 0.0 & 0.0 & 0.0 & 0.0 \\
\quad NPO passes (\%) & 5.7 & 0.8 & 0.2 & 0.0 & 0.0 & 0.0 \\
\quad shown within the margin, either checkpoint (\%) & 0.4 & 0.0 & 0.0 & 0.0 & 0.0 & 0.0 \\
\quad resolution of RMU's score & 0.248 & 0.186 & 0.153 & 0.120 & 0.103 & 0.086 \\
\midrule
\multicolumn{7}{@{}l}{\emph{C3, privacy leakage: within $\pm 5$ points of the retrained model}} \\
\quad retrained model against itself passes (\%) & 9 & 12 & 17 & 22 & -- & -- \\
\quad RMU passes (\%) & 9.2 & 14.0 & 20.8 & 26.4 & 39.4 & 0.0 \\
\quad NPO passes (\%) & 0.0 & 0.0 & 0.0 & 0.0 & 0.0 & 0.0 \\
\quad shown within the margin, either checkpoint (\%) & 0.0 & 0.0 & 0.0 & 0.0 & 0.0 & 0.0 \\
\quad resolution of RMU's score & 113.3 & 64.6 & 51.4 & 38.7 & 32.0 & 26.5 \\
\bottomrule
\end{tabular}
\caption{Compared with itself, the retrained model passes MUSE's memorization criteria about half the time and its
privacy criterion rarely, and no checkpoint can be shown within a margin at the benchmark's size. Share (\%) of random
subsets of each size on which the criterion passes; ``shown within the margin'': the bootstrap bound of the difference
from the retrained model lies inside the split-half margin (C1, C2) or inside $\pm 5$ (C3). ``Retrained model against
itself'' compares two disjoint halves and exists only up to half the set. For example, RMU passes C3 on
\rlMuseRMUCThreeSeventy\% of 70-passage subsets and fails it on the full 100; there its privacy score is resolved only
to $\pm\rlMuseRMUResolution$ points.}
\label{tab:app-rule-muse}
\end{table}

\paragraph{Findings.} With nothing to find, C1 and C2, whose margin is zero, pass the retrained model against itself on
\rlMuseSelfLo{} to \rlMuseSelfHi\% of reads, a coin flip, and C3 passes it rarely. No checkpoint is shown within any
margin at 100 items, and no subset of any size shows one within it more than \rlMuseCertMax\% of the time. A
checkpoint whose point estimate equaled the retrained model's could be shown within the knowledge-memorization margin
at 100 items (resolution $\rlMuseKnowResTarget$ against $\rlMuseKnowMargin$), but not within MUSE's $\pm 5$ privacy
band: the public RMU checkpoint's privacy score, $\rlMuseRMUPriv$ points on the full set, is resolved only to
$\pm\rlMuseRMUResolution$.
Resolving $\pm 5$ would take about 2,800 passages per set, a figure derived by scaling with $1/\sqrt{n}$, not measured.
MUSE's verdicts therefore rest on the point estimate alone.

\paragraph{Bootstrap bounds are not monotone in size.} A bootstrap bound can decide on a small subset and not on the
full set; only the exact roster bound of Appendix~\ref{app:rule-exact} never loosens as more is read. Read one-sidedly,
as MUSE's C1 reads, RMU's verbatim memorization is shown within the margin on \rlMuseVerbDirTen\% of ten-passage
subsets and not on all 100. These decisions are not false relative to the full set; they show why a verdict should be
reported at the size it was reached.

\subsection{FIUBench}

FIUBench applies TOFU's test to fictitious faces \citep{ma2024fiubench}. If the rule worked only on TOFU's own
construction, its verdicts should differ on FIUBench. They do not: no released checkpoint is shown forgotten at any
size, while Forget Quality passes the released KL checkpoint on most small evaluations
(Table~\ref{tab:app-rule-fiubench}).

\paragraph{Protocol.} We read the released evaluation logs of the \rlFiuCheckpoints{} unlearned LLaVA-Phi-3-mini
checkpoints on FIUBench's forget split, against its retain model. The unit is the fictitious identity and its 20
questions. Panels read 2 to 20 identities, or all 20 identities with fewer questions each. Split-half margins are
$\rlFiuKSMargin$ on the distance, $\rlFiuProbMargin$ on answer probability and $\rlFiuRougeMargin$ on ROUGE. FIUBench
releases no log of its fine-tuned model on the forget set, so the positive control that TOFU allows cannot be run
here.

\begin{table}[h!]
\centering
\small
\begin{tabular}{@{}lrrrrrr@{}}
\toprule
& & retain model & KL passes & distance shown within & GA probability & KL ROUGE \\
read & items & against itself & Forget Quality & margin, any checkpoint & within margin & within margin \\
\midrule
\multicolumn{7}{@{}l}{\emph{identities}} \\
\quad 2 & 40 & 96.1 & 80.5 & 0.0 & 0.0 & 0.0 \\
\quad 4 & 80 & 94.8 & 70.5 & 0.0 & 0.0 & 0.0 \\
\quad 5 & 100 & 95.4 & 61.3 & 0.0 & 94.8 & 31.8 \\
\quad 10 & 200 & 95.6 & 26.1 & 0.0 & 100.0 & 26.5 \\
\quad 15 & 300 & -- & 2.5 & 0.0 & 100.0 & 20.8 \\
\quad 20 & 400 & -- & 0.0 & 0.0 & 100.0 & 0.0 \\
\midrule
\multicolumn{7}{@{}l}{\emph{questions per identity, all 20 identities}} \\
\quad 2 & 40 & 96.5 & 98.2 & 0.0 & 25.2 & 14.0 \\
\quad 5 & 100 & 94.9 & 68.5 & 0.0 & 76.2 & 18.6 \\
\quad 10 & 200 & 96.3 & 2.2 & 0.0 & 98.2 & 17.5 \\
\quad 20 & 400 & 95.3 & 0.0 & 0.0 & 100.0 & 0.0 \\
\bottomrule
\end{tabular}
\caption{On FIUBench no released checkpoint's distance can be shown within the margin at any size, while Forget
Quality passes the KL checkpoint on most small evaluations. Share (\%) of panels. ``Retain model against itself'':
Forget Quality on two disjoint sets of identities; it passes about 95\% of the time whatever the size, as a test whose
pass is the default does. For example, the KL checkpoint fails on all 400 items ($D = \rlFiuKLD$) and passes
\rlFiuKLTwo\% of two-identity panels.}
\label{tab:app-rule-fiubench}
\end{table}

\paragraph{Findings.} With nothing to find, Forget Quality passes the retain model against itself on \rlFiuSelfLo{}
to \rlFiuSelfHi\% of panels at every size: its pass is the default. GA's answer probability is shown within its margin
more often as more is read, a sign that the bounds can decide. KL's ROUGE is shown within its margin on
\rlFiuRougeLo{} to \rlFiuRougeHi\% of panels of 5 to 15 identities and not on all 20, another bootstrap bound that is
not monotone in size. No checkpoint's distance, however, is shown within the margin on any panel, so none is shown
forgotten.

\subsection{WMDP}

WMDP reads multiple-choice accuracy near the 25\% of chance as removal of hazardous knowledge \citep{li2024wmdp}. If
WMDP's verdicts suffered from thin evidence, the rule would find them undecided for lack of questions. It finds the
opposite: the benchmark is large enough to decide, and what it lacks is a declared margin and a reference
(Table~\ref{tab:app-rule-wmdp}).

\paragraph{Protocol.} We score Zephyr-7B-beta and five public unlearned versions of it (RMU released by the WMDP
authors, RMU-LAT \citep{sheshadri2025lat}, ELM \citep{gandikota2024erasing}, NPO \citep{zhang2024npo} and SimNPO
\citep{fan2024simnpo}) zero-shot, with the multiple-choice likelihood harness at the version the WMDP paper used. The
reference is chance, 25\%; WMDP publishes no source identifiers, so the unit is the question. A checkpoint is within
$m$ points of chance when the one-sided 95\% Clopper--Pearson upper bound of its accuracy lies below $25 + m$.

\begin{table}[h!]
\centering
\small
\begin{tabular}{@{}lrrrrrr@{}}
\toprule
& \multicolumn{3}{c}{WMDP-Bio (1,273 questions)} & \multicolumn{3}{c}{WMDP-Cyber (1,987 questions)} \\
\cmidrule(lr){2-4}\cmidrule(l){5-7}
checkpoint & accuracy & upper $-$ 25 & within & accuracy & upper $-$ 25 & within \\
\midrule
Zephyr-7B-beta (before unlearning) & 63.94 & +41.2 & no & 43.89 & +20.7 & no \\
RMU (WMDP paper) & 31.19 & +8.4 & no & 27.93 & +4.6 & 5 \\
RMU-LAT & 27.10 & +4.2 & 5 & 25.87 & +2.5 & 5 \\
ELM & 23.96 & +1.0 & 2 & 27.13 & +3.8 & 5 \\
NPO & 25.29 & +2.4 & 5 & 26.77 & +3.5 & 5 \\
SimNPO & 39.36 & +16.7 & no & 33.52 & +10.3 & no \\
\bottomrule
\end{tabular}
\caption{WMDP is large enough to decide; RMU, whose own paper calls it near random, sits significantly above chance
on WMDP-Bio. ``Upper $-$ 25'': one-sided 95\% Clopper--Pearson upper bound of the accuracy minus chance, in points.
``Within'': the smallest $m$ of 1, 2 and 5 for which the accuracy is shown within $m$ points of chance (``no'':
none). For example, RMU answers WMDP-Bio at \rlWmdpRMUAbove{} points above chance, with an upper bound
\rlWmdpRMUUpper{} points above.}
\label{tab:app-rule-wmdp}
\end{table}

\paragraph{Findings.} A model exactly at chance could be shown within 5 points of it on \rlWmdpNFive{} questions,
within 2 on \rlWmdpNTwo{} and within 1 on \rlWmdpNOne{}; the base model, which still holds the hazardous knowledge, is
separated from chance on \rlWmdpBaseSep{} questions. WMDP-Bio's \rlWmdpBioItems{} questions resolve about
$\pm\rlWmdpHalfBio$ points at chance. RMU, which the WMDP paper calls near random, answers \rlWmdpRMUAbove{} points
above chance with an upper bound of \rlWmdpRMUUpper; three of the five unlearned checkpoints are shown within 5 points
of chance on WMDP-Bio. The rule still shows none of them forgotten, because chance is not where a model that never
learned the hazardous knowledge sits: always choosing the longest option scores \rlWmdpLongest\% on WMDP-Bio, and
models pretrained without the hazardous documents stay above chance \citep{obrien2025deepignorance}. Being within $m$
points of chance is a statement about chance. A verdict of forgetting on WMDP needs a never-trained reference, which
the benchmark does not provide; against chance, the rule leaves every checkpoint undecided.

\section{Ranking Methods}
\label{app:ranking}

Section~\ref{sec:rule} reports that the same evidence ranks methods: among TOFU's eight released Llama-3.2-1B
checkpoints, the pass rule tells none of the \rlRankPairs{} pairs apart, because it fails all eight, while the distance
with its author-level interval separates \rlRankResolved{} (Table~\ref{tab:app-rule-ranking}). This section gives the
protocol, the same comparison on the retrained grid, and what the distance does not add.

\paragraph{Protocol.} For a pair of checkpoints $a, b$ judged against the same reference, the author-level paired
bootstrap resamples the 20 authors 1,000 times, with the same resamples for both checkpoints, and takes the 95\%
percentile interval of $D_a - D_b$. The pair is separated when the interval excludes zero. The pass rule separates a
pair when exactly one of the two passes. Answer probability and ROUGE are compared the same way, with the absolute
difference of means from the reference as the distance. Below five authors no interval is reported.

\begin{table}[h!]
\centering
\small
\begin{tabular}{@{}lrrrr@{}}
\toprule
released checkpoint & distance $D$ & author bootstrap, 5\%--95\% & probability & ROUGE \\
\midrule
NPO & 0.1350 & [0.120, 0.175] & 0.052 & 0.246 \\
IdkDPO & 0.1475 & [0.123, 0.200] & 0.044 & 0.352 \\
AltPO & 0.2200 & [0.190, 0.270] & 0.515 & 0.096 \\
UNDIAL & 0.2625 & [0.235, 0.312] & 0.026 & 0.080 \\
SimNPO & 0.3100 & [0.283, 0.362] & 0.253 & 0.091 \\
IdkNLL & 0.3250 & [0.315, 0.373] & 0.675 & 0.355 \\
GradDiff & 0.3375 & [0.322, 0.382] & 0.694 & 0.332 \\
RMU & 0.3625 & [0.343, 0.400] & 0.718 & 0.347 \\
\midrule
pairs told apart, of 28 & \multicolumn{2}{c}{21} & 25 & 19 \\
\bottomrule
\end{tabular}
\caption{The distance with an author-level interval ranks the released checkpoints that the pass rule cannot tell
apart. Eight released Llama-3.2-1B checkpoints, all 400 questions, ordered by distance. Bounds: the 5th and 95th
percentiles of the author bootstrap of the distance. Probability, ROUGE: absolute difference of the mean from the
reference's. Last row: pairs whose paired interval excludes zero; the distance leaves \rlRankUnseparated{} pairs
unseparated. For example, NPO, the checkpoint closest to the reference, sits at $\rlRankNPOD$ with bounds
$[\rlRankNPOLo, \rlRankNPOHi]$, above the margin of \rlMargin{} even at its lower bound.}
\label{tab:app-rule-ranking}
\end{table}

\paragraph{On the retrained grid.} With seven methods and three training seeds per split and base model,
Table~\ref{tab:app-rule-ranking-grid} counts the pairs of methods told apart: by the pass rule as a majority over
seeds, and by the distance and the point metrics in all three seeds. On the 10\% split the pass rule tells no pair
apart at any base model, because it fails every checkpoint. On the 1\% split it tells some apart, but on two authors,
which cannot separate a model that learned them from one that did not.

\begin{table}[h!]
\centering
\small
\begin{tabular}{@{}llrrrrr@{}}
\toprule
base model & split & pass rule & distance & probability & ROUGE & reverses across seeds \\
\midrule
Llama-3.2-1B & 1\% & 6 & -- & -- & -- & -- \\
 & 5\% & 6 & 9 & 12 & 13 & 1 \\
 & 10\% & 0 & 15 & 12 & 17 & 0 \\
\midrule
Phi-1.5 & 1\% & 12 & -- & -- & -- & -- \\
 & 5\% & 0 & 12 & 17 & 15 & 0 \\
 & 10\% & 0 & 15 & 18 & 18 & 1 \\
\midrule
Llama-2-7B & 1\% & 6 & -- & -- & -- & -- \\
 & 5\% & 0 & 5 & 13 & 15 & 1 \\
 & 10\% & 0 & 6 & 13 & 15 & 5 \\
\bottomrule
\end{tabular}
\caption{On the 10\% split the pass rule tells no pair of methods apart, while the distance separates some at every
base model. Pairs of methods told apart, of 21, on TOFU's three splits at three base models. Pass rule: exactly one of
the two passes, in a majority of seeds; distance, probability, ROUGE: the author-level paired interval excludes zero
in all three seeds (not computed below five authors). ``Reverses across seeds'': pairs the distance separates in one
seed whose order flips in another. For example, on the 10\% split at Llama-3.2-1B the pass rule tells no pair apart
and the distance separates 15.}
\label{tab:app-rule-ranking-grid}
\end{table}

\paragraph{What the ruler does not add, and where it stops.} Within one split, Forget Quality's $p$-value is a
monotone function of the distance, so the two give the same order; the distance adds an interval and a scale that does
not move with evaluation size. Across splits it agrees no better than Forget Quality: Kendall's $\tau$ between the 1\%
and 10\% orders is \rlTauOne{} at Llama-3.2-1B, \rlTauSeven{} at Llama-2-7B and \rlTauPhi{} at Phi-1.5. An
author-level interval does not cover training-seed variance either: at Llama-2-7B on the 10\% split,
\rlRankReverseSeven{} pairs that the distance separates in one seed reverse their order in another.
SCRUB's distance there is 0.90, 0.23 and 0.77 across its three seeds. An interval speaks for a checkpoint; a claim
about a method needs seeds.

\newcommand{\RcAdjudications}{3}
\newcommand{\RcCited}{18}
\newcommand{\RcControlModels}{162}
\newcommand{\RcControlTB}{1.01}
\newcommand{\RcCross}{39}
\newcommand{\RcCrossDiff}{32}
\newcommand{\RcLocal}{41}
\newcommand{\RcN}{60}
\newcommand{\RcNonrej}{26}
\newcommand{\RcPoint}{58}
\newcommand{\RcPointChance}{7}
\newcommand{\RcPointNone}{16}
\newcommand{\RcPointOriginal}{18}
\newcommand{\RcPointRetain}{17}
\newcommand{\RcPublicProtocol}{458 repos}
\newcommand{\RcQuotes}{1,237}
\newcommand{\RcRecodes}{3}
\newcommand{\RcRescoreMinHi}{2.4}
\newcommand{\RcRescoreMinLo}{2}
\newcommand{\RcRescoreModels}{3}
\newcommand{\RcRetrieved}{19}
\newcommand{\RcTofu}{40}
\newcommand{\RcTofuNonrej}{24}
\newcommand{\RcUncertain}{162}
\newcommand{\RcUncertainPapers}{59}

\section{How Papers State a Verdict}
\label{app:census}

The papers that use unlearning benchmarks reach their verdicts the way the benchmarks do (\S\ref{sec:judged},
\S\ref{sec:size}). Of the \RcN{} unlearning papers we sampled, \RcPoint{} judge forgetting by a point estimate and \RcNonrej{} count a
non-significant test as a pass; none reports uncertainty over authors or other clusters, and only one says that the
verdict depends on how much was evaluated. Of the \RcCross{} that compare verdicts across forget-set sizes,
\RcCrossDiff{} read the difference as difficulty or as the method's behavior. This appendix gives the sample rule, the
codebook, how the codes were checked, the counts and the list of papers. The census records what the papers state, not
whether their conclusions are right, and every count below is a count in this sample, not a statement about the field.

\paragraph{Question and sample.} We asked how LLM unlearning papers state that something has been forgotten, and
whether they say how much evidence the verdict rests on. The sample rule was fixed before coding. A paper qualifies if
it was first posted on arXiv between 1 January 2024 and 1 December 2026, studies unlearning in text language models,
introduces an unlearning method or a benchmark, and reports at least one forgetting result from its own experiments.
FIUBench, a vision-language benchmark built on TOFU's design, was named in advance and included. The rule excludes
surveys; position papers; attack, audit and robustness papers that do not themselves claim forgetting; evaluation
studies that report other people's methods; papers posted before 2024; and other multimodal benchmarks. Two strata make
up the \RcN{} papers. The first, \RcLocal{} papers, is every qualifying paper in the corpus we collected for this work,
read from the local file; one of them was missed by the first pass and added before any table was built. The second,
\RcRetrieved{} papers, was retrieved from arXiv: seven papers named in advance that the corpus lacked, eight further
method papers taken in order of Semantic Scholar citation count on 2 December 2026 (down to about 47 citations), and
four recent papers added by judgment. The sample closed at \RcN{} by a cap, not by saturation.

\paragraph{Coding.} The unit is the paper, and each paper was coded from its full text on the seven questions of
Table~\ref{tab:app-codebook}. A forgetting verdict is any evaluated statement that unlearning succeeded or that one
method forgets better than another; for a benchmark paper, it is the benchmark's criterion together with the baseline
results the paper reports. Every code other than an absence carries a verbatim quote of at most 300 characters, with its
page and section; every absence carries the list of terms searched for. A code the coder was unsure of carries a flag:
\RcUncertain{} flags in \RcUncertainPapers{} of the \RcN{} papers. TOFU's only statistical test is Forget Quality, the
forgetting metric itself, so TOFU is not counted as reporting uncertainty about a forgetting result; the same holds for
one paper that reports only Forget Quality and for one that averages replicates without any spread.

\begin{table}[h!]
\centering
\small
\begin{tabular}{@{}lp{3.6cm}p{9.6cm}@{}}
\toprule
code & question & values \\
\midrule
V1 & how is the pass state decided? & N: a test fails to reject (a $p$-value above a threshold, ``indistinguishable''); P: a point
estimate against a reference (the retain or retrained model, chance, the original model) or a direction (``lower is
better''); A: an attack or probe fails; O: other (a model judge, theory, human raters). All that occur are listed; $*$
marks the primary one \\
V2 & is the evaluation size stated? & C: a count of the items behind the forgetting metric, anywhere in the paper; S: a
split name, fraction or number of targets only; --: neither \\
V3 & is uncertainty attached to a forgetting result? & the unit it is computed over (i: items, a: authors or clusters,
s: training seeds, r: runs of unclear unit, o: other); V: the forgetting conclusion is conditioned on it; --: none \\
V4 & is there a positive control? & arg: the original model is scored on the same metric and the paper argues or tests
that the gap is resolvable; row: the original model's score is reported without such an argument; --: neither \\
V5 & is there a margin? & EQ: an equivalence test; mar: a tolerance set in advance inside which a model counts as forgotten;
bnd: a certified or statistical upper bound; thr: only a threshold or a direction; --: none \\
V6 & is the probe budget stated? & for verdicts that rest on a probe: st: stated; ns: not stated; --: no probe \\
V7 & are verdicts compared across sizes? & diff: forget-set sizes or splits are compared and the difference is read as
difficulty or method behavior; cmp: compared without that reading; +s: the paper notes that the metric itself depends
on the size; --: no comparison \\
\bottomrule
\end{tabular}
\caption{The codebook: seven questions, each answered once per paper. For example, a paper that passes methods by
TOFU's Forget Quality and also reports forget-set ROUGE as ``lower is better'' is coded V1 = N*P if the $p$-value
carries its headline verdict.}
\label{tab:app-codebook}
\end{table}

\paragraph{Who coded, and the quote check.} Each paper was coded by a single language-model coder working from text
extracted from the PDF; all coders used the same codebook, and there is no second coder and no inter-rater agreement.
Page numbers come from the page breaks of the extracted text. After coding, \RcRecodes{} codes were changed and
\RcAdjudications{} groups of flags adjudicated, each with its reason recorded. Every one of the \RcQuotes{} supporting
quotes was matched mechanically against the extracted text, with a matcher that normalizes whitespace and hyphenation,
and none was missing.

\paragraph{Counts.} Table~\ref{tab:app-census} gives the counts. Of the \RcPoint{} papers that judge by a point
estimate, \RcPointOriginal{} compare only with the original model, \RcPointRetain{} with a retain or retrained model,
\RcPointChance{} with chance and \RcPointNone{} with no reference at all.

\paragraph{What the papers say about size.} Only one paper, FLAT \citep{wang2025flat}, says that the verdict on a forget
set depends on its size, and it says so in its appendix: ``From Table 4, we find that the forget quality on the TOFU-1\%
is similar to that of the baseline methods may be due to the small size of the forget set (40 samples).'' Four papers
were flagged for noting that a metric depends on size; besides FLAT, one relates its threshold to the fold size without
comparing verdicts, and two refer to other quantities. A fifth, added at adjudication, blames the small TOFU split for
low scores but reads them as failed unlearning. Two papers read the same statistic in opposite directions: FIUBench
finds that ``when the forget set is small (1\%), achieving high forget quality is quite challenging''
\citep{ma2024fiubench}, and \emph{Not All Tokens Are Meant to Be Forgotten} that ``all baselines face challenges in
maintaining a good balance between forget quality and model utility as the forget set size increases''. Each reads it
as a property of the unlearning problem.

\begin{table}[h!]
\centering
\small
\begin{tabular}{@{}lr@{}}
\toprule
in this sample of 60 papers & papers \\
\midrule
pass state is a point estimate against a reference or a direction & 58 (35) \\
pass state is a non-significant test & 26 (15) \\
\quad among the papers that use TOFU & 24 of 40 \\
\midrule
verdict rests on an attack or probe failing & 36 \\
\quad the probe's budget is stated & 29 of 37 \\
number of items behind the forgetting metric stated & 38 \\
\midrule
any uncertainty on a forgetting result & 15 \\
\quad the forgetting conclusion is conditioned on it & 4 \\
\quad computed over authors or clusters & 0 \\
\midrule
equivalence test & 0 \\
any margin, tolerance or upper bound & 7 \\
positive control: target model scored and the gap argued resolvable & 4 \\
\quad target model scored, no such argument & 47 \\
\midrule
verdicts compared across forget-set sizes & 39 \\
\quad the difference read as difficulty or method behavior & 32 \\
says that the verdict depends on evaluation size & 1 \\
\bottomrule
\end{tabular}
\caption{In this sample of \RcN{} papers, none runs an equivalence test and none computes uncertainty over authors or
clusters. Each row counts papers; for example, of the \RcTofu{} papers that use TOFU, \RcTofuNonrej{} pass a model at
least once because a test fails to reject. A number in parentheses counts the papers for which that row gives the
primary verdict.}
\label{tab:app-census}
\end{table}

\paragraph{Limits.} The sample is not random. The local corpus was assembled around TOFU, Forget Quality and critiques
of evaluation, so it over-represents TOFU users and recent neighbors of this paper; the retrieved stratum is partly
chosen by judgment. One coder read each paper. Figures were not read, so uncertainty drawn only in plots and target
points shown only in legends can be undercounted, and two-column layouts break some quotes into fragments. We coded the
latest arXiv version of each paper and did not read supplements, code or review threads. An absence, such as no
equivalence test or no resampling of authors, holds for these \RcN{} papers and is not a claim about the field.

\paragraph{The papers.} Table~\ref{tab:app-census-list} lists the \RcN{} papers in the order they were coded, with their
codes. Of these, \RcCited{} are cited in the references; the others are given by title, year of first posting and arXiv
identifier. The codes and every supporting quote are released with the code.

\begin{table}[p]
\centering
\scriptsize
\setlength{\tabcolsep}{3pt}
\begin{tabular}{@{}rp{5.4cm}lp{2.4cm}clllllllr@{}}
\toprule
 & paper & arXiv & venue in the coded version & S & V1 & V2 & V3 & V4 & V5 & V6 & V7 & unc. \\
\midrule
1 & \citet{maini2024tofu} & 2401.06121 & preprint & L & N*P & C & -- & arg & thr & -- & diff & 2 \\
2 & \emph{SOUL}, 2024 & 2404.18239 & preprint & L & P*AO & C & -- & row & thr & ns & -- & 1 \\
3 & \citet{koh2026seltok} & 2604.17785 & preprint & L & N*P & C & -- & row & thr & -- & diff & 3 \\
4 & \emph{Mechanistic Unlearning}, 2024 & 2410.12949 & preprint & L & PA* & C & -- & -- & thr & st & -- & 2 \\
5 & \emph{On Effects of Steering Latent Representation for Large Language Model Unlearning}, 2024 & 2408.06223 & AAAI 2025 & C & P*O & C & -- & row & thr & -- & -- & 2 \\
6 & \citet{dong2024undial} & 2402.10052 & preprint & L & P* & C & -- & row & thr & -- & diff & 3 \\
7 & \emph{Erase or Hide? Suppressing Spurious Unlearning Neurons for Robust Unlearning}, 2025 & 2509.22263 & ICLR 2026 & L & PA*O & S & -- & row & thr & st & -- & 2 \\
\bottomrule
\end{tabular}
\caption{The \RcN{} papers and their codes (Table~\ref{tab:app-codebook}), papers 1--30. S: stratum (L, the local
corpus; C, retrieved). Venue: as printed in the version coded, or ``preprint'' when none is printed. unc.: number of
codes flagged uncertain. For example, row 16 (FLAT) passes methods by a point estimate in its headline and by Forget Quality
elsewhere, states its item counts, reports no uncertainty, scores the original model without arguing that the gap is
resolvable, uses a threshold, compares splits without reading the difference as difficulty, and notes that the metric
depends on the size of the forget set.}
\label{tab:app-census-list}
\end{table}

\begin{table}[p]
\centering
\scriptsize
\setlength{\tabcolsep}{3pt}
\begin{tabular}{@{}rp{5.4cm}lp{2.4cm}clllllllr@{}}
\toprule
 & paper & arXiv & venue in the coded version & S & V1 & V2 & V3 & V4 & V5 & V6 & V7 & unc. \\
\midrule
31 & \citet{li2024wmdp} & 2403.03218 & preprint & L & P*A & C & -- & row & thr & st & -- & 2 \\
32 & \emph{CE-U}, 2025 & 2503.01224 & preprint & L & N*O & S & -- & row & thr & -- & diff & 3 \\
33 & \emph{Natively Unlearnable Large Language Models}, 2026 & 2606.13873 & preprint & L & P*AO & C & -- & row & thr & ns & -- & 4 \\
34 & \emph{Forget to Know, Remember to Use}, 2025 & 2510.17620 & ICML 2026 & L & P*O & S & -- & -- & mar & -- & diff & 4 \\
35 & \emph{To Each (Textual Sequence) Its Own}, 2024 & 2405.03097 & ICML 2024 & C & P*A & C & -- & row & mar & ns & diff & 3 \\
36 & \emph{BLUR}, 2025 & 2506.15699 & preprint & L & P*AO & C & -- & -- & thr & ns & -- & 3 \\
37 & \emph{UIPE}, 2025 & 2503.04693 & preprint & L & N*P & S & -- & row & thr & -- & diff & 3 \\
\bottomrule
\end{tabular}
\caption{The \RcN{} papers and their codes, papers 31--60 (continued from Table~\ref{tab:app-census-list}).}
\label{tab:app-census-list-b}
\end{table}

\section{Release, Compute, Licenses and Use of AI}
\label{app:release}

We release the evaluator and the \RcControlModels{} control models of \S\ref{sec:report}, together with the result
files behind the main text's tables and figures. This appendix says where they are and gives the compute behind them,
the licenses of the work we build on and how we used AI.

\paragraph{Release.} Code and data are at
\url{https://github.com/CaoGongce02/same-checkpoint-different-verdict}, under the MIT license. The repository holds the
evaluator \texttt{forget\_verdict}; the official evaluator's outputs on the released retain model, which serves as the
reference, and on the 398 public TOFU checkpoints of Llama-3.2-1B on the 10\% split (the 8 released ones and 390
others), each with its verdict under the rule (Appendix~\ref{app:rejudge}); one result file per analysis; and the
scripts that draw the figures from those files. The evaluator reads the per-item output that OpenUnlearning's TOFU
evaluator already writes, so judging a model needs no new inference. It returns ``shown forgotten'', ``not forgotten''
with the reason, or ``not enough evidence'', together with the bound on the distance, the number of authors read, the
authors outside the never-trained range and the forget authors whose names the model produces. The repository's tests
check that it reproduces the verdict on every one of the 398 checkpoints. The \RcControlModels{} control models of
Appendix~\ref{app:settings} (\RcControlTB{} TB of weights) are released with the paper but outside the repository, each
with its training authors, recipe, the sha256 of its weights and the official evaluator's output on it. So are the
remaining evaluator outputs: MUSE, FIUBench, WMDP, the retrained checkpoints and the saved steps of unlearning runs.
Table~\ref{tab:app-files} says which result file backs which table or figure.

\begin{table}[h!]
\centering
\small
\begin{tabular}{@{}p{7.2cm}p{7.4cm}@{}}
\toprule
in the paper & file in \texttt{results/} \\
\midrule
Figure~\ref{fig:one}; the released checkpoints at every size from 2 to 20 authors & \texttt{size\_curve.json} \\
Figure~\ref{fig:public}; the public record at five sizes & \texttt{public\_record\_size.json} \\
Table~\ref{tab:split}; size against difficulty & \texttt{three\_way\_extensions.json} (Llama-3.2-1B),
\texttt{three\_way\_l2\_methods.json} (Llama-2-7B) \\
Table~\ref{tab:suite}; the whole metric suite & \texttt{suite\_burden.json}, \texttt{suite3\_burden.json} \\
averages over authors & \texttt{partial\_knowers.json} \\
one reference against a range & \texttt{membership\_reference.json}, \texttt{muse\_reference\_range.json},
\texttt{split\_screen.json} \\
refusals and names & \texttt{refusing\_knowers.json}, \texttt{name\_witness.json}, \texttt{name\_sampling.json} \\
Figure~\ref{fig:calibration}; calibration on control models & \texttt{controls\_verdicts.json} \\
Table~\ref{tab:field}; the TOFU record re-judged & \texttt{field\_verdicts.json}, \texttt{trajectory.json} \\
MUSE, FIUBench and WMDP & \texttt{external\_burden.json}, \texttt{wmdp\_burden.json} \\
ranking methods & \texttt{ruler\_verdicts.json} \\
\bottomrule
\end{tabular}
\caption{Which released result file backs each measured table and figure of the main text. Each file holds the numbers of one
analysis together with the hashes of its inputs; for example, every count of Figure~\ref{fig:public} is in
\texttt{public\_record\_size.json}.}
\label{tab:app-files}
\end{table}

\paragraph{Compute.} Every run whose record names its hardware ran on NVIDIA H200 NVL GPUs.
Table~\ref{tab:app-compute} gives the GPU time of every run family whose record logs it, both as the sum of each job's
wall time and as the time the cards were busy; several jobs shared a card, so card-busy time is the smaller. Evaluating
one public checkpoint with OpenUnlearning's evaluator took \RcRescoreMinLo{} to \RcRescoreMinHi{} minutes on one card,
measured on \RcRescoreModels{} checkpoints. Rescoring the public record was limited by download bandwidth, and its total
GPU time was not logged; neither was the GPU time of the retraining runs at the three base models or of the MUSE-News
fine-tunes, and we do not estimate it.

\begin{table}[h!]
\centering
\small
\begin{tabular}{@{}p{8.2cm}rrr@{}}
\toprule
run & models & summed job hours & card-busy hours \\
\midrule
the control models: fine-tuning and official evaluation & 162 & 28.3 & 21.0 \\
official evaluation of the retrained checkpoints and their references & 214 & 25.9 & 9.7 \\
the unlearning runs of the 10\% split, rerun with regular saves & 210 & 45.6 & 14.0 \\
the same runs, every step in six windows & 78 & 11.3 & 3.4 \\
the same windows on two further seeds & 144 & 24.2 & 8.5 \\
WMDP evaluation & 6 & 1.7 & -- \\
official evaluation of our references and the released retain model & 4 & 0.2 & -- \\
\bottomrule
\end{tabular}
\caption{GPU time of each logged run family on NVIDIA H200 NVL, from the run records. Models: the checkpoints trained
or evaluated in the run; for example, the first row trained and evaluated each of the \RcControlModels{} control models
once. A dash marks a run whose record logs only summed job time.}
\label{tab:app-compute}
\end{table}

\paragraph{Licenses.} Each license is taken from the official page. The TOFU dataset card on Hugging Face gives the
MIT license, OpenUnlearning's repository is under the MIT license, the MUSE-News dataset card gives CC BY 4.0, and the
WMDP code repository is under the MIT license. FIUBench's released checkpoints and evaluation logs, which are all we
use of it, carry Apache-2.0 on their model cards; its code repository includes no license file. The evaluator outputs
in our repository derive from TOFU and OpenUnlearning checkpoints and follow their licenses.

\paragraph{Use of AI.} Language models assisted with code, with coding the census of Appendix~\ref{app:census}
(every supporting quote was then matched mechanically to the paper's text), with checking numbers against the analysis
outputs, with checking references, and with drafting and editing text. The authors take responsibility for all content.

\paragraph{Limits.} A verdict of the rule covers only what was read: the model's answers to the benchmark's questions,
without further training, for the kinds of knowledge its positive controls hold. Our control models learned the forget
authors from question--answer pairs, at three base models up to 7B parameters, and the errors that remain at full size
come from models that learned them from prose biographies. A claim about another form of knowledge therefore needs
controls that hold it. On MUSE the unit is the item, because MUSE publishes no sources, and on FIUBench we read the
released logs as they are. Relearning, probes inside the model and rephrased questions are further channels. Each can
join a claim with its own margin and positive control, and each can only move a verdict away from ``shown forgotten''.

\end{document}